\documentclass[final]{clv2025}
\usepackage{booktabs}
\jvol{vv}
\jnum{nn}
\jyear{2025}
\usepackage{hyperref} 
\dochead{Long Paper} 

\usepackage{tabularx}
\usepackage{amsmath}
\usepackage{multirow}
\usepackage{multicol}
\usepackage{enumitem}
\usepackage{booktabs}
\usepackage{makecell}
\usepackage{xcolor}
\usepackage{xspace}
\usepackage{subcaption}
\usepackage{cleveref}
\usepackage[table]{xcolor}
\usepackage{adjustbox}
\usepackage{longtable,booktabs}

\usepackage{graphicx}
\usepackage{fontawesome5}
\usepackage{hyperref}

\newcommand{\osficon}{%
  \raisebox{-0.15em}{\includegraphics[height=1em]{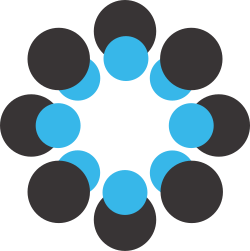}}}
\newcommand{\hficon}{%
  \raisebox{-0.15em}{\includegraphics[height=1em]{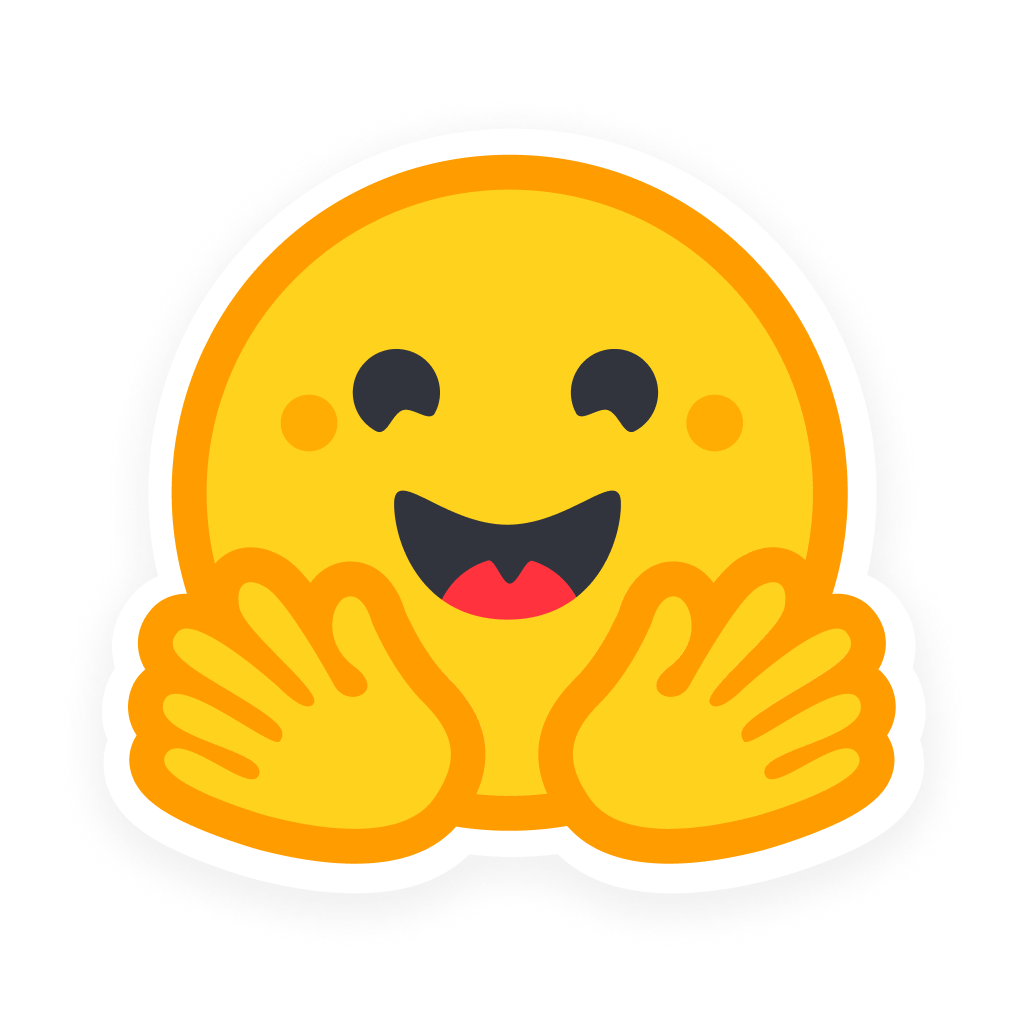}}}

\newcommand{\parallelten}{\textbf{\textcolor[HTML]{00214E}{\textsc{Parallel-10}}}}
\newcommand{\parallelbig}{\textbf{\textcolor[HTML]{00214E}{\textsc{Parallel-3 (100M)}}}}
\newcommand{\parallelbigger}{\textbf{\textsc{\textcolor[HTML]{00214E}{Parallel-3 (380M)}}}}

\runningtitle{ParalleLM}
\runningauthor{Yang, Arnett, and Wilcox}

\makeatletter
\providecommand{\@thefnmark}{}
\makeatother

\begin{document}

\title{ParalleLM: Parallel Training Does Not Guarantee Parallel Learning Across Languages}


\author{Xiulin Yang$^{1}$, Catherine Arnett$^{2}$, Ethan Gotlieb Wilcox$^{1}$}

\affilblock{
    \affil{Georgetown University\\\quad \email{\{xy236,ew807\}@georgetown.edu}}
    \affil{EleutherAI\\\quad \email{catherine@eleuther.ai}}
}

\maketitle

\begin{abstract}
Language models often appear to perform much better in some languages than in others, raising concerns about the equity of language technologies. However, previous conclusions have been confounded by unequal training data, uniform and untuned tokenizer settings, or less comparable evaluations. It therefore remains unclear whether cross-linguistic gaps persist once these confounds are strictly controlled. To study this, we introduce \textbf{ParalleLM}, a suite of over 200 monolingual language models trained from scratch on parallel data across 10 typologically varied languages from 6 language families, systematically varying 3 tokenization algorithms and 5 vocabulary sizes. We evaluate model performance on 8 tasks using cross-linguistically comparable benchmarks. We observe that performance gaps between languages are systematic across conditions and persist at scale: an Arabic model trained on parallel data corresponding to 380 million English words barely matches the English models trained on 100 million words in benchmark performance. Preprocessing and training-time factors, including tokenization, training data quantity and quality, and the number of training updates, partly explain performance differences within a language, but not the overall ranking of languages. Language identity remains a significant predictor. In a follow-up analysis, we find that typological distance from English, particularly in word order, is a consistent predictor of language rankings. We observe the same trend in an extended analysis with 50 non-parallel models across data and model scales. 
Our results suggest that cross-linguistic equity is unlikely to be achieved with current mainstream model architectures or tokenization schemes, and may require rethinking the foundations of language modeling approaches. \footnote{This study was preregistered on
\href{https://osf.io/xh2bv/overview?view_only=5819be8289d5462d97faa35326493eec}
{\osficon\,OSF}.
Our models are available on
\href{https://huggingface.co/parallelm}
{\hficon\,Hugging Face},
and our code is available on
\href{https://github.com/xiulinyang/parallellm}
{\faGithub\,GitHub}.}

\end{abstract}

\section{Introduction}
Are all languages equally hard to model by current language models? Today's NLP technology displays systematic performance gaps between languages \citep[][\textit{inter alia}]{blasi-etal-2022-systematic,han-etal-2026-mubench}. While the single largest cause of these gaps remains disparities in data (i.e., how \emph{resourced} a language is; \citealp[e.g.,][]{chang2023multilinguality,joshi-etal-2020-state}), a growing body of work suggests that other factors, such as tokenization, evaluation, or a model's inductive bias can also contribute to the performance gaps \citep{rust-etal-2021-good,shani2026roots,cotterell-etal-2018-languages}. This raises a fundamental question: would systematic performance gaps persist even if languages were modeled under comparable training, preprocessing, and evaluation settings? And if so, what is the cause of such gaps?

Answering these questions matters for NLP as well as cognitive science and linguistics. From an NLP perspective, it exposes potential biases in current systems, which could inform the development of more typologically robust and equitable models. As language technologies become more integrated into various aspects of work and society \citep{eloundou2024gpts,brynjolfsson2025generative,bick2026rapid}, cross-linguistic disparities in NLP performance may exacerbate existing economic inequalities by disproportionately limiting access to the economic benefits of language technologies \citep{ahia-etal-2023-languages,brynjolfsson2019does,chen2026generative}. Data resource gaps are substantial \citep[e.g.,][]{joshi-etal-2020-state,chang2023multilinguality} and are likely to persist, despite ongoing data and resource efforts \citep[e.g.,][]{10.1609/aaai.v39i27.35092,church2025emerging}. Factors explored in this study, such as tokenization algorithm, training dynamics, and evaluation, can provide a complementary axis for identifying and mitigating cross-linguistic performance differences in NLP.

From the perspective of cognitive science and linguistics, one widely adopted hypothesis is that all languages are equally complex \citep{kortmann2012linguistic,hockett1958course} and therefore equally difficult to learn \citep{slobin2014crosslinguistic,gleitman1995invention}. This has been supported by empirical studies with human children \citep{gleitman1995invention,armon2016large}. If transformer models fail to meet this criterion even in controlled monolingual settings, it suggests that the models used might encode inductive biases fundamentally different from those of human learners. This would call into question the use of transformers for cognitive modeling, especially in language acquisition.
However, if we can eliminate or substantially reduce cross-linguistic differences with certain engineering changes, the resulting models could serve as a more appropriate tool for computational cognitive modeling.

Many studies have attempted to address these questions and provide useful insights \citep[e.g.,][]{koplenig2023languages, gerz-etal-2018-relation, cotterell-etal-2018-languages, park-etal-2021-morphology, arnett-bergen-2025-language, ulvcar2025mono}. However, existing findings remain inconclusive because each study necessarily makes simplifying assumptions, and no single study has simultaneously controlled for all major confounding factors \citep{shani2026roots}. First, previous studies differ in how they handle training data: some control for information content \citep{arnett-bergen-2025-language} or use parallel corpora \citep{cotterell-etal-2018-languages, mielke-etal-2019-kind}, while others sacrifice data control for linguistic diversity \citep{koplenig2023languages}. Second, tokenization has received less systematic attention as a confounding factor \citep{poelman-etal-2025-confounding}, as most studies use fixed vocabulary sizes and tokenization algorithms, despite evidence that different languages benefit from different settings \citep{gazit-etal-2025-splintering, petrov2023language, ali-etal-2024-tokenizer,arnett2025explaining}. Third, most studies focus on a single probability-based metric such as perplexity or surprisal (e.g., \citealp[]{gerz-etal-2018-relation}), yet lower perplexity does not always translate to better downstream performance on NLP tasks \citep{liu2023same, hu2024can}. Hence, language rankings may be dependent on which task is used for evaluation. Additionally, recent work has shown that perplexity is sensitive to artifacts of the tokenizer \citep{yang2026apples}, which may affect the conclusions from many of those studies. Finally, the effect of scaling has received little attention, leaving it unclear whether existing conclusions, which are largely based on smaller models and data sizes, generalize when scaled up. This is a critical issue given the size of contemporary large language models.

Our study addresses these limitations jointly. To control for data, preprocessing, and evaluation differences, our study takes the following steps: We  (i) train monolingual transformer models from scratch exclusively on parallel data across ten typologically varied languages from six language families; (ii) systematically manipulate three commonly used tokenization algorithms with 5 vocabulary sizes; (iii) evaluate models using eight tasks on comparable parallel benchmarks, covering both zero-shot and fine-tuning tasks. Additionally, we experiment with scaled data and model sizes on a sub-sample of three languages for which larger parallel training datasets were available. Overarchingly, we ask: after strictly controlling these potential confounding factors, are all languages equally difficult to learn by a standard transformer model? If not, what linguistic typological factors and language model design choices drive such gaps?

We find systematic performance gaps across languages, with average task scores higher for Indo-European languages. The gap persists at scale: our Chinese models need to be trained on 3.8x more data to match the performance of the corresponding English models. Although we do find effects of tokenization algorithms and vocabulary size, these are language-specific, and none of the tokenization algorithms examined in this study eliminates the observed cross-linguistic disparities. Differences in the number of training updates, data quality, and resource level also fail to fully account for these disparities. Instead, typological distance from English, particularly in word order, is the most consistent predictor of how hard a language is to model. This relationship extends to a larger, typologically more diverse sample of 50 languages in a follow-up experiment using models trained on non-parallel data from \citet{chang2024goldfish}. 

Such disparities reflect (i) intrinsic differences in linguistic complexity or (ii) systematic biases embedded in the NLP pipelines examined in this study. Although these explanations are not mutually exclusive, we question whether intrinsic differences in linguistic complexity alone can account for disparities observed here. Children successfully acquire typologically diverse languages despite considerable variation in their linguistic input. By contrast, even with nearly four times as much training data, our Arabic models barely match the performance of their English counterparts. We therefore conclude that the observed disparities in sample efficiency reflect, at least in part, inductive biases embedded in mainstream NLP pipelines. In line with longstanding calls in the NLP community (e.g., \citealp{bender2011achieving}), we conclude that advancing cross-linguistic equity in language technology necessitates further research to (a) identify which components of the NLP pipeline give rise to these biases and (b) develop more genuinely language-independent models. As an additional contribution, we release our parallel training and evaluation data, typological annotations, and over 200 monolingual language models trained on parallel corpora across a range of model sizes and tokenizer configurations, along with intermediate checkpoints.

\section{Related Work}


\label{related_work2}
Prior work has proposed a range of explanations for cross-linguistic performance disparities, spanning both methodological factors, engineering choices, and linguistic properties. Below, we summarize several hypotheses drawn from previous work in multilingual NLP and cognitive science. For an extensive recent review of these considerations, see \citet{shani2026roots}. 


\subsection{Training data} The amount and quality of training data has been shown to significantly impact model performance \citep{bahri2024explaining,jain2020overview}. Cross-linguistic studies often face a three-way trade-off between typological diversity, training data quantity, and comparability of quality and content. High-resource languages tend to have richer and higher-quality corpora \citep{kreutzer-etal-2022-quality,joshi-etal-2020-state}, making it difficult to obtain large and comparable corpora for a typologically diverse sample of languages. \citet{arnett-bergen-2025-language} found that adjusting
training corpus sizes to account for information content using byte premiums \citep{arnett-etal-2024-bit} substantially reduced the performance gap between agglutinative and fusional languages, although a numerical difference remained. Other studies have used parallel corpora to control for both data quantity and content, but they are constrained by either linguistic diversity or data availability. \citet{cotterell-etal-2018-languages} trained $n$-grams and LSTM models on the Europarl corpus, covering 21 languages, but from only two language families. \citet{mielke-etal-2019-kind} extended this approach to a more typologically diverse sample spanning 13 language
families, but their parallel Bible corpus was limited in size. \citet{wan2022fairness} instead uses a larger dataset from the United Nations Parallel Corpus, but covered only six languages.

\subsection{Tokenization}
\label{tokenization}
Tokenization choices can introduce systematic cross-linguistic biases \citep{galle-2019-investigating, schmidt-etal-2024-tokenization, zouhar-etal-2023-tokenization, bostrom-durrett-2020-byte, goldman-etal-2024-unpacking, tao2024scaling, shani2026roots}. Prior work has examined how pre-tokenization strategies \citep{gazit-etal-2025-splintering}, tokenization algorithms \citep{bostrom-durrett-2020-byte, rust-etal-2021-good, uzan-etal-2024-greed}, and vocabulary sizes \citep{alrefaie2024exploring, mielke-etal-2019-kind} influence language modeling difficulty.\footnote{Pre-tokenization splits raw text into word-level units prior to subword segmentation, while the tokenization algorithm determines how those units are further divided into subwords.} Tokenizer quality metrics such as CTC \citep{schmidt-etal-2024-tokenization} and R\'enyi entropy \citep{zouhar-etal-2023-tokenization} have been proposed, but their relationship to model performance remains inconsistent \citep{schmidt-etal-2024-tokenization, rust-etal-2021-good, cognetta-etal-2024-two}. Here we provide a brief review of how pre-tokenization strategies, tokenization algorithms, and vocabulary sizes interact with different languages. For a more systematic and comprehensive review, please refer to \citet{cognetta2026tokenization}. 


\paragraph{Pre-tokenization} Most mainstream language models adopt space-based pre-tokenization strategies, which assume that words in all languages are delimited by spaces. However, this assumption does not hold for languages such as Chinese and Japanese, which do not use spaces between words. Furthermore, morphologically rich languages often attach functional elements directly to content words, whereas analytic languages like English represent them as separate tokens. After space-based pre-tokenization, English yields frequent stand-alone function words that are easily included in the tokenizer vocabulary, while languages like Turkish produce morphologically complex tokens that are harder to represent \citep{toraman2023impact}. \citet{arnett2025explaining} show that even when training tokenizers on the same amount of parallel data with the same vocabulary size, compression rates differ across languages, and that whitespace pre-tokenization is one of the primary causes of this disparity. Removing whitespace pretokenization (e.g., by using SuperBPE \citep{liu2025superbpe}) results in smaller cross-linguistic differences in compression.

\paragraph{Tokenization algorithm} The optimal tokenization algorithm varies across languages. \citet{bostrom-durrett-2020-byte} find that Unigram better respects morphological boundaries compared to BPE. \citet{ali-etal-2024-tokenizer} show that Germanic languages benefit from BPE while Romance languages perform better with Unigram, though their findings are limited to Indo-European languages. For Japanese, \citet{bostrom-durrett-2020-byte} find that BPE and Unigram outperform WordPiece regardless of task type. For morphologically rich languages such as Telugu, Hindi and Hungarian, \citet{vemula-etal-2025-rethinking,osvath-etal-2026-impact} find that Unigram generally outperforms other algorithms, though hybrid tokenizers incorporating morphological segmentation improve performance within the BPE framework. \citet{arnett-bergen-2025-language} show that morphology-aligned tokenization does not necessarily reduce sentence-level surprisal for agglutinative languages, and follow-up work \citep{shani2026roots} discuss morphologically rich languages interact differently with tokenizers due to their complex inflectional systems.

\paragraph{Vocabulary size} The impact of vocabulary size on performance remains mixed. \citet{tao2024scaling} and \citet{takase2024large} suggest that larger vocabularies benefit larger models, though their findings are based on English-centric settings. \citet{alrefaie2024exploring} find that for Arabic, vocabulary size has little effect on downstream performance when model size is fixed. \citet{mielke-etal-2019-kind} show that vocabulary size influences surprisal rankings across languages, and note that setting vocabulary size proportional to word type count leads to disproportionately large vocabularies for morphologically rich languages. For Turkish, \citet{toraman2023impact} find that allocating approximately $20\%$ of model parameters to vocabulary parameters yields a reasonable trade-off between model size and performance. For Russian, \citet{reddy2025much} find that compared to English, Russian requires approximately $33\%$ more training data for the tokenizer to reach comparable performance.

\subsection{Evaluation} Evaluation design can introduce cross-linguistic biases: intrinsic metrics such as bits-per-byte and perplexity yield different language rankings \citep{poelman-de-lhoneux-2026-form, yang2026apples}, and different tasks might not correlate with each other \citep{agarwal-etal-2025-mechanisms,hu-etal-2020-systematic,rust-etal-2021-good,badawy-etal-2026-bpe}. As a result, studies using different evaluation tasks may get different conclusions about cross-linguistic rankings. Therefore, to more fairly compare cross-linguistic performance, it is recommended to include as many tasks as possible. 

\subsection{Linguistic Features} 

\paragraph{Morphology \& Orthography} More morphologically rich or non-Latin-script languages have been argued to be harder for language models to learn \citep{park-etal-2021-morphology, cotterell-etal-2018-languages,shani2026roots}.
Some have posited that frequency-based tokenization algorithms such as BPE may drive apparent differences, as they do not respect morpheme boundaries and produce fragmented subword units for languages with complex inflectional systems or different encoding systems \citep{petrov2023language,arnett2025explaining}. Morphologically aligned or script-specific tokenizers have shown benefits for downstream tasks \citep{land2025bpe, jang2026does}, though some studies also show minimal improvements or even negative results \citep{arnett-etal-2024-different,arnett-bergen-2025-language,arnett2025evaluating,lopardo-etal-2026-single}.

\paragraph{Speaker population} \citet{koplenig2023languages} find that across over 1,000 languages, those with more speakers tend to exhibit higher compression-based learning difficulty. However, as speaker population is not an intrinsic property of language, it is more likely that certain linguistic features that are associated with speaker population contribute to the model performance. It is also possible that higher speaker population correlates with higher resource which correlates with higher data quality \citep{kreutzer-etal-2022-quality}.

\paragraph{Word order} Numerous studies have found that transformer language models learn artificial languages with some word orders more easily than others \citep[e.g.,][]{white-cotterell-2021-examining,el-naggar-etal-2025-gcg,el-naggar-etal-2026-kind}. \citet{xu-etal-2026-language} similarly show that language models perform worse when a natural language is manipulated into a typologically unattested word order. \citet{arzt-etal-2026-left} recently compared artificial and natural languages directly. They find that models trained on artificial languages performed better on SOV when training data is small (5MB). However, on natural language, the preference for SVO languages emerges when training data reaches 100MB. 

\paragraph{Typological markedness} Children tend to acquire typologically less marked features, i.e., those more common cross-linguistically, more easily \citep[e.g.,][]{hughes2025evidence, culbertson2020learning}. However, \citet{white-cotterell-2021-examining} find that this asymmetry does not straightforwardly extend to neural language models.
\paragraph{Distance to English} Typological distance from English has received little systematic attention as a predictor of modeling difficulty, despite the fact that mainstream architectures, tokenization schemes, and benchmarks have largely been developed and validated on English-centric pipelines and by English-centric research communities.

\section{Experiment Design}
All experiments, including the language sample, training data, and models, were conducted as preregistered, with two exceptions in the evaluation. First, we replaced FLORES-200 \citep{nllb2022,goyal2022flores,guzman2019two} with FLORES+\footnote{\url{https://huggingface.co/datasets/openlanguagedata/flores_plus}} \citep{barrault-etal-2019-findings, nllb2022}, its community-maintained successor, which contains the same source sentences but corrects errors in a number of translations. We also excluded XCOMPS \citep{he-etal-2025-xcomps} for reasons given in Section~\ref{sec:finetune}. 

\subsection{Training Data}
Building on OPUS12 \citep{yang2025anything}, we construct three multilingual parallel corpora that vary in linguistic diversity and scale. \parallelten\ covers 10 languages from 6 families, including Arabic, Chinese, English, French, German, Finnish, Polish, Korean, Russian, and Turkish. Each language contributes approximately 20M English-aligned words.  \parallelbig\ and \parallelbigger\ are two multi-parallel corpora for Arabic, Chinese, and English, with approximately 100M and 380M English words, respectively. They allow us to examine whether tokenization and linguistic effects remain stable under larger-scale training regimes. 

To improve the quality of the training data, we exclude web-crawled corpora such as CCAligned \citep{el-kishky-etal-2020-ccaligned} and ParaCrawl \citep{banon-etal-2020-paracrawl} during data sampling, due to documented data quality issues \citep{kreutzer-etal-2022-quality,van-noord-etal-2025-quality}, and we also postprocess the sampled data. The corpora we built reflect a trade-off between linguistic diversity and scale: to guarantee that every sentence is available in all languages, the more languages are included, the smaller the shared corpus becomes. Detailed construction procedures and postprocessing steps are documented in Appendix~\ref{sec:parallel-corpus}. To the best of our knowledge, no existing fully parallel corpus offers both comparable typological diversity and a larger amount of parallel data per language than \parallelten.

\subsection{Models \& Hyperparameters}
We use \texttt{GPT2-small} \citep{radford2019language}, a widely used decoder-only Transformer architecture in NLP research. At our training data scale, it achieves lower validation loss than smaller model variants. In scaling experiments, we additionally train \texttt{GPT2-medium} (see Table~\ref{tab:model-config}). Each model is trained separately per language for 10 epochs to ensure that they receive roughly the same amount of semantic information during training.\footnote{To ensure that no language is systematically disadvantaged by undertraining or overfitting, we track the relative reduction in dev loss during the final epoch of training. Across all language models, the reduction is below 0.2\%, suggesting that dev loss has largely plateaued by the end of training.} The training follows the hyperparameter settings of \citet{chang2024goldfish}, with a batch size and context length of 128. Alternative settings were explored in a pilot study but led to overfitting within 10 epochs. All final hyperparameters are reported in Appendix~\ref{appendix:hyperparameter}. We refer to these models as the ParalleLM model suite.

\subsection{Tokenization}
We manipulate two aspects of tokenization: the tokenizer and the vocabulary size.

\paragraph{Tokenizer}
We compare three tokenizers---BPE \citep{sennrich-etal-2016-neural} , Unigram \citep{kudo-richardson-2018-sentencepiece}, and SuperBPE \citep{liu2025superbpe}.
The three differ along two dimensions.
BPE and Unigram share the same whitespace-based pretokenization; thus, comparing between them reveals the effect of tokenization \emph{algorithm}.
BPE and SuperBPE share the same algorithm but differ in terms of \emph{pretokenization}. In a first phase, SuperBPE learns subwords within whitespace-separated word boundaries and then in the second phase lifts this constraint, allowing tokens that span whitespace (e.g., multi-word expressions). This contrast is of particular interest typologically, because the role of whitespace differs across languages, for instance in languages with long agglutinative words (e.g., Finnish, Turkish) or without whitespace between words (e.g., Chinese).

\paragraph{Vocabulary size}
We train each tokenizer with five vocabulary sizes: 8,192, 32,768, 49,152, 65,536, 81,920. Rather than scaling the vocabulary to a fixed fraction of the number of word types in each language \citep{mielke-etal-2019-kind}, we use the same absolute sizes for all languages to enable controlled cross-linguistic comparison.

\subsection{Evaluation}

\newcommand{\mcolor}{black}
\newcommand{\token}{\textcolor{\mcolor}{\ensuremath{t}}\xspace}
\newcommand{\tokens}{\textcolor{\mcolor}{\ensuremath{\textbf{t}}}\xspace}
\newcommand{\idx}{\textcolor{\mcolor}{\ensuremath{i}}\xspace}
\newcommand{\currtok}{\textcolor{\mcolor}{\ensuremath{\token_{\idx}}}\xspace}
\newcommand{\prevtoks}{\textcolor{\mcolor}{\ensuremath{\tokens_{<\idx}}}\xspace}
\newcommand{\condp}{P(\currtok \mid \prevtoks)}

\begin{table*}[t]
\centering
\small
\caption{Overview of tasks and datasets. The split for fine-tuning tasks is parallel across all ten languages. All models are pretrained on parallel data per language.}
\label{tab:tasks}
\begin{adjustbox}{max width=\textwidth}
\begin{tabular}{l p{2.7cm} l r r r p{3cm}}
\toprule
\textbf{Type} & \textbf{Task} & \textbf{Dataset} & \textbf{Train} & \textbf{Dev} & \textbf{Test} & \textbf{Split} \\
\midrule
\rowcolor{gray!15}
\multicolumn{7}{l}{\textit{Fine-tuning}} \\
\makecell[l]{Sentence-pair\\classification}
 & NLI & XNLI \citep{conneau-etal-2018-xnli} & 5.2k & 0.75k & 1.5k & Re-split XNLI by premise (pairs) \\
\midrule
\multirow{2}{*}{\shortstack[l]{Single-sequence\\Classification}}
 & Intent classification & MASSIVE \citep{fitzgerald-etal-2023-massive} & 11.5k & 2.0k & 3.0k & Official (utterances) \\
 & Topic classification & SIB-200 \citep{adelani-etal-2024-sib} & 701 & 99 & 204 & Official (sentences) \\
\midrule
\multirow{1}{*}{\shortstack[l]{Token\\Classification}}
 & POS tagging &  PUD \citep{zeman-etal-2018-conll}  & 700 & 100 & 200 & 5-fold cross validation \\
 \midrule 
\makecell[l]{Structure\\Prediction} & Dependency parsing & PUD \citep{zeman-etal-2018-conll} & 700 & 100 & 200 & 5-fold cross validation\\
\midrule
\rowcolor{gray!15}
\multicolumn{7}{l}{\textit{Zero-shot}} \\
\multirow{5}{*}{\shortstack[l]{Language\\Modeling}}
 & \multirow{4}{*}{NLL} & In-domain test & -- & -- & 40k & -- \\
 & & FLORES+ (news,wiki) & -- & -- & 1,009 & devtest split\\
 & & PUD (news, wiki) & -- & -- & 1k & -- \\
 & Minimal pairs & MultiBLiMP \citep{jumelet2025multiblimp} & -- & -- & -- & Not parallel \\
\midrule
\multirow{1}{*}{Generation}{KS} 
 & & In-domain test & -- & -- & 40k & -- \\
\bottomrule
\end{tabular}
\end{adjustbox}

\end{table*}

We evaluate models on 3 zero-shot tasks and 5 fine-tuning tasks designed around parallel or comparable benchmarks, measuring language modeling, generation, grammatical knowledge, and structural representation. Table~\ref{tab:tasks} provides an overview of the tasks. 

\subsubsection{Zero-shot tasks}
\paragraph{Negative log-likelihood (NLL)}

NLL corresponds to the sum of token-level negative log probabilities (i.e., token-level surprisal) over a sequence, i.e.,  $-\sum_{i=1}^{\ensuremath{n}} \ln (\condp)$. \citet{yang2026apples} argue that sequence-level NLL provides a fairer comparison across languages, and is less influenced by tokenization, encoding, or language scripts. If the languages are equally learnable and encode comparable information, we expect sequences conveying the same content to have similar probabilities, and thus similar NLL values. This metric has been used in several cross-linguistic studies, such as \citet{nllb2022}, \citet{lin2024mala}, and \citet{chang2024goldfish}. NLL is computed on three parallel datasets: (i) the held-out test split of the respective training corpus, (ii) FLORES+ \citep{nllb2022,maillard-etal-2024-findings}, and (iii) PUD \citep{zeman-etal-2018-conll}. In our test setting, the evaluation data are parallel across languages.


\paragraph{Kolmogorov-Smirnov (KS) Metric}
We adopt the KS-based rank-frequency metric ($KS_p$) of \citet{meister-cotterell-2021-language} to quantify how closely model-generated text matches the distributional properties of natural language. In our experiment, for each model, we sample 40k sentences using top-$k$ sampling ($k=50$, temperature = 1.0).
We lowercase all whitespace-separated tokens and compute empirical token frequencies (for Chinese, we use each character as a token). These counts are rank-sorted, and the top 10k ranks are retained. Let $p(k)$ and $q(k)$ denote the normalized rank-frequency distributions for the $k^{th}$ most frequent words from the model output and the test set, respectively. The KS distance is then defined as the supremum of the absolute difference between their cumulative distributions:
\begin{equation}
    KS_p = \sup_{1 \le k \le K} \left| \sum_{i=1}^{k} p(i) \;-\; \sum_{i=1}^{k} q(i) \right|,
\end{equation}

\noindent where $K = 10{,}000$. The KS distance lies in $[0,1]$, with lower values indicating a closer match between the model-generated and natural rank–frequency distributions.



\paragraph{MultiBLiMP Accuracy (ACC)}
We use MultiBLiMP \citep{jumelet2025multiblimp} to test models' grammatical knowledge, specifically in subject-verb agreement, a phenomenon shared by most languages in the world. The benchmark contains minimal pairs for 101 languages. We report accuracy on each language's test set. Although MultiBLiMP contains some parallel minimal pairs, only five are shared across all eight of our languages that it covers. To check that results on the non-parallel MultiBLiMP align with those on parallel minimal pairs, we constructed Multi-Para-BLiMP, a set of just 89 minimal pairs that are parallel across six languages (Arabic, German, Russian, French, Finnish, and Polish). Model accuracy on Multi-Para-BLiMP correlates strongly with accuracy on the full MultiBLiMP sets (Spearman’s $\rho = 0.81$ across 90 models), and the correlation remains above $\rho = 0.74$ when each language is left out in turn.\footnote{As Chinese and Korean lack subject--verb agreement, we use the verb-phrase category of ZhoBLiMP \citep{liu2026systematic} for Chinese and exclude Korean from the MultiBLiMP evaluation.}

\subsubsection{Fine-tuning tasks}
\label{sec:finetune}
For each fine-tuning task, we tune the learning rate and batch size separately for each model configuration, i.e., each combination of language, tokenization, and vocabulary size. The search space contains 9 learning rates from $1\times10^{-6}$ to $5\times10^{-4}$ and 7 batch sizes from 2 to 128. We start from a $3\times3$ grid and then expand it locally: whenever a neighboring learning rate or batch size of the current best configuration has not been evaluated, we evaluate it, and we repeat this until all neighbors of the best configuration have been evaluated. We select the hyperparameter setting that gives the best performance score on the validation set and fine-tune each model with five random seeds, using early stopping on validation loss with a patience of three epochs (maximum 30 epochs). To prevent tokenizer-dependent truncation, we remove from each task every item that exceeds 128 tokens in any language under the three tokenizers with a vocabulary of 8,192, which produces the longest sequences among the tokenizers we consider. Items are removed from all languages, so that the evaluation sets remain parallel.\footnote{In each language, fewer than five items per task exceed this limit.} We report the mean test performance across seeds in the analysis. 

\paragraph{Natural language inference (NLI)}
NLI is a sentence-pair classification task: given a premise and a hypothesis, the model predicts whether the premise entails, contradicts, or is neutral with respect to the hypothesis. We build our data from XNLI \citep{conneau-etal-2018-xnli}, which covers 15 languages, seven of which are in our language set. Because the XNLI training set is machine-translated and its quality varies across languages, we use only the human-translated development and test sets (about 7,500 pairs per language). For Korean, we use the corresponding portion of KorNLI \citep{ham-etal-2020-kornli}, whose development and test sets are manual translations of the XNLI data. For Finnish and Polish, which have no counterpart, we translate the English premises and hypotheses with the Google Cloud Translation API.\footnote{The Finnish and Polish benchmarks are not manually judged by native speakers, but we did not observe a disadvantage of machine translation (see \Cref{fig:languagewise}). They are made public in the same OSF repository.} We then split the remaining pairs into training, validation, and test sets (70:10:20), grouping pairs by premise so that no premise appears in more than one split.

\paragraph{Intent classification}
We use MASSIVE \citep{fitzgerald-etal-2023-massive}, in which each utterance is assigned one of 60 intent labels. MASSIVE covers all languages in our study, and its utterances are translated or localized\footnote{E.g., some entities will be replaced with a more well-known but related entity in the culture of the language.} from the same English source manually, so the data are parallel across languages. The produced data is then verified by three annotators. We use the official training, validation, and test splits (11.5k/2k/3k utterances).

\paragraph{Topic classification}
We use SIB-200 \citep{adelani-etal-2024-sib}, which annotates sentences from FLORES-200 with seven topic labels. Since FLORES-200 is professionally translated from English, the data are parallel across languages. We use the official training, validation, and test splits (701/99/204 sentences).

\paragraph{Part-of-speech (POS) tagging}
POS tagging assigns a part-of-speech tag to each word. For evaluation, we use the Parallel Universal Dependencies (PUD) treebanks \citep{zeman-etal-2018-conll}, which consist of the same 1,000 sentences in each language. Since PUD provides no training data, we construct the training, development, and test sets using PUD with the ratio of 7:1:2. Because PUD is small, we use 5-fold cross-validation for a more stable result. We evaluate a model's performance with accuracy, excluding words whose
gold tag is \texttt{PUNCT}, \texttt{SYM}, or \texttt{X}.

\paragraph{Dependency parsing}
Dependency parsing assigns each word a syntactic head and a relation label. We use the same training, development, and test data as for POS tagging, and a biaffine parser \citep{dozat2016deep} on top of the same encoder (backbone monolingual model and BiLSTM). For the same reasons as above, we evaluate models using 5-fold cross-validation. 

Following \citet{nivre-fang-2017-universal}, we evaluate labeled attachment on content words (CLAS), which excludes function-word relations and punctuation. To further improve cross-lingual comparability, we also exclude relations whose analysis is largely determined by annotation conventions rather than by cross-linguistically comparable head--dependent relations: coordination (\texttt{conj}), multiword expressions (\texttt{fixed}, \texttt{flat}, \texttt{compound}), loose joining relations (\texttt{list}, \texttt{parataxis}), and special relations (\texttt{orphan}, \texttt{goeswith}, \texttt{reparandum}).

\paragraph{Benchmarks considered but not used}
We considered XCOMPS \citep{he-etal-2025-xcomps} for both zero-shot evaluation and fine-tuning settings. In the zero-shot setting, models trained on 20M words perform close to chance (53.3\% for English and 51.0\% for Chinese, with chance at 50\%), leaving little room for cross-lingual comparisons. Fine-tuning yielded a clearer signal on English ($\sim$70\% on held-out concepts), but inspection of the non-English data revealed certain translation problems, including misaligned items, missing subjects, mistranslated properties across pairs. Since these errors vary in frequency across languages, they would confound cross-lingual comparisons, and re-translating and verifying the dataset for nine languages is labor-intensive and thus beyond the scope of our study. XQuAD \citep{artetxe-etal-2020-cross} does not cover French, Korean, Polish, or Finnish, provides no training data in the target languages, and contains passages that far exceed our models' 128-token context window. Finally, we considered named entity recognition and sentiment analysis. The only NER resource covering all ten languages, WikiANN \citep{pan-etal-2017-cross}, is automatically annotated and not parallel, and we could not identify a sentiment benchmark with parallel data in all ten languages. Another benchmark for NLL is BOUQuET \citep{omnilingual2026,andrews-etal-2025-bouquet} which covers over 270 languages\footnote{\url{https://huggingface.co/datasets/facebook/bouquet}}, but its Arabic data is Egyptian Arabic rather than Modern Standard Arabic.

\begin{figure}
\includegraphics[width=0.7\linewidth]{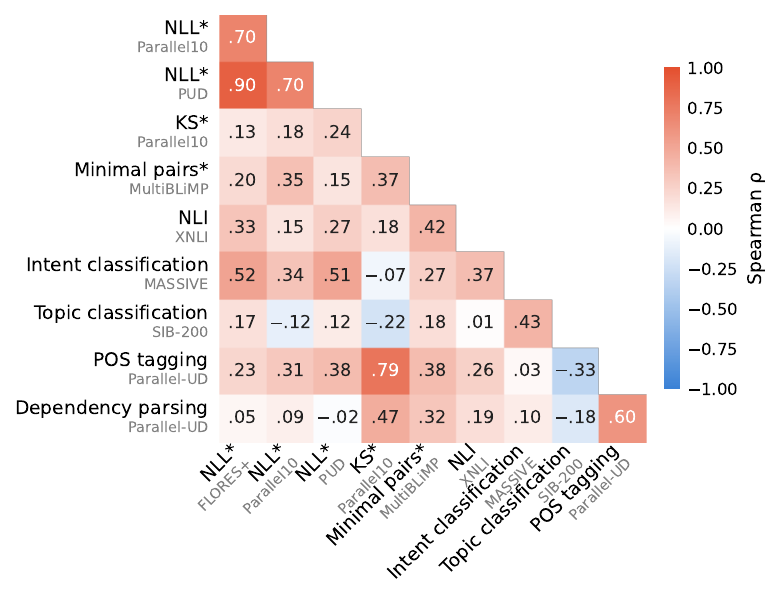}
    \caption{Spearman's rank correlation between metrics across the 150 models trained on \parallelten{} (10 languages $\times$ 3 tokenizers $\times$ 5 vocabulary sizes). Metrics are oriented so that higher values indicate better performance (NLL and KS are negated), so positive correlations mean that two metrics rank models similarly. NLL is shown separately for the in-domain test split, FLORES+, and PUD. $*$: Zero-shot evaluation; all other tasks involve fine-tuning.}
    \label{fig:correlation}
\end{figure}

\subsection{Summary}
In total, we train 150 monolingual models on \parallelten\ (10 languages $\times$~3 tokenization algorithms $\times$~5 vocabulary sizes) and 72 models on \parallelbig\ and \parallelbigger\ for scaling experiments (2 model sizes $\times$~ 3 languages $\times$~ 3 tokenization algorithms $\times$~ 2 vocabulary sizes $\times$~ 2 training datasets). Training data quantity is held constant within each configuration. Models are evaluated on 8 main tasks including zero-shot and fine-tuning tasks.

\section{Main Results}

\subsection{Correlation Between Metrics}

We first compute Spearman’s rank correlations between all pairs of evaluation metrics across 150 models trained on \parallelten~(Figure~\ref{fig:correlation}). Our analysis reveals largely positive, but moderate-to-weak correlations among most of the metrics ($\rho <0.6$). Topic classification on SIB-200 shows weak negative correlation with UD POS tagging, UD parsing, and NLL on the in-domain test split. The strongest correlations are among NLL on the three test sets, as expected, since they measure the same capability. This lack of strong correlation suggests that different evaluation methodologies can yield different model rankings, in line with previous findings \citep{hu-etal-2020-systematic,liu2023same}. These findings suggest that relying on a single metric may provide an incomplete picture of model quality.

\subsection{Systematic Performance Gaps Persist Under Controlled Conditions}
\label{sec:rq1}

\begin{figure}
    \centering
    \includegraphics[width=\linewidth]{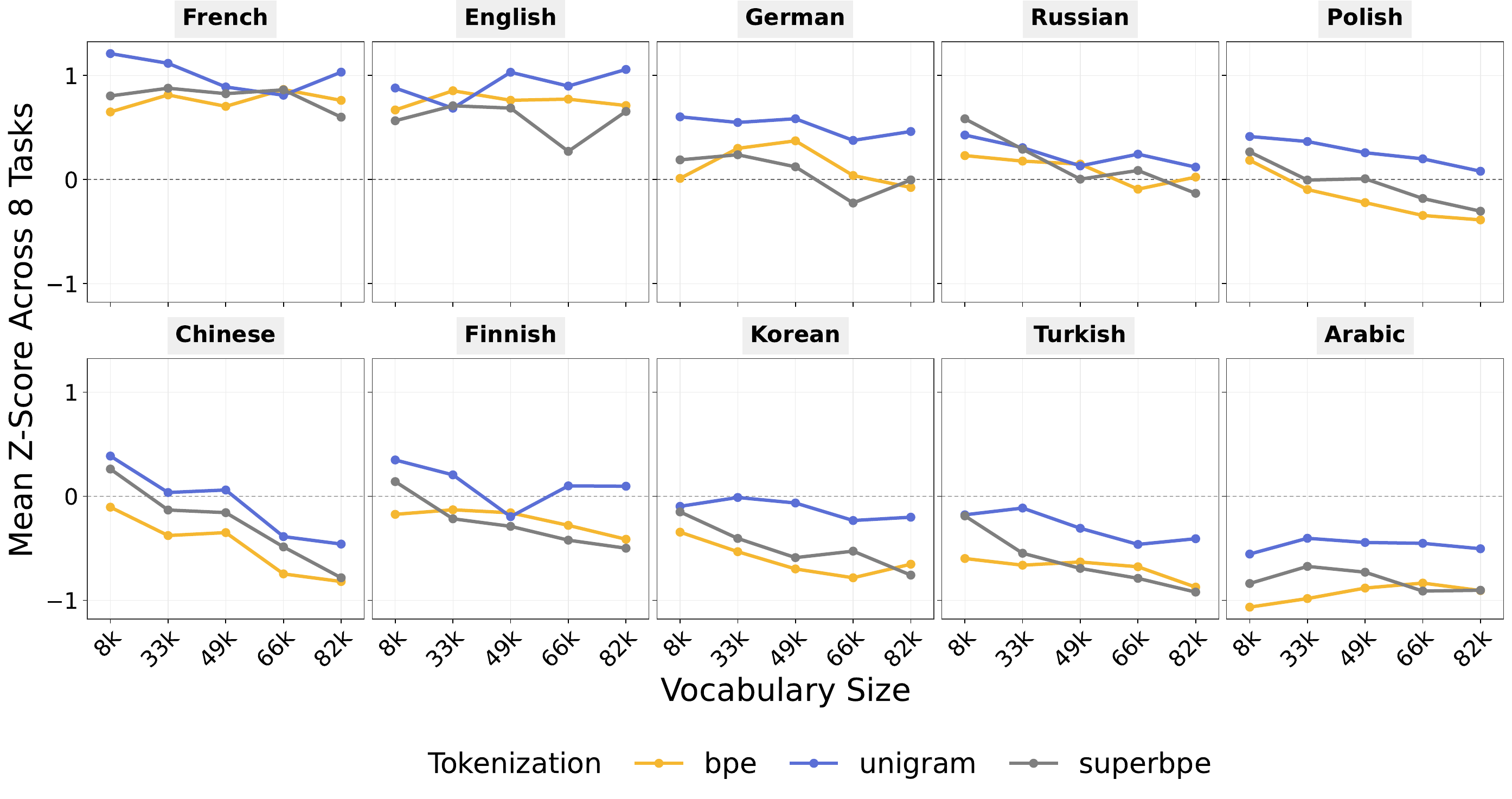}
    \caption{An overview of language rankings based on aggregated \texttt{z}-scores across 8 tasks (three NLL results are averaged before metric aggregation). Languages are ordered with respect to the \emph{max} aggregate score obtained from any setting.}
    \label{fig:lang-rank}
\end{figure}

Because the metrics are generally only weakly correlated, we analyze the results in two complementary ways. First, as a holistic measure of performance, we standardize each task’s scores across all models ($z$-scores, with signs flipped where lower is better, so that higher always means better) and average them across tasks. For NLL, which is evaluated on several datasets, we standardize within each dataset, average across datasets, and standardize the average again to obtain a single task-level $z$-score, so that it does not receive more weight. This composite score allows us to compare languages in terms of their overall intrinsic \emph{and} extrinsic task abilities (\Cref{fig:lang-rank}). As a more fine-grained measure, because different tasks capture different aspects of model behavior and may reveal different cross-linguistic patterns, we also examine each task separately (\Cref{fig:languagewise} in the Appendix).

Overall, across languages, Unigram tokenization leads to higher mean scores, which is also observed in other studies on different languages \citep{bostrom-durrett-2020-byte,vemula-etal-2025-rethinking}. Different languages have different optimal tokenization settings, with smaller vocab size generally leading to better performance, something expected given our small training data size. Notably, there is a systematic gap across languages, with French and English showing the overall best performance and Arabic and Turkish the worst. Note that the highest mean \texttt{z}-score obtained by a Korean model is lower than the lowest mean \texttt{z}-score obtained by any French or English model. Paired $t$-tests with Holm correction show 
that most language pairs differ significantly; exceptions are largely between typologically similar languages (e.g., English-French, Russian-Polish; see Figure~\ref{fig:t-test} for more details).


\subsection{The gap persists at scale}
\begin{figure}
    \centering
    \includegraphics[width=\linewidth]{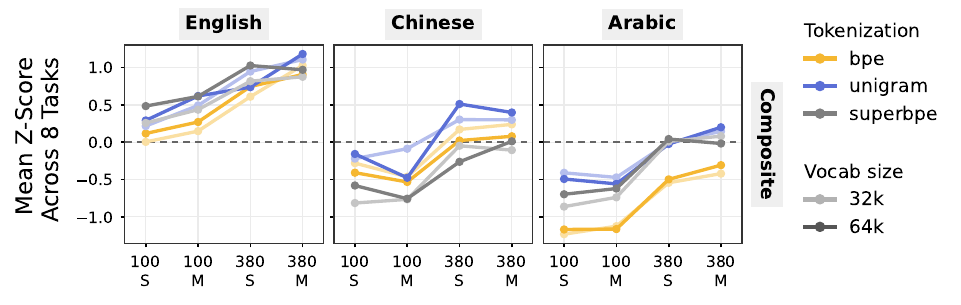}
    \caption{Language ranking in a scaled setting. S and M denote \texttt{GPT2-small} and \texttt{GPT2-medium}; the numbers give the amount of training data in English words (100M or 380M). For NLL, only PUD and FLORES+ are included, so that models trained on different corpora are evaluated on the same text. The cross-linguistic gaps persist after the training data is scaled up.}
    \label{fig:scale}
\end{figure}

To examine whether cross-linguistic performance gaps persist at scale, we train \texttt{GPT2-small} and \texttt{GPT2-medium} on larger parallel corpora (\parallelbig{} and \parallelbigger{}). For NLL, we use the FLORES+ devtest split and PUD, excluding the in-domain test split so that models trained on different amounts of data are evaluated on the same text. \Cref{fig:scale} shows the results. The three languages are ordered as in the main experiment, and paired $t$-tests show significant differences between all three language pairs after Holm correction ($p < 0.01$). The gaps are large: Arabic models trained on parallel data corresponding to 380M English words barely match English models trained on only 100M words. 

\section{Where does the cross-linguistic gap come from?}

In this section, we test four sets of hypotheses about the factors driving cross-linguistic differences in performance. Hypotheses 1–3 concern preprocessing and data representation design factors, whereas Hypothesis 4 is multi-faceted and concerns whether languages’ typological features predict performance.

We supplement our preregistered analyses in two ways. First, we conduct additional analyses for Hypotheses 1, 2, and 4 and introduce a new hypothesis (Hypothesis 3). Second, we conduct a complementary typological analysis for Hypothesis 4 using Grambank \citep{skirgardGrambankRevealsImportance2023}. Grambank groups typological features into five theoretically motivated dimensions, allowing us to examine typological variation systematically beyond the individual features selected in our preregistration. The results based on the preregistered features are consistent with those reported here. We also made two more changes to our preregistration, which we describe and justify in Appendix~\ref{preregistration}.

\subsection{Hypothesis 1: Better tokenizers improve model performance}
\paragraph{Hypothesis} As discussed in \Cref{tokenization}, tokenizers have been shown to affect model performance \citep{lopardo-etal-2026-single}. As the same tokenization configuration can yield different results in different languages, we therefore hypothesize that higher tokenizer quality is associated with better model performance.

\paragraph{Experiment} In this study, we analyse four measures that capture different aspects of tokenizer quality and examine their correlation with model performance across languages.
\textbf{Corpus Token Count} \citep[CTC;][]{schmidt-etal-2024-tokenization} refers to the number of tokens a tokenizer produces in a given corpus. This metric measures how well a tokenizer compresses the information\footnote{Another commonly used measure for tokenizer compression is fertility \citep{rust-etal-2021-good}, which measures the average subtokens per word. However, as Chinese in our language sample does not have a well-defined notion of \textit{word}, we stick with a global compression quality using CTC. Additionally, CTC is comparable across languages when calculated with parallel text, whereas fertility is never comparable.}. The lower the CTC, the better the quality of the tokenizer, as the tokens represent more information \citep{galle-2019-investigating, goldman-etal-2024-unpacking}. Previous studies have shown a weak-to-moderate positive correlation between compression and model performance in various downstream tasks \citep[e.g.,][]{lopardo-etal-2026-single,rust-etal-2021-good}. \textbf{Rényi Entropy} \citep{zouhar-etal-2023-tokenization} measures token distribution uniformity. The higher the entropy, i.e., the more uniform the token distribution, the better the tokenizer quality. \citet{zouhar-etal-2023-tokenization} finds that Rényi Entropy is strongly correlated with downstream machine translation tasks. To calculate Rényi Entropy of tokenizers in our experiment, we use \texttt{tokenization-scorer} from \citet{zouhar-etal-2023-tokenization} with the recommended setting ($\alpha$=2.5). \textbf{Zipfian Distribution} Last, word frequencies in natural language approximately follow Zipf's law. Recent work \citep{lotz-etal-2025-beyond,he-etal-2025-pre} reports an association between more Zipf-like token distributions and better language model performance. This contrasts with \citet{zouhar-etal-2023-tokenization}, who argue for a more uniform distribution. We characterize token distributions by fitting
\[
\log f(r)=b-\alpha\log r,
\]
where $r$ denotes token frequency rank and $f(r)$ denotes the corresponding frequency. We report the \textbf{exponent $\alpha$} and \textbf{the coefficient of determination $R^2$}. Larger values of $\alpha$ indicate a steeper frequency decline and greater concentration among frequent tokens, while higher $R^2$ values indicate a closer fit to a power law in log-log space.

\paragraph{Analysis \& Results}
We compute all four metrics on the test split of \parallelten\ and run Spearman's rank correlations with mean $z$-score of each model. The results are shown in \Cref{fig:tokenizer_quality} and task-level results are reported in Appendix~\ref{sec:task-specific} (Figures~\ref{fig:ctc}–\ref{fig:zipf_r2}).\footnote{For the Zipfian analyses, we exclude the Chinese Unigram tokenizer with an 8,192-token vocabulary, whose rank–frequency distribution is poorly fit by a power law ($R^2=0.85$). We remove this data point from the two Zipfian analyses.} 

\begin{figure}
    \centering
\includegraphics[width=\linewidth]{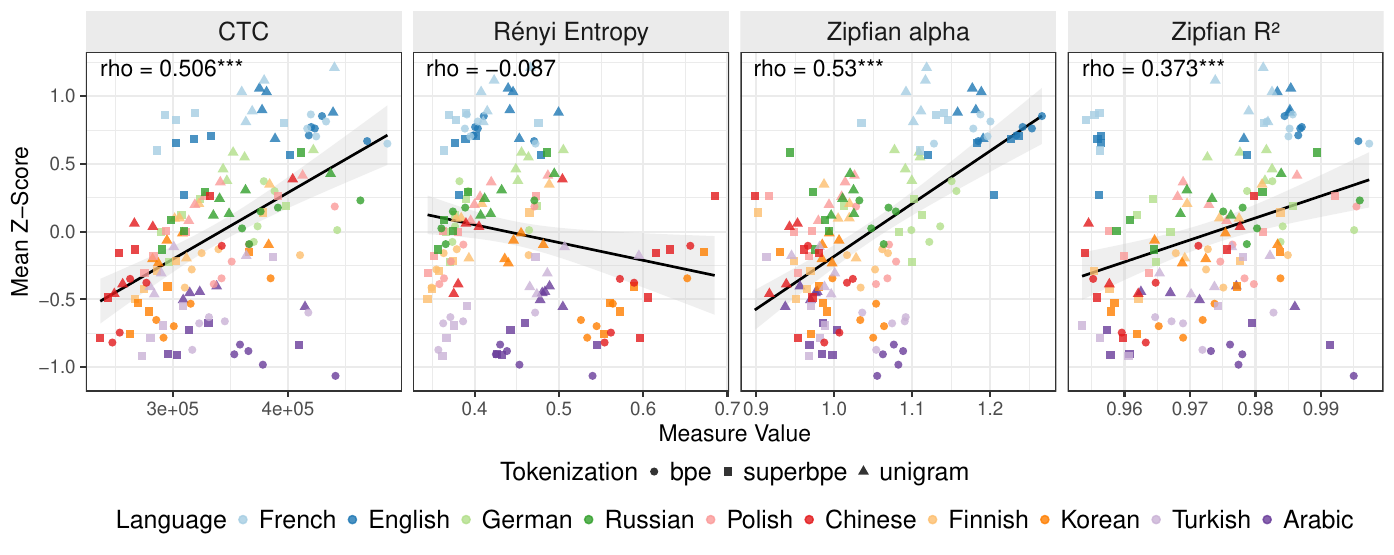}
    \caption{Spearman's Rank Correlation between tokenizer quality and model performance measured by the mean \texttt{z}-score across 8 tasks over the 150 models trained on \parallelten. Stars indicates the p value after Holm correction for multiple comparisons ($^{*}p < .05$, $^{**}p < .01$, $^{***}p < .001$). Tokenizer quality measures except for Rényi Entropy are moderately correlated with model performance.}
    \label{fig:tokenizer_quality}
\end{figure}

First, overall, higher CTC (less compressed tokenization) is associated with better performance, contrary to \citet{rust-etal-2021-good}, and Rényi entropy shows no strong correlation with performance, contrary to \citet{zouhar-etal-2023-tokenization}. \citet{cognetta-etal-2024-two} also pointed out the limitation of Rényi entropy as a tokenizer quality predictor. \citet{schmidt-etal-2024-tokenization} similarly find that better compression does not reliably translate into better performance. We show similar findings as \citet{he-etal-2025-pre} that more Zipfian-like distributions are correlated with better performance. We also observe that more skewed Zipfian distribution shows better performance. This pattern is more obvious in fine-tuning tasks but is opposite in zero-shot tasks (\Cref{fig:zipf}). One possible explanation is that benchmarks consist largely of frequent words, which receive richer representations when they dominate the distribution and thus benefit more from fine-tuning.

Second, from a task-specific perspective, we find that the correlation between tokenizer quality and the model performance varies across tasks and languages. For example, for NLL, we find that higher CTC (worse compression) correlates with worse performance in most languages, but not in Finnish, Chinese, and Korean. Higher CTC is likewise associated with worse UD parsing in all languages, but with better performance on the sequence classification tasks. Consistent with \citet{lopardo-etal-2026-single}, the relation between tokenizer metrics and performance is not straightforward but depends on task and language. We extend this finding to a more typologically diverse set of languages under less-controlled conditions below in Section \ref{sec:goldfish}.

Finally, it is important to note that although tokenizer quality can partially explain differences in performance between language models, it cannot explain the relative rankings between languages. For languages such as French, Polish, and Turkish, although some tokenizers share similar metric values, the rankings remain stable.

\subsection{Hypothesis 2: More training steps improve language model performance}
\label{h2}
\paragraph{Hypothesis} As shown in \Cref{fig:tokenizer_quality}, larger CTC is associated with better model performance. One possible explanation is that training for a fixed number of epochs gives more optimization steps to models trained on a corpus with larger CTC. In our experiments, all models are trained for 10 epochs, making the same number of passes over their training corpora. However, with context length and batch size held constant, variable CTC produces different numbers of batches per epoch for each language. For languages with higher (i.e. less compressive) CTC, they receive more parameter updates and potentially better performance.

\paragraph{Experiments} To test this hypothesis, we conducted two experiments. 

In Experiment 1, we examined the training trajectory of the best-performing model for each language. Specifically, we evaluated checkpoints saved after each epoch and used the training logs to map each checkpoint to its cumulative number of training steps. We then compared performance across languages at step counts for which they were trained on equivalent amounts of data. If differences in training steps help explain the observed performance differences, we expect the gaps between models to narrow at similar step counts.

In Experiment 2, we adjusted vocabulary size and batch size separately to obtain comparable training step counts across languages. First, we adjusted the vocabulary size for each language and tokenization setting to obtain similar CTCs across training corpora. With the number of epochs, context length, and batch size held constant, this gives models across languages similar numbers of training tokens and parameter updates ($\sigma=814; CV=4.81\%$). Second, we adjusted the batch size for a well-performing model in each language to obtain similar numbers of training steps while keeping its training corpus and tokenization unchanged. The resulting step counts are closely matched across languages ($\sigma=497; CV=2.73\%$). Details of these manipulations are provided in \Cref{tab:vocab-size,tab:batch-size}.  If training step differences help explain the observed performance gaps, we expect these gaps to narrow under both interventions.

\paragraph{Analysis \& Results}
\begin{figure}[t]
    \centering
    \begin{subfigure}[t]{0.32\linewidth}
        \includegraphics[width=\linewidth]{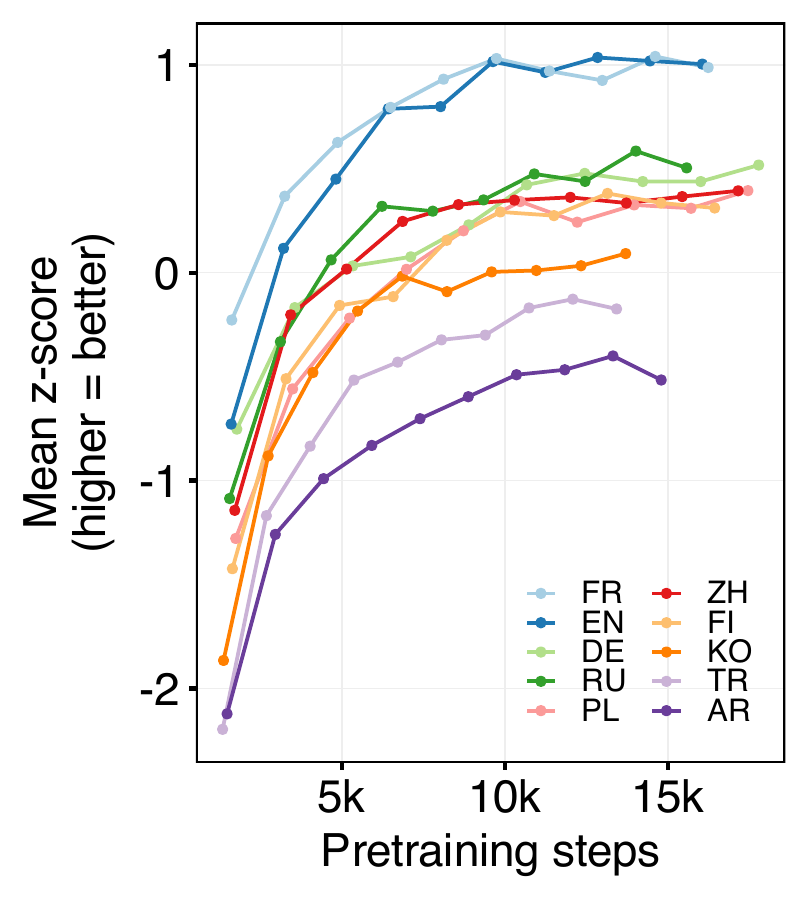}
        \caption{Checkpoints aligned by training steps}
        \label{fig:traj-optimal}
    \end{subfigure}\hfill
    \begin{subfigure}[t]{0.32\linewidth}
        \includegraphics[width=\linewidth]{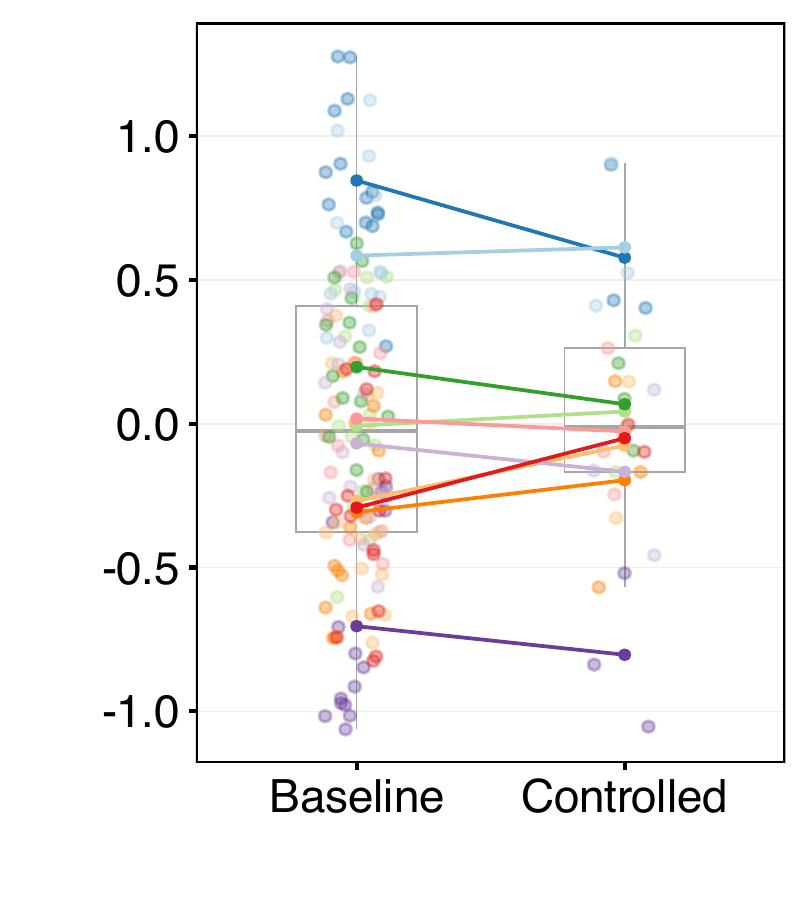}
        \caption{Vocabulary size controlled}
        \label{fig:traj-vocab}
    \end{subfigure}\hfill
    \begin{subfigure}[t]{0.32\linewidth}
        \includegraphics[width=\linewidth]{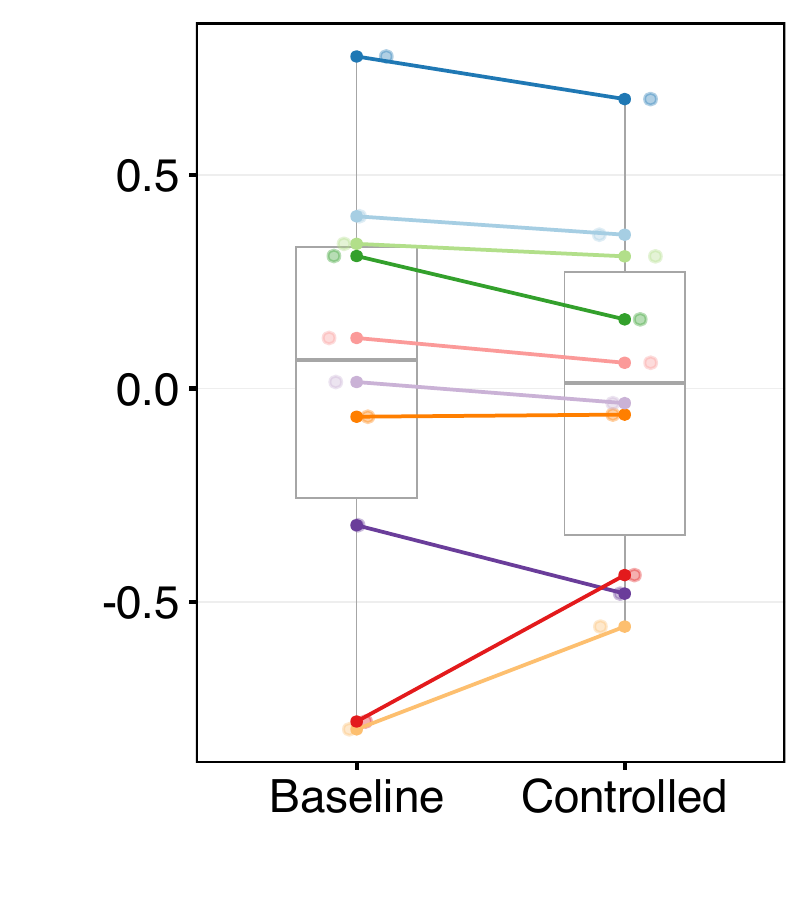}
        \caption{Batch size controlled}
        \label{fig:traj-batch}
    \end{subfigure}
    \caption{Model performance when the number of training updates is controlled in three ways: by comparing checkpoints at the same training step, by adjusting the vocabulary size, and by adjusting the batch size. In the last two settings, the gaps between languages narrow, but in all three settings they persist and the ranking of languages remains stable.}
    \label{fig:trajectories}
\end{figure}

The results are plotted in \Cref{fig:trajectories} (Experiment 1: \Cref{fig:traj-optimal}, Experiment 2: \Cref{fig:traj-batch,fig:traj-vocab}). The learning trajectory of each task can be found in \Cref{fig:lt_ckpt}.

We observe that across all 3 control settings, the rankings between languages remain relatively stable, despite that the absolute gap between languages appears to be smaller in the training step and CTC control setting (\Cref{fig:traj-vocab,fig:traj-batch}).
For Experiment 1, as shown in \Cref{fig:traj-optimal}, the gap appears at the beginning of training and the rankings are stable. As for Experiment 2, controlling batch size or vocab size reduced between-language variance ($\sigma^2_{vocab}: 0.205 \rightarrow 0.16$, $\sigma^2_{bs}: 0.26 \rightarrow 0.16$), although neither is significant (exact permutation test, one-sided $p_{vcoab}=0.23$, $p_{bs}=0.07$). However, the gap persists, and language rankings remain stable, indicating that changing these pretraining settings can partially mitigate but not eliminate the gaps.

Note that in Experiment 2, the vocab-control setting controls the CTC of the training data. With the same context length and batch size, the experiment yields the same number of update steps across languages as well. However, despite matched update counts, it does not reduce the variance across languages as much as the batch-size control does. This suggests that simply manipulating vocabulary size to equalize CTC is insufficient; vocabulary size must remain appropriate for each language. 

\subsection{Hypothesis 3: Better training data quality makes a better language model}
\label{sec:hypo3}
\paragraph{Hypothesis} Parallel corpora necessarily involve translation. Translated text may differ systematically from original text \citep{nikolaev2020morphosyntactic,riley2020translationese} and can suffer from \textit{translationese}, i.e., the translated text that is heavily influenced by the grammar or the lexicon of the source language. Because English is the most common source language \citep{church2025emerging}, translations into languages that are typologically distant from English may be of lower quality or show stronger source-language interference \citep{nikolaev2020morphosyntactic}. We hypothesize that languages such as Arabic, Turkish, and Korean perform worse because their training data are of lower quality or less natural.


\paragraph{Experiments} To test this, we compare the performance of our optimal parallel model with Goldfish models \citep{chang2024goldfish}, evaluated on our benchmarks. As Goldfish models are trained on natural data without strictly controlling the translation,\footnote{Based on the documentation, we found no evidence of test data contamination.} in this case, if Goldfish shows a similar ranking as our parallel model, it means the impact of translationese on language modeling results may only be minor. However, we cannot rule out the possibility that high-resourced languages for Goldfish model still have higher-quality data. Therefore, to complement our experiment, we asked native speaker volunteers speaking Arabic, French, German, Korean, and Chinese, to evaluate 200 parallel samples under two criteria: \textbf{Strict}, which flags any deviation including meaning changes, missing content, unnatural phrasing, grammatical errors, typos, and machine translation artifacts; and \textbf{Loose}, which flags only severe errors including irrelevant translations, grammatical errors, and typos. We use these ratings as a secondary source to compare data quality across languages. We select these 5 languages because they show large gaps in model performance.

\paragraph{Analysis \& Results} We calculate the Spearman's ranking  correlation between the ParalleLM models and Goldfish models on mean task \texttt{z}-score, finding a strong correlation ($\rho$=0.83). This  aligns with the results reported in \citet{doshi-etal-2024-pretraining} who find that using translationese leads to similar task performance as non-translated clean data. \citet{mielke-etal-2019-kind} also show that translationese is not necessarily easier or harder to model. The overall and task-specific results are visualized in \Cref{fig:parallel_vs_goldfish}. Error rates from our human annotations are reported in \Cref{tab:data_quality}, and are relatively low across languages. Crucially, data quality rankings do not correlate with model performance rankings, suggesting that data quality is not a significant confounding factor in our results.

\begin{table}[t]
\small
\centering
\begin{tabular}{lcc}
\toprule
Language & Strict & Loose \\
\midrule
Arabic  & 16/200 & 8/200 \\
French  & 16/200 & 6/200 \\
German  & 18/200 & 5/200 \\
Korean  & 21/200 & 5/200 \\
Chinese & 15/200 & 3/200 \\
\bottomrule
\end{tabular}
\caption{Error rates under strict and loose evaluation settings. All languages show similar error rates under the two settings.}
\label{tab:data_quality}
\end{table}

\subsection{Hypothesis 4: Certain languages or typological features are harder to model}

We test this hypothesis in two steps. First, we ask whether language is a significant predictor of performance once tokenization and vocabulary size are accounted for (\Cref{sec:mixed}). After observing significant by-language variation, we next decompose languages into typological features to ask which properties drive the differences. For this second step, we contrast two accounts. Under the \emph{featural difficulty} account, certain typological properties make a language harder to model; performance should then track the values of the features themselves. Under the \emph{English similarity} account, languages are easier to model the more they resemble English. With a sample of only ten languages, the second step has limited statistical power, so we test whether there is a consistent effect direction in leave-one-out analysis and check the consistency of our findings when evaluating on a broader set of languages using Goldfish models with non-parallel but size-comparable training data.

\subsubsection{Hypothesis 4.1: Some languages are harder to model}
\label{sec:mixed}
\begin{figure}
    \centering
    \includegraphics[width=\linewidth]{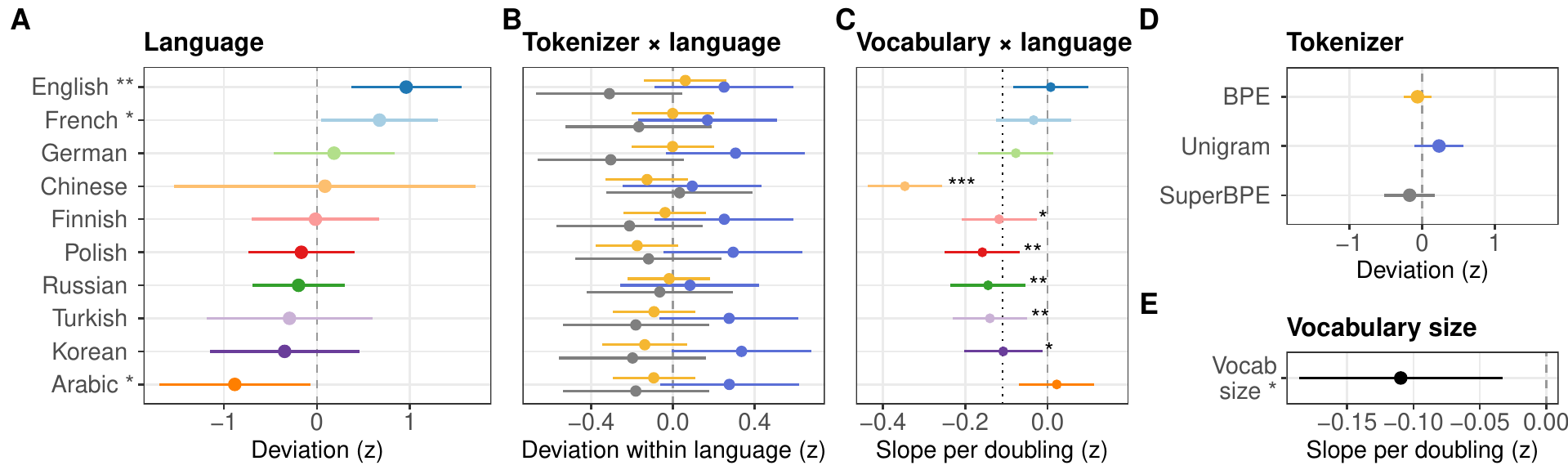}
    \caption{Mixed-effects model results for Hypothesis 4.1. Bars represent 95\% CI. Panel A shows the main effect of language. Panels B and C show language-specific simple effects of tokenization algorithm and vocabulary size, respectively. Panels D and E show their corresponding main effects. Language and vocabulary size are significant main effects, whereas tokenizer is not; the tokenizer $\times$ language and vocabulary size $\times$ language interactions are both significant. Detailed results are listed in Appendix~\ref{app:mixed_model}.}
   
    \label{fig:mixed}
\end{figure}

We fit a linear mixed-effects model predicting the $z$-scored performance of each model on each task (averaged over fine-tuning seeds where applicable), with sum-coded categorical predictors.\footnote{\textit{z $\sim$ tokenization $\times$ language + vocab\_size\_log\_c $\times$ language + (tok\_s1 + tok\_s2 + vocab\_size\_log\_c + lang\_s1 + lang\_s2 + lang\_s3 + lang\_s4 + lang\_s5 + lang\_s6 + lang\_s7 + lang\_s8 + lang\_s9 $||$ EvalMetric)}; vocab size is log-transformed. All linear regression models are fit using the \texttt{lme4} package in \texttt{R} \citep{lme}} Main effects are therefore interpreted relative to the grand mean for categorical predictors, with log-transformed vocabulary size centred at its mean. The main results of the mixed-effects model are visualized in \Cref{fig:mixed} and detailed numbers can be found in Appendix~\ref{app:mixed_model}.

Among the main effects, language and vocabulary size are significant predictors by $F$-tests that compare full and ablated models (language: $p = 0.02$; vocab size: $p = 0.01$), whereas tokenizer algorithm is not ($p = 0.20$). Larger vocabularies lowered performance ($\beta = -0.11$ per doubling). A plausible explanation is the limited amount of training data: with a smaller vocabulary, each token occurs more often and is better trained, and, for a fixed number of epochs, the same text yields more tokens and hence more updates. This assumption can be supported by the findings in \Cref{h2}. In terms of simple effects, Unigram performed best on average, but its advantage over BPE and SuperBPE is not significant.

The effects of tokenization and vocabulary size also vary across languages. The tokenizer $\times$ language interaction is significant ($p <0.001$; again by an $F$-test), but varies across languages: relative to its average effect, BPE is more favourable for English ($\beta = 0.123$, $p = 0.02$), whereas SuperBPE is less favourable for English and German and more favourable for Chinese ($\beta = 0.203$, $p = <0.001$). Unigram shows a larger positive effect for several of the languages: German, Polish, Korean, Turkish, and Arabic, which is consistent with prior work that Unigram is better for morphologically rich languages \citep[e.g.,][]{vemula-etal-2025-rethinking}. The interaction of language $\times$ vocabulary size is significant ($p < 0.001$), and also differs across languages: performance in Arabic and English is largely unaffected by vocabulary size, whereas the effect is negative for Chinese. However, except for Chinese ($\beta=-0.23$), these interactions are small (all $|\beta| \le 0.13$ for vocab size) relative to the differences between languages.

In summary, according to the mixed-effects model, tokenization and vocabulary size affect language model performance, but the effect varies across languages. Language is a significant predictor even after accounting for tokenization algorithm, vocabulary size, and their interactions with language. This motivates more fine-grained hypotheses that decompose languages into their typological features.

\subsubsection{Hypothesis 4.2: Certain typological properties make a language harder to model} 

\begin{table*}[t]
\centering
\small
\caption{The five typological dimensions derived from
Grambank for the ten languages in ParalleLM. Feature counts
refer to features with complete coverage across all ten
languages. Higher scores indicate a greater degree of
the property described in each definition.}
\label{tab:grambank_dimensions}
\setlength{\tabcolsep}{5pt}
\begin{tabularx}{\textwidth}{@{}lcXX@{}}
\toprule
\textbf{Dimension} & \textbf{\# Features} &
\textbf{Definition} & \textbf{Examples} \\
\midrule

Word order & 14 &
The extent to which a language exhibits word-order
patterns associated with head-initiality. &
Prepositions, verb-initial clauses, and postnominal
relative clauses. \\
\addlinespace

Locus of marking & 25 &
The extent to which grammatical relations are marked
on heads rather than dependents. &
Argument indexing on verbs and possessive marking on
possessed nouns, as opposed to case marking on arguments
and agreement on modifiers. \\
\addlinespace

Fusion & 65 &
The extent to which grammatical meanings are expressed
through bound morphology rather than free-standing forms. &
Affixes and bound clitics, as opposed to independent
particles and auxiliaries. \\
\addlinespace

Flexivity & 24 &
The extent to which morphological forms exhibit
lexically conditioned variation. &
Suppletion, inflectional classes, gender systems,
and classifier systems. \\
\addlinespace

Informativity & 63 &
The extent to which grammatical meanings are
obligatorily encoded in a language. &
Obligatory marking of tense, number, gender,
and evidentiality. \\

\bottomrule
\end{tabularx}

\end{table*}

To test this, we use a selection of Grambank features for which there are entries for all 10 languages (161 features in total) \citep{skirgardGrambankRevealsImportance2023},\footnote{Grambank does not have German data points. We used Claude Opus 5.5 to create the typological feature table for the shared 161 features across languages. It was then reviewed by a native German speaker, and uncertain codings were further verified by a German linguist. We make it public in the same OSF repository.} which are classified into five dimensions. The five dimensions are explained in \Cref{tab:grambank_dimensions}. Higher scores thus indicate stronger tendencies towards verb-initial word order and head marking, greater morphological fusion and flexivity, and higher grammatical informativity, respectively. 

\begin{figure}
    \begin{subfigure}{\linewidth}    
    \centering
    \includegraphics[width=0.8\linewidth]{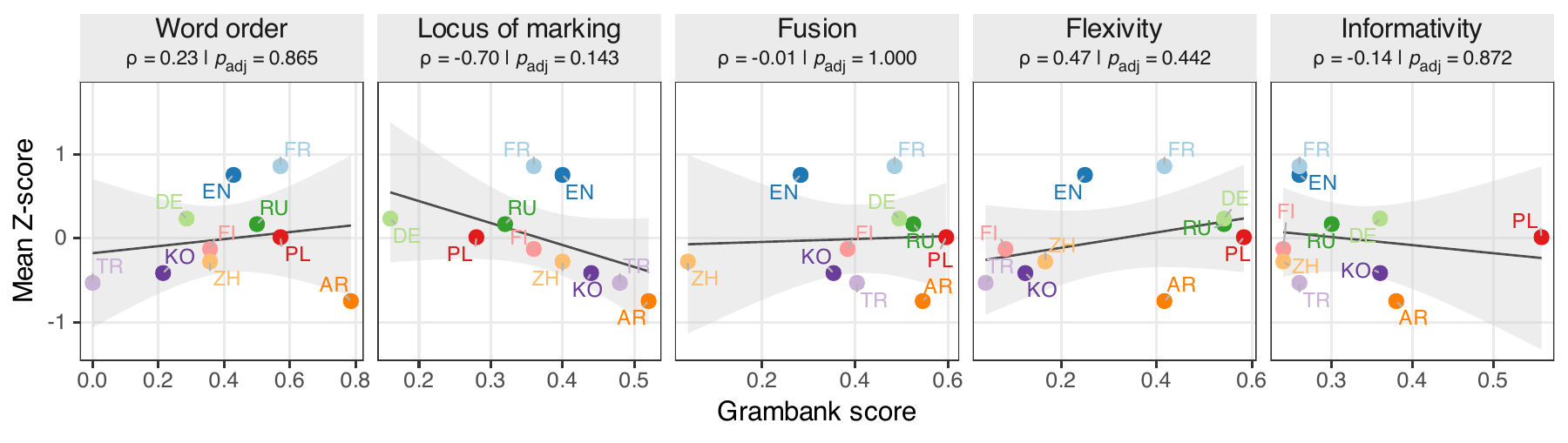}
        \caption{Raw Grambank domain scores (10 languages).}
        \label{fig:rankcor-raw}
    \end{subfigure}

    \vspace{0.2em}

    \begin{subfigure}{\linewidth}
        \centering
        \includegraphics[width=\linewidth]{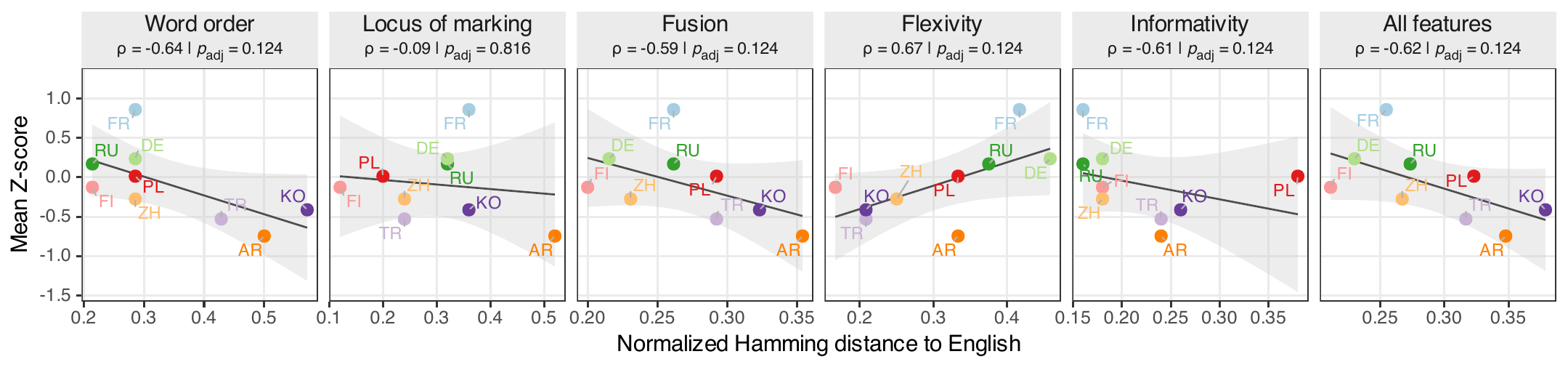}
        \caption{Hamming distance to English (9 languages; English excluded).}
        \label{fig:rankcor-dist}
    \end{subfigure}
    \caption{The Spearman's rank correlation between language-level performance (mean $z$-score across tasks and models; higher is better) and typological predictors for Hypothesis 4.2. Among the raw typological scores, locus of marking and flexivity are moderately correlated with performance; among the distances to English, all predictors except locus of marking are strongly correlated with performance.}
    \label{fig:rankcor}
\end{figure}

Specifically, we test two types of metrics: the raw feature values and aggregated typological distance to English. The raw values are the sum of the directional value for each feature value,\footnote{We follow the same approach to aggregate metrics: \url{https://github.com/grambank/grambank/wiki/Aggregate-metrics-derived-from-Grambank-data}. The features used in this analysis are summarized in \Cref{tab:grambank_features}.}  while the distance features calculate the Hamming distance by taking each feature dimension as a feature vector. 

We first calculate the Spearman correlations between language-level performance and the typological predictors. The results are shown in \Cref{fig:rankcor}. Among all the raw Grambank scores, locus of marking is strongly negatively correlated ($\rho$=-0.70) and flexivity: $\rho$=0.47 is moderately correlated with performance. Other typological features only have weak effects. This suggests that languages with less head marking and greater reliance on lexically conditioned morphology tend to exhibit better model performance.

More features related to distance to English show stronger negative correlations with the language rankings, including word order ($\rho$=-0.64), fusion ($\rho$=-0.59), informativity ($\rho$=-0.61), as well as overall feature distance ($\rho$=-0.62). This means the less similar a language is to English, the worse the model performs. Flexivity distance shows the opposite pattern ($\rho$=0.67). This is possibly due to the strong correlation between word order and flexivity. However, none survive Benjamini-Hochberg \citep[BH;][]{benjamini1995controlling} correction  for multiple comparisons (all \(p_{\mathrm{adj}}\geq 0.124\)).

Next, we fit the results and features to a mixed-effects model. Due to the limitation of number of languages (10) in our experiments, it is not feasible to include all levels of typological features into the mixed model. Therefore, we fit the data with the following formula:
$z\_task \sim \textit{tokenizer} + \log_2(\textit{vocab}) + x + (1 \mid \textit{language}) + (\textit{tokenizer} + \log_2(\textit{vocab}) + x \parallel \textit{task})$
 where $x$ refers to any feature value from either the raw values or distance to English. For the analysis of typological distance, we exclude English as it is the reference point. None of the predictors is significant even before BH correction. This is expected because the analysis rests on only ten languages and thus has little statistical power.

\begin{figure}
    \begin{subfigure}{\linewidth} 
    \centering
    \includegraphics[width=0.8\linewidth]{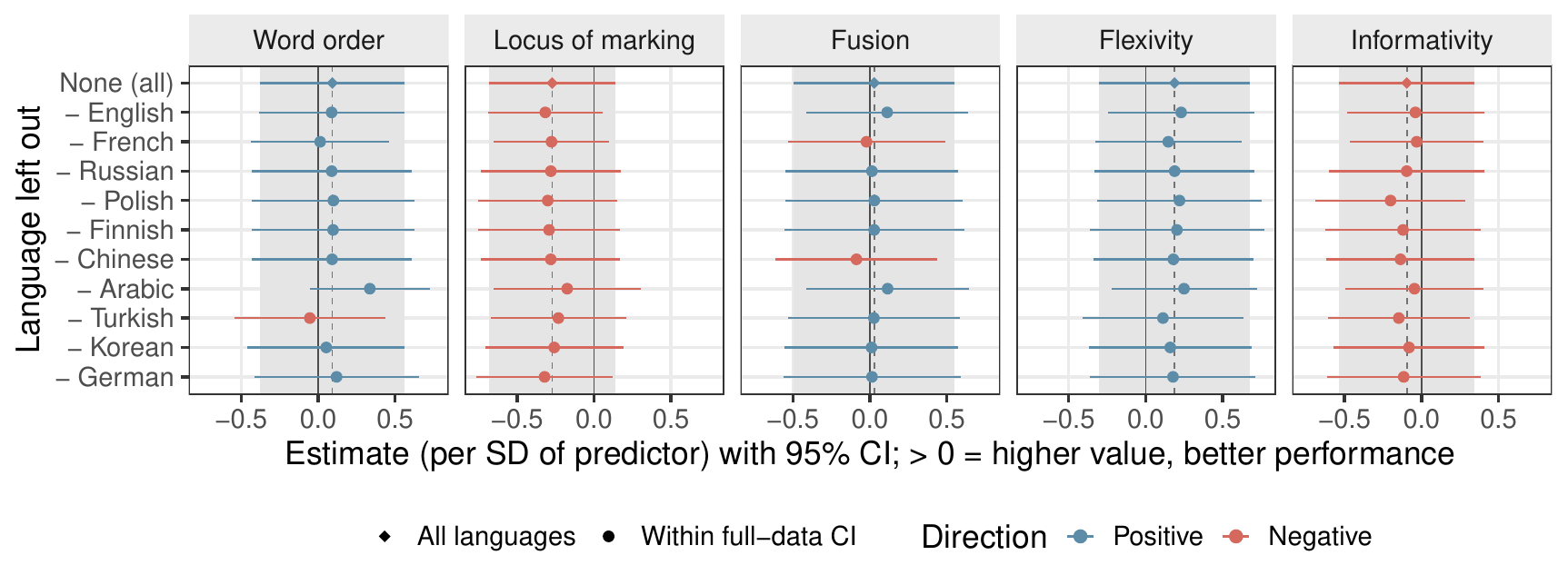}
        \caption{Leave-One-Out Results: Raw Grambank domain scores (10 languages).}
        \label{fig:loo-raw}
    \end{subfigure}

    \vspace{0.2em}

    \begin{subfigure}{\linewidth}
        \centering
\includegraphics[width=\linewidth]{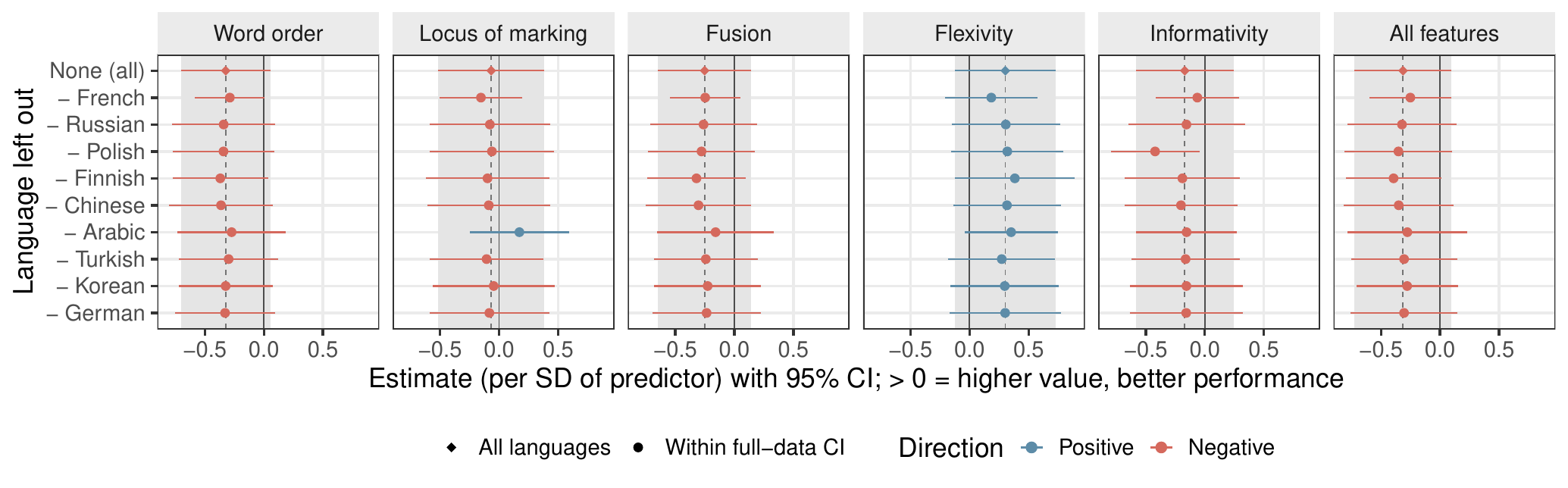}
        \caption{Leave-One-Out Results: Hamming distance to English (9 languages; English excluded).}
        \label{fig:loo-dist}
    \end{subfigure}
    \caption{Leave-One-Out analysis results. None refers to the analysis with all languages included. Overall, typological raw features show smaller effects than typological distance to English.}
    \label{fig:loo}
\end{figure}

We therefore focus on robustness rather than significance: we refit each model leaving out one language at a time and examine whether the sign of $x$ remains the same in every fold. In the leave-one-out analysis, we find a similar pattern as the correlation analysis (\Cref{fig:loo}). That is, for raw values, locus of marking and flexivity are consistent predictors, while for distance to English, all predictors except for locus of marking are consistent predictors. The effect of the raw features (locus of marking $\beta$=--0.272, flexivity $\beta$= 0.187) are smaller than the effects for three typological distances (Word order: $\beta$=-0.324, all features: $\beta$= -0.314, flexivity: $\beta$= 0.303).  

Overall, from both the correlation analysis and mixed-effects model results, we find some suggestive evidence that certain typological properties and their distances to English are consistently associated with model performance. However, due to the limited sample size, none of them is a significant predictor. Testing these tentative findings requires a larger sample, which we do in the subsequent experiment.

\subsection{Generalization to more languages: Goldfish models} \label{sec:goldfish}

To test whether our findings generalize beyond our ten languages, we use the Goldfish models \citep{chang2024goldfish}. Due to the limited benchmarks covering so many languages, we only evaluate them on FLORES+ \citep{nllb2022, maillard-etal-2024-findings} using Sent-NLL. Goldfish models are monolingual models trained on comparable amounts of data for several hundred languages and are available at four data sizes (5MB, 10MB, 100MB, and 1GB), with each size scaled by their byte premium \citep{arnett-etal-2024-bit}. We used the 50 languages that are available at 1GB and covered by Grambank\footnote{Given the limited overlap in Grambank features across the 50 languages (18/195), we compute typological scores using all available features for each language.}, so that the same languages enter every data size. We exclude English as it is the reference for the distance measures.

For each data size, we fit a mixed-effects model predicting performance ($-$Sent-NLL, $z$-scored; higher is better) from the five raw Grambank domain scores and the corresponding distances to English, with two covariates and random intercepts for language family and macroarea.\footnote{
$-\mathrm{NLL} \sim \textit{raw}_{1\text{--}5} + \textit{dist}_{1\text{--}5} + \textit{resource} + \textit{bigram} + (1 \mid \textit{family}) + (1 \mid \textit{macroarea})$.}
We include two covariates to account for cross-linguistic differences in data quality and train–test domain mismatch: resource level, measured by the log number of active users of each language's Wikipedia edition\footnote{\url{https://meta.wikimedia.org/wiki/List_of_Wikipedias}}, and FLORES-200 perplexity of a bigram model trained on the same data as the corresponding Goldfish model, from \citet{chang2024goldfish}. All predictors are $z$-scored within each data size, and $p$-values are BH-corrected for the ten Grambank terms within each model.

\begin{figure}
    \includegraphics[width=\linewidth]{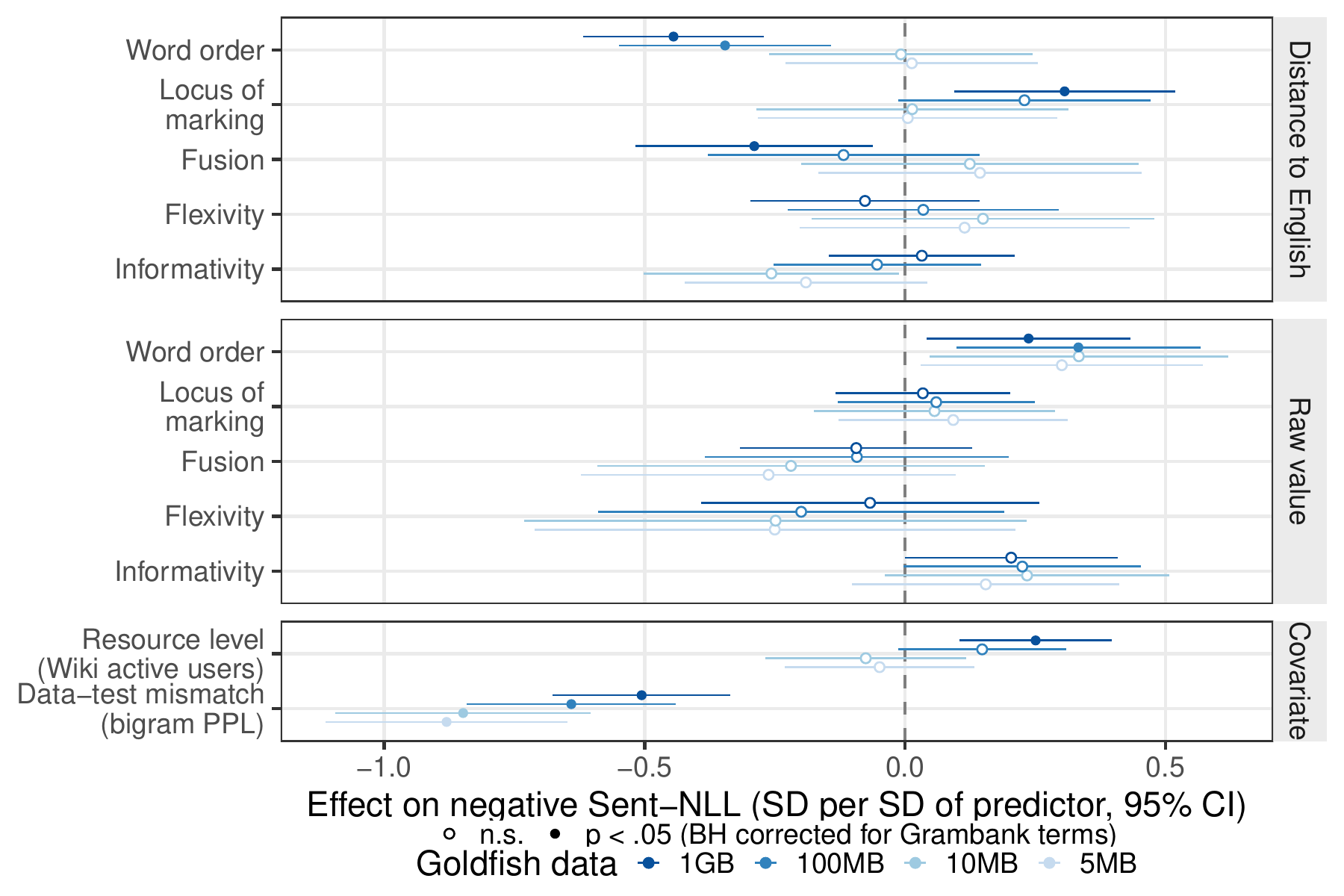}
    \caption{The mixed model results for different groups of models. Resource level is measured by the log of wikipedia active users, and the data-test mismatch is measured by the bigram baseline on FLORES-200 using perplexity from the Goldfish model results. At training data sizes of 100MB and 1GB, greater word-order similarity to English significantly predicts better model performance, consistent with the trend observed in ParalleLM.}
    \label{fig:goldfish_mixed_model}
\end{figure}
The mixed model results are shown in \Cref{fig:goldfish_mixed_model}.\footnote{$p$-values are adjusted for multiple comparisons across the ten typological predictors
using the BH correction.} We report the raw results in \Cref{tab:goldfish_mixed}. We first observe that significant associations between typological predictors and model performance emerge only at the two larger training scales (100MB and 1GB). In particular, word-order distance to English exhibits a negative association with performance, consistent with the trend observed in our ParalleLM analysis. This association is significant at both 100MB (\(\beta = -0.35\), \(p = 0.015\)) and 1GB (\(\beta = -0.44\), \(p < 0.001\)). Distance to English in fusion and locus of marking are also significant but only at 1GB. 

The raw word-order score is also a significant positive predictor at both larger training scales, although evidence for this association is less consistent across our correlation and leave-one-out analyses. None of the morphology-related raw scores significantly predict performance. Nevertheless, their estimated effects exhibit consistent directions across all four training scales, indicating that languages with greater reliance on bound morphology, greater flexivity, and less obligatory grammatical encoding tend to exhibit lower model performance. 

Bigram perplexity is always a significant predictor, which is not surprising. However, the effect of bigram gets smaller across scale, indicating that language models start to learn more about the language beyond $n$-grams, which is consistent with prior work \citep{bietti2023birth,belrose2024neural,chang2025bigram,michaelov2025behavioralphases}. 

Our findings are broadly consistent with \citet{arzt-etal-2026-left}, who observe an emerging preference for right-branching, subject–verb–object (SVO) languages as training data increase. Given that English is itself a right-branching SVO language, this preference may partly overlap with the preference for English-like word orders observed in our study. However, \citet{arzt-etal-2026-left} attribute this advantage to differences in resource level and data quality. In our Goldfish analysis, word-order distance to English remains a significant predictor even after accounting for proxies for both factors. Moreover, we observe a similar trend in our parallel experiments, where training data are more tightly controlled. We therefore argue that differences in training data alone are unlikely to fully explain the emergence of these word-order preferences.

\subsection{Summary}
In this section, we test four hypotheses that can explain the performance gap between languages. Tokenizer quality and the number of training updates can partly explain performance differences within a language, but not the ranking of languages. Nor do we find differences in translation or data quality to be correlated with model performance. Models trained on non-translated text (Goldfish models) produce rankings that correlate strongly with those of our ParalleLM models. Language is a significant predictor, with English and French performing significantly above average and Arabic significantly below. This ranking is most consistently predicted by typological distance from English, particularly in word order across our ParalleLM and Goldfish analyses.

\section{Discussion}

\subsection{Implications for NLP}
Using ParalleLM, we show that even with controlled training data and evaluation across a diverse set of tasks, varying tokenization algorithms and vocabulary sizes is insufficient to close cross-linguistic performance gaps, at least for the mainstream model architecture and preprocessing setup studied here. This suggests two possibilities: (i) some languages are intrinsically easier than others, and therefore they are easier to learn, regardless of the learners, or (ii) languages with certain linguistic properties are easier to learn for the particular learners examined in our study. These explanations are not mutually exclusive.

How to disentangle the contributions of (i) and (ii)? One relevant conceptual framework comes from the Cognitive Science literature and is referred to as the \emph{equi-complexity hypothesis}. It holds that, for a given level of abstraction, the world's languages are roughly equally complex. Of course, there are many ways of operationalizing complexity, and this, along with recent contradictory empirical evidence \citep{koplenig2023large,joseph2012all}, poses an ongoing challenge to the validity of the hypothesis.
However, differences in linguistic complexity do not necessarily translate into equivalent differences in learnability; languages might be differently complex, but equally easy to learn.
Indeed, given that children successfully acquire typologically diverse languages within a limited and roughly-equal time span, we find it striking that even with 3.8 times as much training data, our Arabic models barely match the performance of their English counterparts. There is no known human language that takes almost 4x more time to learn than any other language for a typically-developing child.
We therefore question whether intrinsic differences in linguistic complexity alone can account for disparities of this magnitude. This leaves us with the conclusion that the observed disparities reflect (at least in part) biases embedded in the NLP pipelines examined in this study. Below, we consider three potential sources of such disparities: how language is represented, how it is learned, and how learning is evaluated. For each, we discuss possible directions for future research.

\paragraph{Tokenization \& Representation}
Across the three tokenization algorithms examined in our study, varying vocabulary size and pre-tokenization strategies fail to eliminate cross-linguistic performance gaps. Moreover, intrinsic measures of tokenization quality do not adequately explain the relative ranking of languages. However, these findings do not rule out tokenization as a source of bias. Although the algorithms we investigate are largely language-agnostic, applying the same segmentation principles across languages may have systematically different consequences for languages with different orthographic and morphological properties.

First, mainstream tokenization algorithms may be better suited to some writing systems than others. Various studies have tested romanizing the non-Latin languages or other types of representations, such as Chinese in Pinyin or Wubi \citep{si-etal-2023-sub}, Korean in Jamo \citep{lee-etal-2025-jamo}, or multilingual settings using phonemes \citep{miletic-etal-2026-phonemes}. They show that models and tokenizers trained on non-canonical scripts show better performance and therefore provide promising hypotheses for the gap between languages and direction to build fairer language models. Such representations, however, are not what native speakers (or writers) use in day-to-day life, and are not used in standard pretraining pipelines. Furthermore, script conversion to Latin is lossy: Pinyin, for instance, conflates the many homophones that Chinese characters distinguish, a challenge also noted by \citet{miletic-etal-2026-phonemes}. Some recent work also shows that Latinized Chinese does not necessarily lead to performance gains \citep{zheng2026if}. In this study, we have elected to treat each language together with its conventional orthography as the unit of comparison. Future work could take a different approach by rendering all languages in a common script, for example through romanization or phonemic transcription, and testing whether the cross-linguistic ranking persists. 

Second, different languages may benefit from different encodings. Byte-level tokenizers typically operate on UTF-8, under which characters in scripts such as Chinese and Korean each occupy three bytes, compared with one byte for ASCII characters. As a result, text in these languages yields substantially longer byte sequences, which can hurt model performance. \citet{jang2026does} show that for Chinese and Korean, more compressed encodings are associated with better performance. However, our Unigram tokenizers operate on Unicode characters rather than bytes, yet the ranking of languages under Unigram still largely matches that under BPE. Additionally, Latin-script languages such as Turkish and Finnish still rank low. For these reasons, we believe that encoding is unlikely to be the main source of our observed cross-linguistic differences. However, it may still be a potential factor for linguistic unfairness, especially for non-Latin scripts.

Last, linear segmentation may be ill-suited to represent non-concatenative morphology \citep{gazit-etal-2025-splintering}, represented in our language sample by Arabic. Other frequency/probability-based algorithms such as WordPiece \citep{devlin-etal-2019-bert} or BoundlessBPE \citep{schmidt2025boundlessbytepairencoding} may therefore be similarly limited. Less-used and more language-aware NLP tools such as morphology-aware tokenizers (\citealp[][\textit{inter alia}]{gazit-etal-2025-splintering,ahia2024magnet,asgari-etal-2026-morphbpe}) or script-specific tokenizers \citep{land2025bpe,jang2026does} may help for some languages. 

\paragraph{Language modeling}
Previous work has found that language models show inductive biases for certain typological features that do not necessarily align with human learning preferences \citep[e.g.,][]{white-cotterell-2021-examining,arzt-etal-2026-left,el-naggar-etal-2025-gcg}. Our results point to a specific form of such bias: performance depends on a language’s typological properties, particularly in word order distance to English. One explanation is that architectures have been developed and tuned largely on English \citep{bender2011achieving}, and thus implicitly favor languages that resemble it.

The purpose of this work is to explore whether data representational and preprocessing steps can close the gap, without changing the language model itself. Hence, an important next step is to move beyond preprocessing, and explore variants of transformer architectures and alternative architectures, to understand what elements of the model may be responsible for our performance gaps.

\paragraph{Evaluation} English serves as the source language for many existing benchmarks \citep{uppadhyay2026the}. In our evaluation, all benchmarks except MultiBLiMP are translated entirely or predominantly from English.\footnote{In PUD, 750 of the 1,000 sentences are translated from English.} Although these translations are manually produced and verified, such quality controls do not necessarily eliminate source-language effects. We are optimistic that source language effects may be relatively minimal due to the analyses presented in \cref{sec:hypo3}; however, these analyses focused on \emph{training} data. We cannot rule out source language effects in \emph{benchmarks} which favor languages that are typologically similar to English. We cannot directly test this hypothesis with the benchmarks used in this study, as they do not provide comparable evaluation sets originating in other languages. This limits our ability to distinguish differences in model performance from potential effects of benchmark construction. This limitation also highlights the challenge faced in multilingual evaluation and the need for evaluation resources developed from a wider range of source languages. 


\paragraph{Broader Implications}

Finally, one important background question to all this research is whether such bias matters in an era of massive training datasets and increasingly capable non-English language models. We argue that they do. Even if sufficiently large training budgets eventually allow models to achieve comparable performance across languages, the resources required to reach that performance may differ substantially. 

Such disparities in sample efficiency carry an opportunity cost. The additional data and computational resources required to achieve a given level of performance in one language could otherwise be used to improve model capabilities, expand coverage to additional languages, or reduce development costs. This is particularly concerning for languages already underserved by NLP, for which collecting additional high-quality training data may be especially difficult. Hence, closing cross-linguistic performance gaps solely through scaling may perpetuate existing inequalities in access to language technologies. Achieving greater cross-linguistic equity requires attention to both the performance that language models ultimately attain and the resources they require to attain it.

\subsection{Implications for Cognitive Science} 
\paragraph{Word order bias of Transformer language models} With the limited sample in our experiments and extended analysis with 50 Goldfish models, we observe a trend that models tend to perform better with languages that share more word order features with English. Many previous studies using artificial languages have shown that languages with different word orders are not equally learnable by Transformer models \citep[e.g.,][]{white-cotterell-2021-examining,el-naggar-etal-2025-gcg,el-naggar-etal-2026-kind}. However, these studies typically employ relatively small Transformer models trained on limited amounts of data. For example, \citet{arzt-etal-2026-left} report a preference for left-branching artificial languages (SOV) using models trained on at most 10MB of data. Interestingly, in our Goldfish analysis, the preference for English-like word orders becomes statistically significant only at larger training scales (100MB and 1GB). This raises the possibility that word-order preferences may themselves be scale-dependent. Whether a preference for English-like word orders also emerges in artificial languages as training data and model size increase remains an open question for future research.

\paragraph{Broader Implications}
The human language system is hypothesized to posses two important characteristics relevant to the present study: (1) it favors certain ``possible'' languages over ``impossible'' ones \citep{bolhuis2024three,moro2023large,chomsky2023noam}, for example, it has been argued that there are no attested languages that use linear count-based, as opposed to hierarchical, rules. And (2), human language acquisition exhibits remarkable robustness to cross-linguistic variation as regards language acquisition. Although particular linguistic phenomena may differ in their difficulty of acquisition across languages
\citep[e.g.,][]{armon2016large}, children successfully
acquire native languages with widely varying typological properties \citep{gleitman1995invention} in a roughly-comparable time-frame. Recent work has tested this first property in modern models \citep{kallini-etal-2024-mission}, and found that transformers more easily learn sequences with natural-language-like properties. However, this finding was later challenged by some follow-up studies \citep[e.g.,][]{ziv-etal-2026-biasless}. Our results and previous other work \citep{yang2025anything,mielke-etal-2019-kind,cotterell-etal-2018-languages} also strongly suggest that transformers fail to capture the second property. While it is certainly a remarkable fact that LMs naturally capture some human-language-like preferences, equal-opportunity language learning is an important desideratum for our ideal cognitive models. Our results suggest that the current generation of models falls short in this regard.

Given the above, we suggest that language models still can and should be employed as models of linguistic cognition, but that they should be used cautiously and tested in languages that are typologically dissimilar to English.
Transformer-based LMs remain the most successful computational learners at acquiring grammatical generalizations from raw linguistic input. They have been used to test claims about learnability of certain phenomena under particular input distributions \citep{yang-etal-2026-function,misra2024language,wang2026disentangling,scivetti-etal-2025-unpacking} or under certain particular learning constraints \citep{yedetore-etal-2023-poor,yang2026unified,mccoy-etal-2020-syntax,mita-etal-2025-developmentally}. However, most studies train and evaluate the models only on English. Our finding that word-order similarity to English is associated with better model performance raises a particular concern in this context. If English constitutes a relatively favourable test case for current language models, their success on English acquisition tasks may lead us to overestimate their ability to explain human language acquisition more generally. As a result, such findings may hold only for English, whereas claims about learnability are meant to hold for human languages in general. Rather than abandoning language models, we believe that future work should place a strong emphasis on testing learnability claims across more typologically diverse languages \citep[e.g.,][]{jumelet-etal-2026-babybabellm}, and making the inductive biases of language models more human-like \citep[e.g.,][]{mita-etal-2025-developmentally,hu-etal-2025-circuits}.

\section{Conclusion and Future Work}

We trained over 200 monolingual transformer language models from scratch on three parallel corpora in ten languages, controlling for training data, tokenization, and evaluation. Under these controls, cross-linguistic performance gaps persist, and they remain at scale. Neither tokenization quality, the number of training updates, nor data quality fully accounts for these gaps. Instead, performance is related to typological distance from English, particularly in word order, a pattern that extends to 50 languages in the Goldfish models.

We argue that current language modeling pipelines may implicitly favor languages with English-like typological properties. These findings have implications for both NLP and cognitive science. Developing language models that serve all languages equally well requires looking beyond simply collecting more training data or training bigger models. Likewise, establishing the cognitive plausibility of language models requires testing their learning abilities beyond English. We encourage future work to (i) identify which components of the language modeling pipeline contribute to these disparities and (ii) develop computational learners with inductive biases that better accommodate the diversity of human languages.



\newpage
\appendix
\section{Changes in Preregistration}
\label{preregistration}
We list the changes made after the preregistration in \Cref{tab:prereg}.

\begin{table*}[!th]
\centering
\small
\caption{Deviations from the preregistration and results of the preregistered analyses.}
\label{tab:prereg}
\begin{tabularx}{\linewidth}{@{}p{2.2cm}p{2.4cm}XXX@{}}
\toprule
 & Preregistered & Reported & Reason & Preregistered result \\
\midrule
\multirow{2}{=}{Evaluation data}
 & FLORES-200 & FLORES+ & Same source sentences; corrected translations & Language ranking unchanged \\
 & XCOMPS & Excluded & Insufficient data quality & --- \\
\midrule

\multirow{1}{=}{Hypothesis 1}
 & Using a mixed effects model with CTC being the main effect & Correlation analysis & CTC is collinear with vocab size & NA \\
\midrule

\multirow{3}{=}{Typological features}
 & Distance to English (URIEL+)
 & Distances to English from Grambank, overall and per domain
 & \multirow{3}{=}{Consistent coding across languages; raw scores and distances derived from the same features}
 & \multirow{4}{=}{Similar trends to the Grambank features (\Cref{fig:pre-cor})} \\
 & Morphological richness (TTR and word entropy, UD treebanks)
 & Grambank fusion and flexivity scores
 & & \\
 & Speaker population (Ethnologue)
 & Excluded
 & Not a property of the language itself
 & \\
\midrule
\midrule 
\multirow{4}{=}{Additional analyses}
 & --- & Hypothesis 3 (translationese and data quality) & Test a further plausible explanation & --- \\
 \midrule 
 & --- & Mixed-effects models with typological features & Estimate typological effects while controlling for engineering factors & --- \\
 \midrule 
 & --- & Step-aligned learning trajectories of the best model for each language & Further test the effect of the number of training updates & --- \\
 \midrule 
 & --- & Goldfish analysis (50 languages); raw-vs-distance models & Test generalization beyond ten languages & --- \\
\bottomrule
\end{tabularx}
\end{table*}

\begin{figure}
    \centering
    \includegraphics[width=\linewidth]{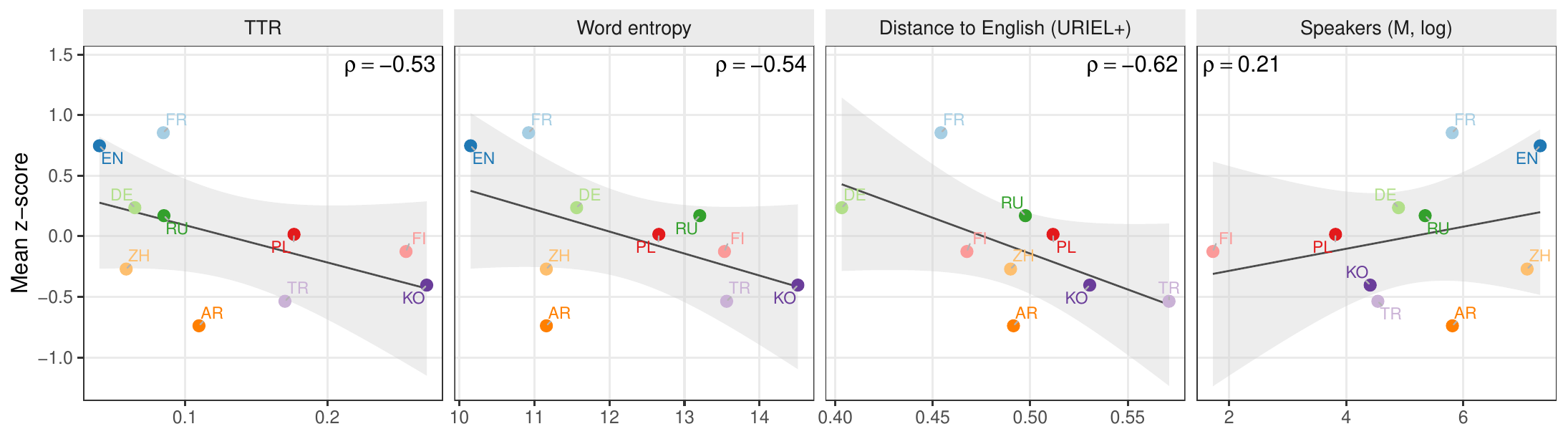}
    \caption{Correlation results using the features from the preregistration.}
    \label{fig:pre-cor}
\end{figure}
\section{Parallel Multilingual Corpus}
\label{sec:parallel-corpus}
The training data sources and split can be found in Table~\ref{tab:parallel_sources} and Table~\ref{tab:data-splits}.

\begin{table*}[t]
\small
\centering
\begin{adjustbox}{max width=\textwidth}
\begin{tabular}{llrrrrrr}
\toprule
\multirow{2}{*}{Source} &\multirow{2}{*}{Description} & \multicolumn{2}{c}{parallel-10} & \multicolumn{2}{c}{parallel-3} \\
 \cmidrule(lr){3-4}\cmidrule(lr){5-6}
& & Words & Sents & Words & Sents \\
\midrule
OpenSubtitles \citep{lison-tiedemann-2016-opensubtitles2016} & Movie/TV show subtitles & 17.0M & 2.0M & 64.9M & 8.1M \\
Bible \citep{christodouloupoulos2015massively}      & Bible text  & 1.5M  & 57K  & 1.5M & 61.2K \\
WikiTitle    & Titles of Wikipedia articles & 167K  & 42K  & 848.2K &218.3K  \\
Neulab-Ted   & Ted talks & 356K  & 19K  & 3.7M & 201.2K \\
KDE4  & KDE4 localization files & 117K  & 13K  & 280.7K & 30.0K \\
Ted2020 \citep{reimers-gurevych-2020-making}    & Ted talks  & 347K  & 19K  & 3.1M &171.0K\\
QED       &  Subtitles for educational videos & 10K   & 0.6K & 73.5K & 5.0K \\
Ubuntu   &   Ubuntu localization files   & <1K  & <100   & 2.5K &  <1K\\
Tatoeba   & Translated sentences from Tatoeba    & <1K  & <100   &20.2K  & 2.9K \\
GNOME    &   GNOME localization files   & <1K  & <100   & <1K &  <100\\
\midrule
UNPC \citep{ziemski-etal-2016-united}      & United Nation documents   &   NA    &   NA   & 306.0M & 10.7M \\
GlobalVoices & News report &   NA    &  NA    & 156.0K &  7.7K\\
NewsCommentary \citep{barrault-etal-2019-findings} & news comments & NA    &  NA    & 2.5M & 55.6K \\
Ted2013       & Ted talks &   NA    &  NA    & 983.9K&  171.0K\\
Tanzil       & Quran translations &   NA    & NA   & 14.2K & 1.7K\\
\midrule
\textit{Overall}  &      & 19.5M & 2.4M & 383.2M & 19.6M \\
\bottomrule
\end{tabular}
\end{adjustbox}
\caption{Sources of the parallel-10 and parallel-3 corpora.}
\label{tab:parallel_sources}
\end{table*}

\begin{table*}[]
\small
    \centering
    \begin{adjustbox}{max width=\textwidth}
 \begin{tabular}{l l|rr rr rr}
\toprule
\multirow{2}{*}{Dataset} & \multirow{2}{*}{Language} &
\multicolumn{2}{c}{Train} & \multicolumn{2}{c}{Dev} & \multicolumn{2}{c}{Test} \\
\cmidrule(lr){3-4} \cmidrule(lr){5-6} \cmidrule(lr){7-8}
 & & \#sent & \#word & \#sent & \#word & \#sent & \#word \\
    \midrule
    \multirow{10}{*}{parallel-10} 
& English & 2,338,286 & 19,089,154 & 10,000 & 82,457 & 40,000 & 327,724 \\
& Arabic & 2,338,286 & 14,426,353 & 10,000 & 61,982 & 40,000 & 246,954 \\
& Chinese & 2,338,286 & 30,129,452 & 10,000 & 130,205 & 40,000 & 516,401 \\
& Turkish & 2,338,286 & 12,540,711 & 10,000 & 54,238 & 40,000 & 215,345 \\
& German & 2,338,286 & 16,544,740 & 10,000 & 71,464 & 40,000 & 283,997 \\
& Korean & 2,338,286 & 11,857,382 & 10,000 & 51,292 & 40,000 & 203,336 \\
& Polish & 2,338,286 & 13,458,472 & 10,000 & 57,932 & 40,000 & 231,262 \\
& French & 2,338,286 & 17,603,323 & 10,000 & 76,087 & 40,000 & 302,056 \\
& Russian & 2,338,286 & 14,613,449 & 10,000 & 62,951 & 40,000 & 251,018 \\
& Finnish & 2,338,286 & 11,975,617 & 10,000 & 51,698 & 40,000 & 205,766 \\
    \midrule
    \multirow{3}{*}{parallel-3-100M} 
     & English & 5,100,382 & 99,999,986 & 10,000 & 201,696 & 40,000 & 785,561\\
     & Arabic & 5,100,382 & 86,689,681 & 10,000 & 175,034 & 40,000 & 681,070\\
     & Chinese & 5,100,382 & 176,894,596 & 10,000 & 359,597 & 40,000 & 1,391,600 \\
    \midrule
    \multirow{3}{*}{parallel-3-380M} 
& English & 19,555,763 & 383,187,466 & 10,000 & 198,658 & 40,000 & 780,968 \\
& Arabic & 19,555,763 & 332,197,948 & 10,000 & 171,796 & 40,000 & 676,630 \\
& Chinese & 19,555,763 & 677,898,235 & 10,000 & 349,927 & 40,000 & 1,380,368 \\
    \bottomrule
    \end{tabular}
    \end{adjustbox}
    \caption{Data splits for three experimental settings across ten languages. Word counts are computed using whitespace-separated tokens for all languages except Chinese, for which each character is treated as a word.}
    \label{tab:data-splits}
\end{table*}

\subsection{Parallel Multilingual Corpus Construction Trade-off between typological diversity and corpus size}

During the data collection, we also considered other sets of languages. However, we exclude them because they either offered limited typological diversity or produce too little parallel data. The results can be found in \Cref{tab:lang-selection}.
\newcolumntype{L}[1]{>{\raggedright\arraybackslash}p{#1}}
\newcolumntype{C}[1]{>{\centering\arraybackslash}p{#1}}

\begin{table}[h]
\centering
\small
\caption{Trade-off between typological diversity and corpus size. Each row adds languages to a base set of eight (Arabic, Chinese, English, French, German, Polish, Russian, Turkish); the last column gives the size of the resulting fully parallel corpus per language \textbf{before postprocessing}. The set used in this study is marked in bold.}
\label{tab:lang-selection}
\begin{tabular}{L{4.2cm} L{3.3cm} C{1.2cm} C{1.2cm} C{1.4cm}}
\toprule
Added languages & New families & \# Languages & \# Families & Words \\
\midrule
--- (base set)                        & ---                    & 8  & 4 & $\sim$32M \\
Italian                               & ---                    & 9  & 4 & $\sim$30M \\
Korean                                & Koreanic               & 9  & 5 & $\sim$26M \\
Korean, Italian                       & Koreanic               & 10 & 5 & $\sim$25M \\
\textbf{Korean, Finnish}              & \textbf{Koreanic, Uralic} & \textbf{10} & \textbf{6} & \textbf{$\sim$23M} \\
Korean, Italian, Finnish              & Koreanic, Uralic       & 11 & 6 & $\sim$20M \\
Korean, Italian, Finnish, Thai        & Koreanic, Uralic, Kra-Dai & 12 & 7 & $\sim$16M \\
Japanese                              & Japonic                & 9  & 5 & $\sim$9M \\
\bottomrule
\end{tabular}
\end{table}

\subsection{Postprocessing}
\label{sec:postprocessing}
To guarantee the quality of the parallel corpus, we applied the following filtering steps: 
\begin{itemize}
    \item Exclude web-crawled parallel datasets, as their quality is often suboptimal \citep{van-noord-etal-2025-quality}. 
    \item Run \texttt{FastText} \citep{grave2018learning} language identification on the non-English side and remove sentences that are predicted to be English.\footnote{We observed that \texttt{FastText} frequently produces false positives for Chinese, i.e., it mistakenly classifies Chinese sequences as English. To retain sufficient data, we additionally checked the penultimate character of each Chinese sentence classified as English, keeping those whose character type is Han rather than Latin.}
    \item Remove sentences with excessive punctuation (punctuation ratio over sentence length $>$ 0.5).
    \item Remove sentences shorter than four characters. 
    \item For Chinese, Korean, and Arabic (which normally do not use Latin script), exclude sentences in which more than 50\% of characters are Latin letters. 
    \item Discard sentence pairs whose target side differs from the source side by only two or fewer Unigram tokens, as these are likely misaligned or untranslated.
    \item Remove all invisible characters 
\end{itemize}

For Chinese, we find there are mixed traditional Chinese characters in our text. We therefore use OpenCC\footnote{\url{https://github.com/BYVoid/OpenCC}} to convert traditional Chinese characters to simple Chinese characters. For Bible, each character is separated by space, we remove the space between characters. 

After postprocessing, for the parallel-10 corpus, we collect 19.5M words data for each language; for the parallel-3 corpus, we collect 383M words data for each language. 

\begin{figure}
\includegraphics[width=0.5\linewidth]{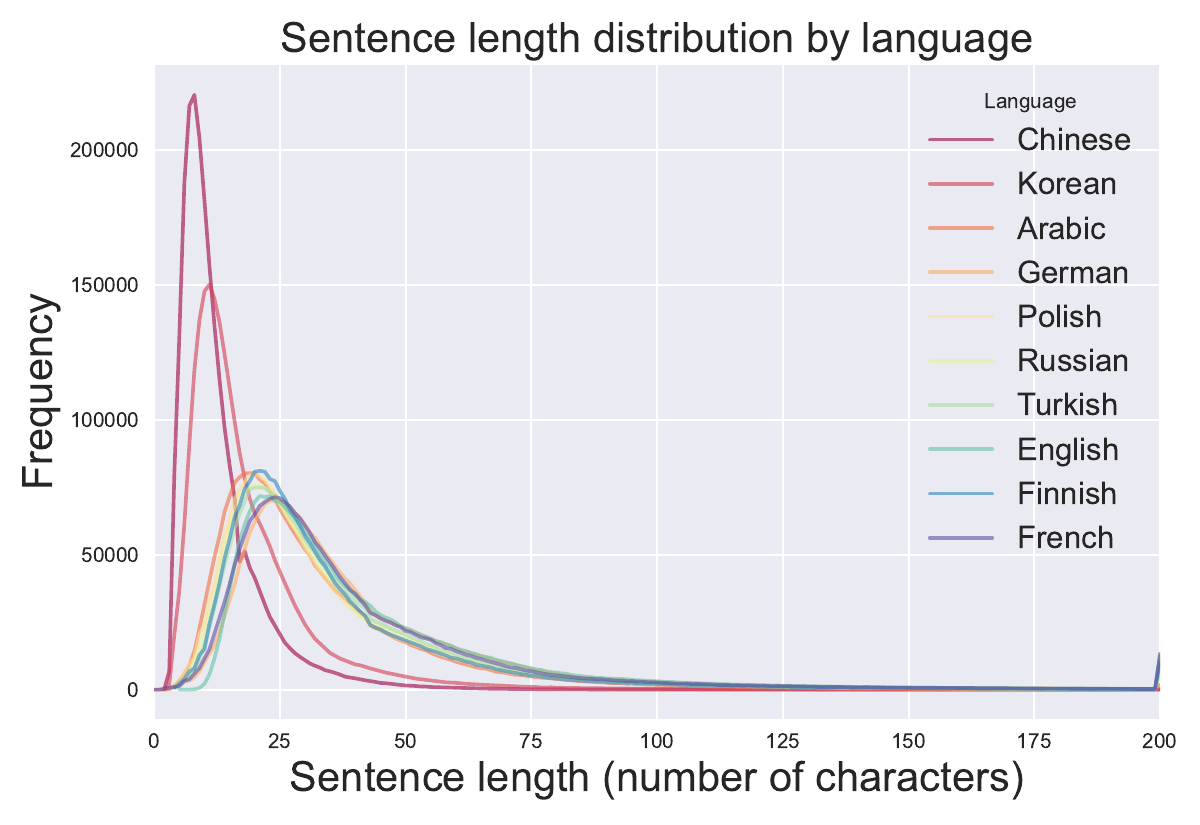}
    \caption{Length distribution (measured by characters) of each language in parallel-10 dataset}
    \label{fig:distribution}
\end{figure}

The sequence length distribution for each language is shown in Figure~\ref{fig:distribution}.

\begin{figure}
    \centering
    \includegraphics[width=0.95\linewidth]{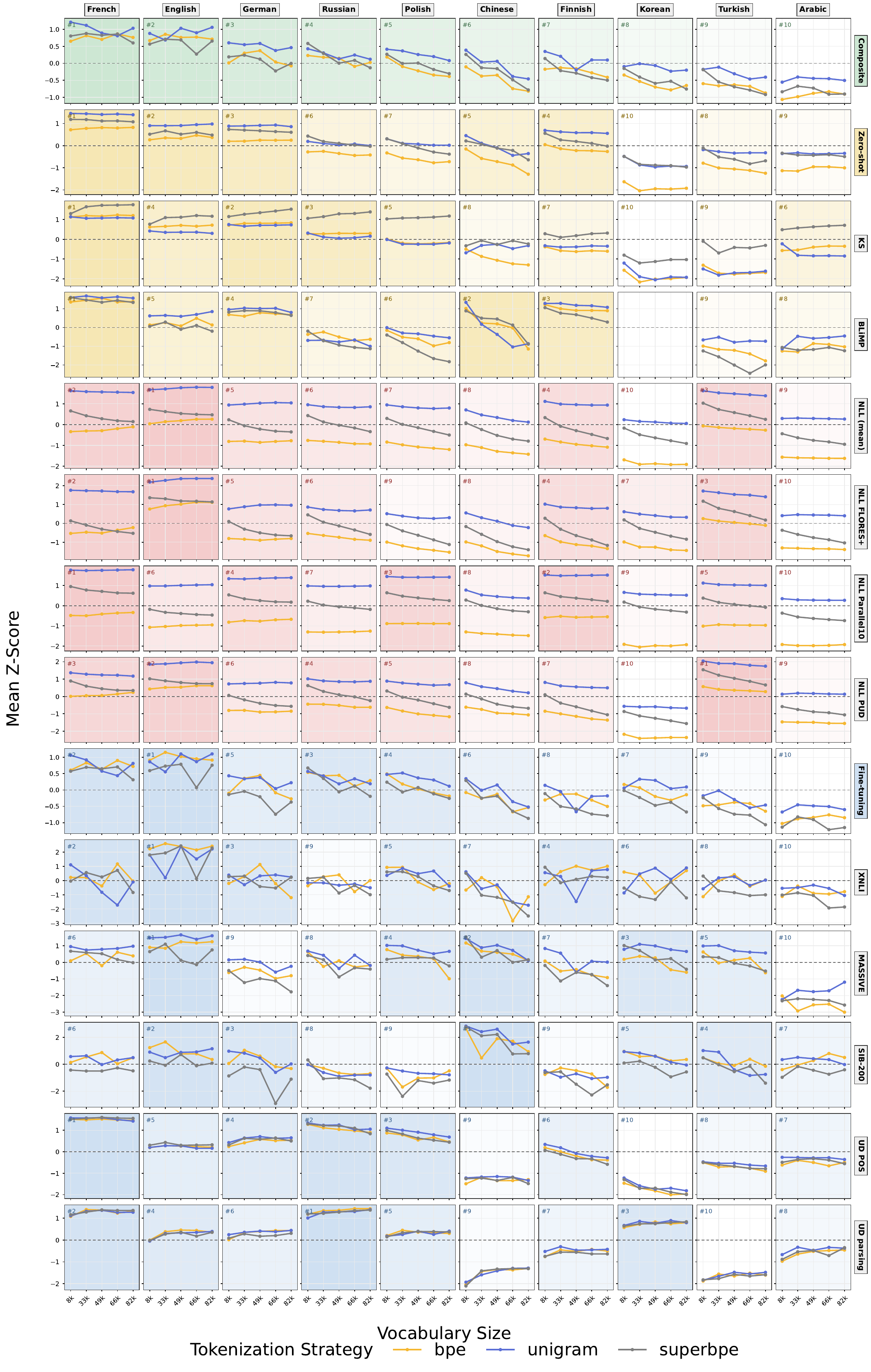}
    \caption{language rankings at different levels and in different tasks}
    \label{fig:languagewise}
\end{figure}

\begin{figure}
    \centering
    \includegraphics[width=0.9\linewidth]{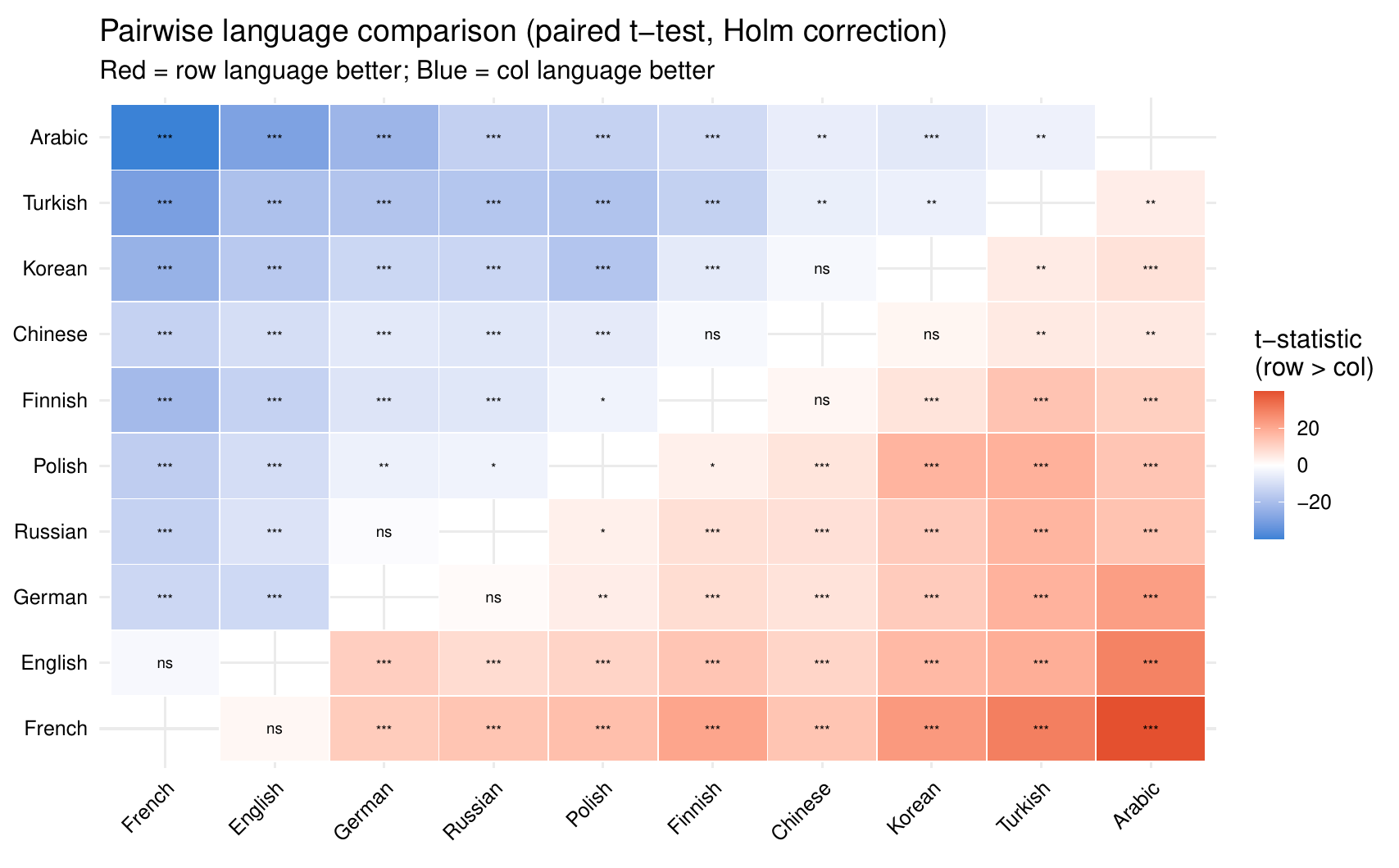}
    \caption{Pairwise t-test with Holm correction between languages}
    \label{fig:t-test}
\end{figure}

\begin{figure}
    \centering
    \includegraphics[width=\linewidth]{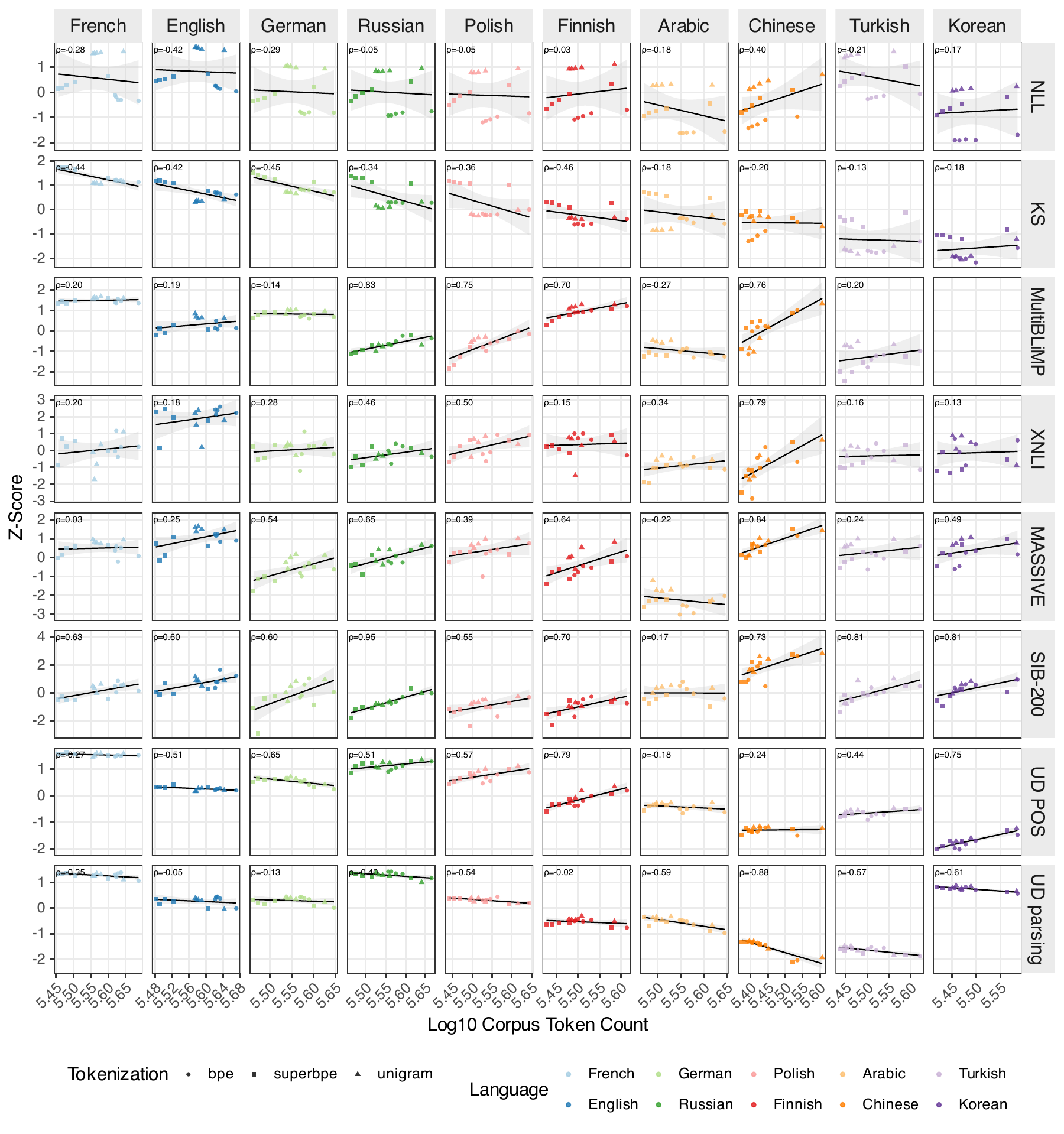}
    \caption{Task-level correlation between CTC and model performance}
    \label{fig:ctc}
\end{figure}

\begin{figure}
    \centering
    \includegraphics[width=\linewidth]{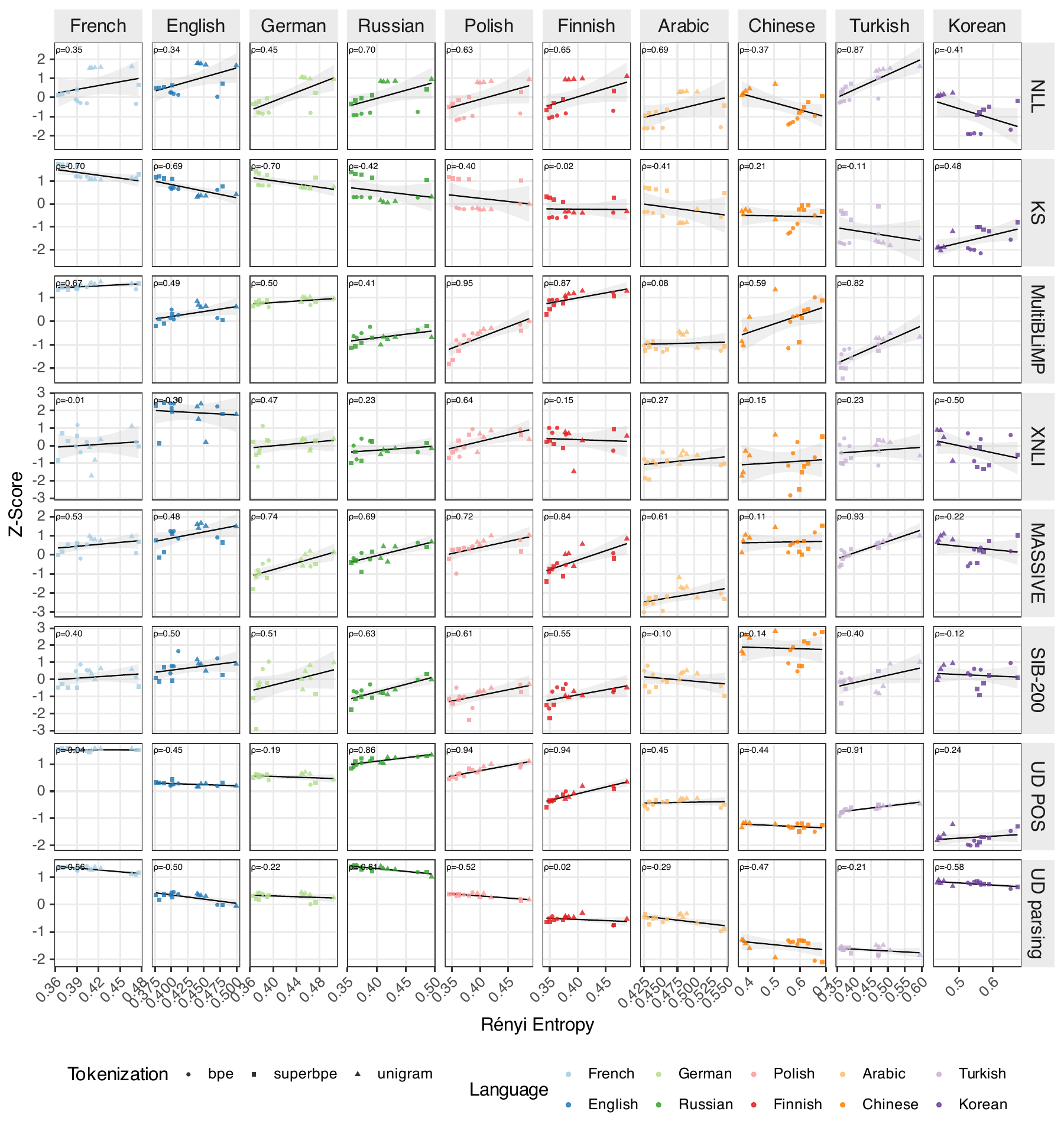}
    \caption{Task-level correlation between Rényi entropy and model performance}
    \label{fig:renyi}
\end{figure}

\begin{figure}
    \centering
    \includegraphics[width=\linewidth]{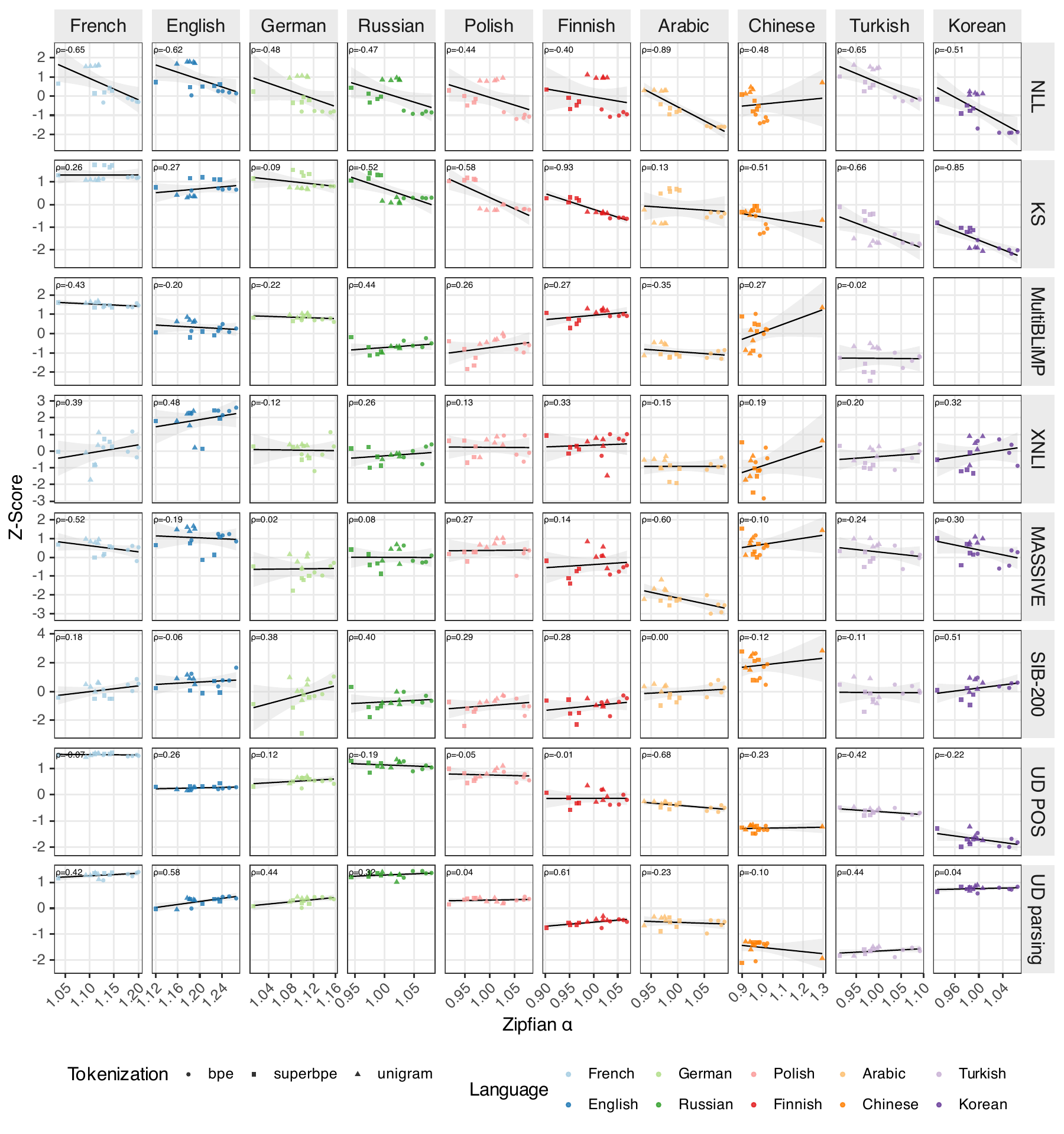}
    \caption{Task-level correlation between the Zipfian $\alpha$ and model performance}
    \label{fig:zipf}
\end{figure}

\begin{figure}
    \centering
    \includegraphics[width=\linewidth]{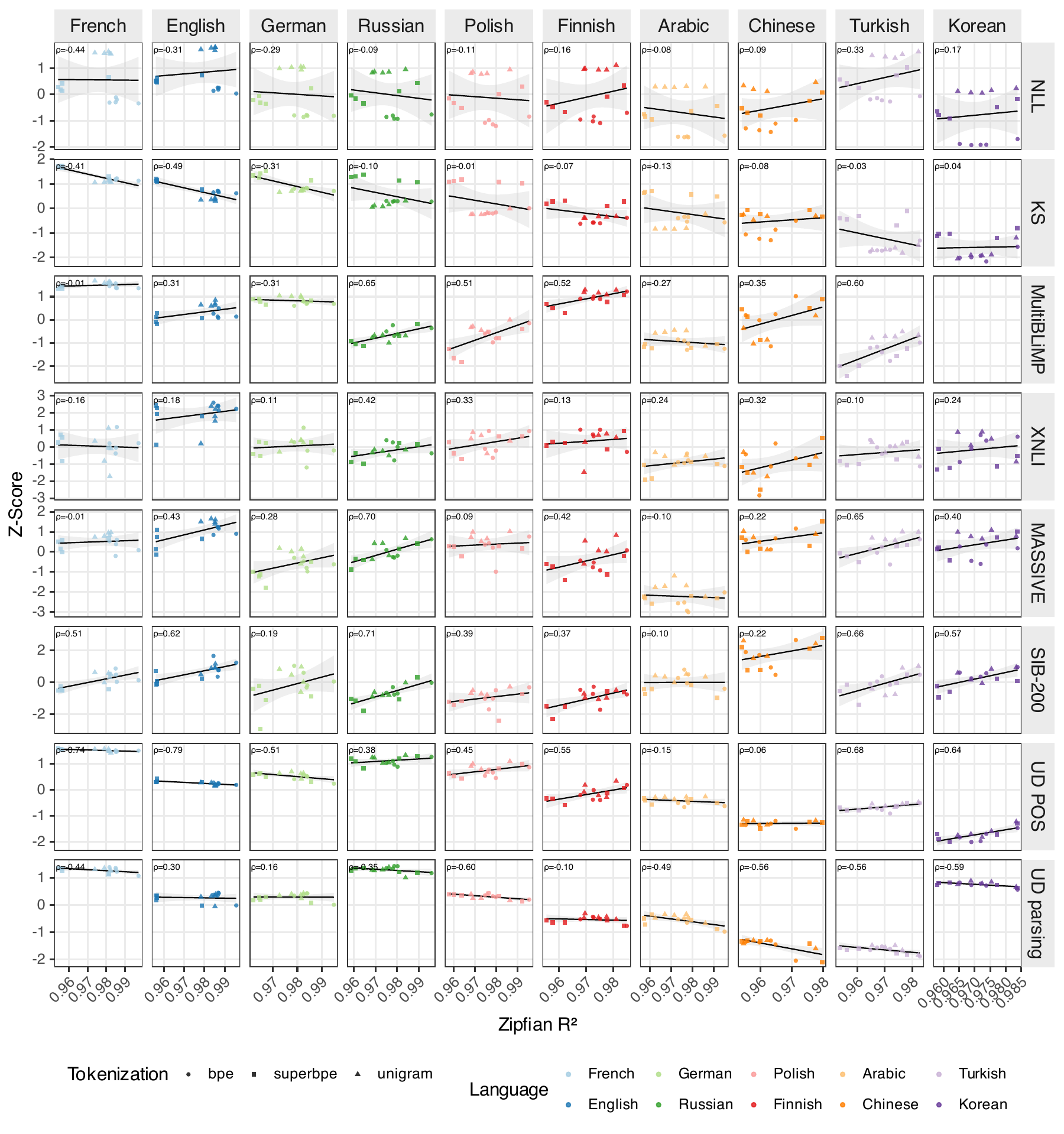}
     \caption{Task-level correlation between the Zipfian $R^2$ and model performance}
    \label{fig:zipf_r2}
\end{figure}

\section{Experiment Settings}
\subsection{Hyperparameter settings}
\label{appendix:hyperparameter}
The model architecture experimented is reported in Table~\ref{tab:model-config} and hyperparameter settings are listed in Table~\ref{tab:hyper}.

\begin{table}[t]
\small
\centering
\begin{tabular}{lcc}
\toprule
Configuration & \texttt{GPT2-small} & \texttt{GPT2-medium} \\
\midrule
Hidden size      & 768  & 1024 \\
Number of layers & 12   & 24 \\
Number of heads  & 12   & 16 \\
\bottomrule
\end{tabular}
\caption{Model configurations used in the experiments.}
\label{tab:model-config}
\end{table}

\begin{table}[]
    \centering
    \small
\begin{tabular}{cr}
\toprule
\multicolumn{2}{c}{Training}\\
\midrule
\texttt{num\_epoch} & \texttt{10}\\ \texttt{train\_amount} & 
\texttt{19M/100M/380M} \\
\texttt{batch\_size} & \texttt{128}\\
\texttt{context\_length} & \texttt{128}\\
\texttt{grad\_acc\_steps} & \texttt{1}\\
\texttt{weight\_decay} & \texttt{0.1}\\
\texttt{warmup\_steps} & \texttt{10\%}\\
\texttt{lr} & \texttt{5e-4}\\
\texttt{lr\_scheduler} & \texttt{linear}\\
\texttt{GPU} & 8*A100 GPUs\\
\bottomrule
\end{tabular}
\caption{Hyperparameter Settings}
\label{tab:hyper}
\end{table}

\subsection{Tokenizer-controlled settings}
\begin{table}[t]
\centering
\small
\begin{tabular}{lccc}
\toprule
Language & BPE & SuperBPE & Unigram \\
\midrule
AR & 10,879 & 7,909 & 8,495 \\
DE & 12,310 & 6,674 & 9,527 \\
EN & 100,000 & 6,990 & 14,196 \\
FR & 70,255 & 6,651 & 13,582 \\
TR & 6,137 & 5,826 & 4,271 \\
RU & 12,340 & 8,008 & 11,703 \\
FI & 5,781 & 5,102 & 5,388 \\
PL & 7,591 & 6,137 & 8,177 \\
ZH & 3,318 & 2,757 & --- \\
KO & 4,169 & 4,263 & 5,994 \\
\bottomrule
\end{tabular}
\caption{Vocabulary sizes by language and tokenization setting in the vocab controlled setting. For Chinese, it is impossible to achieve the same CTC count with a small vocab size, so we skip the Chinese-Unigram model.}
\label{tab:vocab-size}
\end{table}

\begin{table}[h]
\small
\centering
\begin{adjustbox}{max width=0.5\textwidth}
\begin{tabular}{llrrr}
\toprule
\textbf{Language} & \textbf{Tokenizer} & \textbf{Vocab Size} & \textbf{CTC} & \textbf{Batch Size} \\
\midrule
French   & BPE      & 65,536 & 24,440,482 & 128 \\
English  & Unigram  & 32,768 & 22,593,787 & 118 \\
Korean   & Unigram  & 8,192  & 22,350,404 & 117 \\
German    & Unigram  & 32,768 & 21,058,271 & 110 \\
Russian & Unigram  & 65,536 & 19,747,070 & 103 \\
Arabic  & Unigram  & 32,768 & 19,712,087 & 103 \\
Polish   & Unigram  & 81,920 & 18,185,007 & 95  \\
Finnish & BPE      & 81,920 & 18,044,106 & 94  \\
Turkish  & Unigram  & 81,920 & 16,234,672 & 85  \\
Chinese  & SuperBPE & 65,536 & 14,157,276 & 74  \\
\bottomrule
\end{tabular}
\end{adjustbox}
\caption{Optimal Tokenization and Batch Size Configuration per Language}
\label{tab:batch-size}
\end{table}

\section{Task-specific results}
\subsection{Task-specific ranking of Mean \texttt{z}-score}
See Figure~\ref{fig:languagewise}.

\subsection{Correlation between model performance and tokenizer measures}
See Figures~\ref{fig:ctc}-\ref{fig:zipf_r2}.
\label{sec:task-specific}




\subsection{Task-specific learning trajectory}

\begin{figure}
    \centering
    \includegraphics[width=\linewidth]{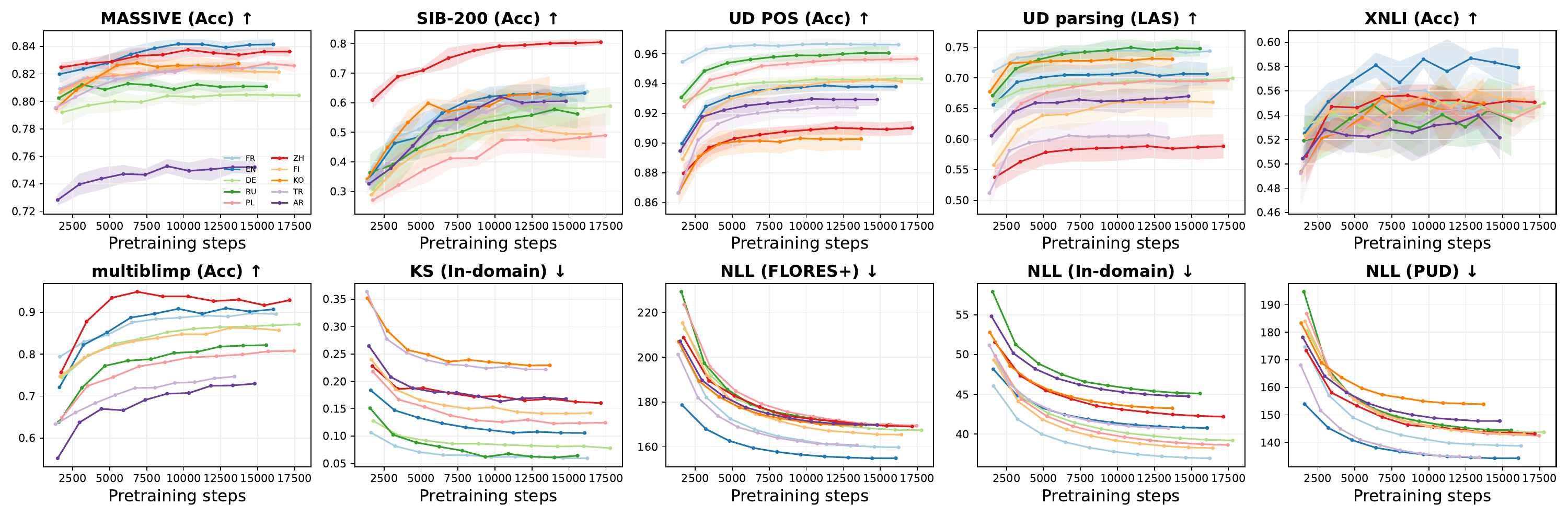}
    \caption{The learning trajectory of each task for each language's best model}
    \label{fig:lt_ckpt}
\end{figure}

The task-specific learning trajectory for each language model can be found in \Cref{fig:lt_ckpt}.

\subsection{Task-specific ranking comparison between ParalleLM models and Goldfish models}
\begin{figure}
    \centering
    \includegraphics[width=0.9\linewidth]{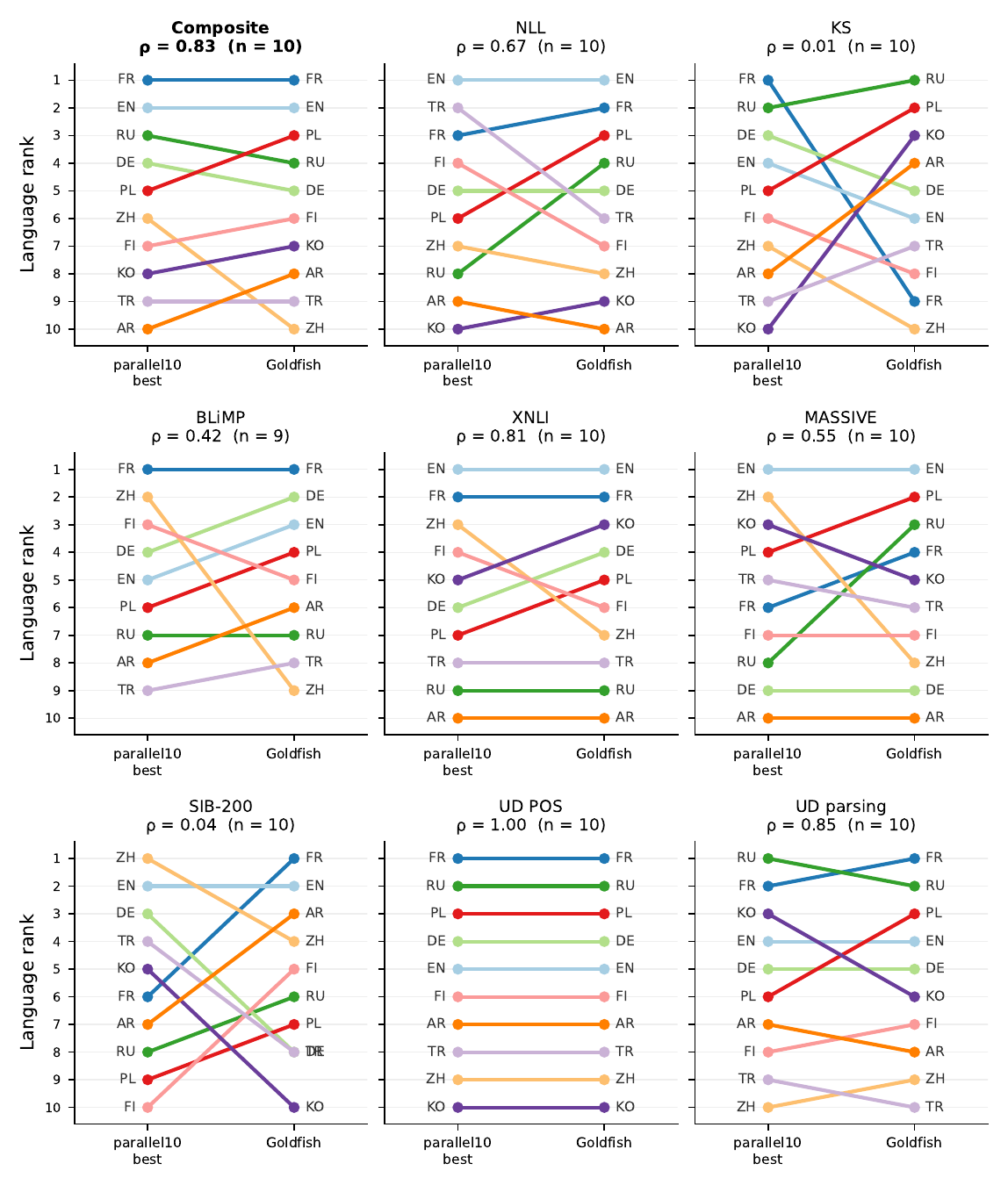}
    \caption{Task-specific ranking comparison between ParalleLM models and Goldfish models}
    \label{fig:parallel_vs_goldfish}
\end{figure}

\begin{figure}
\includegraphics[width=0.5\linewidth]{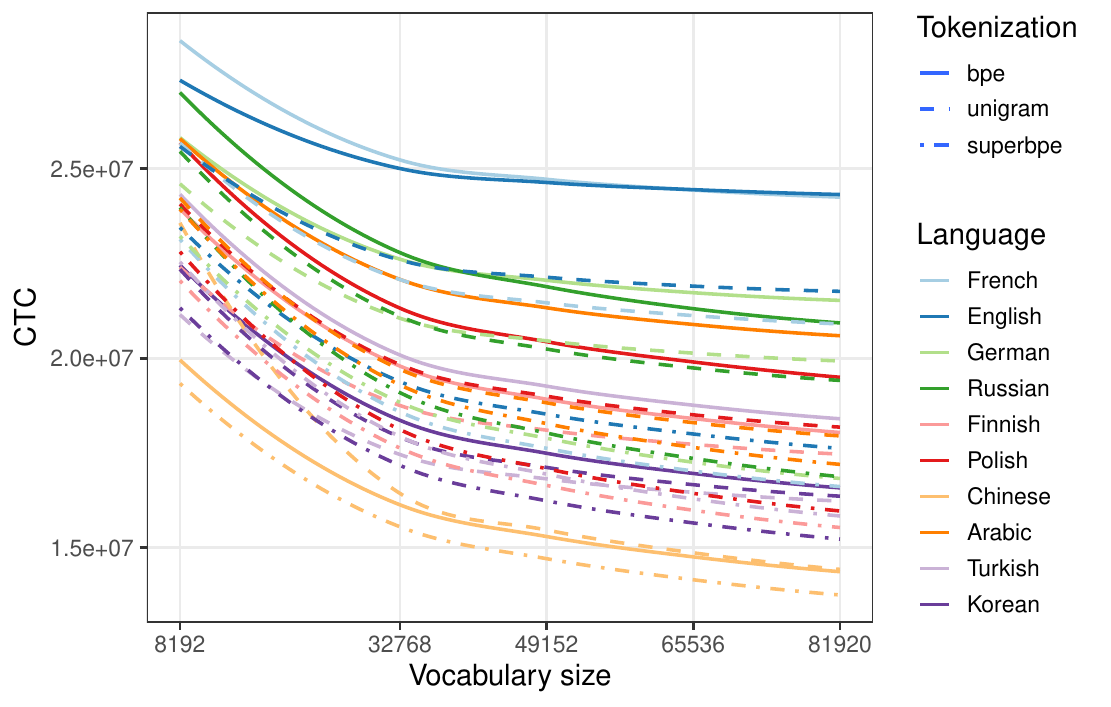}
    \caption{Corpus Token Counts of different languages with different tokenizers}
    \label{fig:ctccount}
\end{figure}

\section{Other results \& Analysis}

\subsection{Main mixed-effects Model}
\label{app:mixed_model}
\subsubsection{mixed-effects model for Hypothesis 4.1}
We report the main mixed-effects model results in \Cref{tab:omnibus_f_tests} (F test), \Cref{tab:simple_effects} (language-specific simple effects), and \Cref{tab:mixed} (main effects and interaction effects).

\begin{table}[th]
\centering
\small
\caption{$F$-tests for fixed effects in the
linear mixed-effects model predicting language model performance.
Denominator degrees of freedom are estimated using Satterthwaite's
approximation. $^{*}p<.05$, $^{**}p<.01$, $^{***}p<.001$.}
\label{tab:omnibus_f_tests}
\begin{tabular}{lrrrl}
\toprule
Effect & NumDF & DenDF & $F$ & $p$ \\
\midrule
Tokenization & 2 & 8.92 & 1.88 & .208 \\
Language & 9 & 9.71 & 4.09 & .021* \\
Vocabulary size & 1 & 5.03 & 13.42 & .014* \\
Tokenization $\times$ Language 
    & 18 & 785.28 & 2.43 & \textbf{$< .001$}*** \\
Language $\times$ Vocabulary size 
    & 9 & 785.51 & 9.41 & \textbf{$< .001$}*** \\
\bottomrule
\end{tabular}

\end{table}

\begingroup
\footnotesize
\begin{longtable}{llrrrrr}
\caption{Language-specific simple effects derived from the fitted
linear mixed-effects model. Tokenization effects represent
deviations from the mean performance across the three tokenization
algorithms within each language. Vocabulary size effects represent
the estimated change in standardized model performance per
doubling of vocabulary size within each language. Degrees of
freedom are estimated using Satterthwaite's approximation.
$p$-values are unadjusted.
$^{*}p<.05$, $^{**}p<.01$, $^{***}p<.001$.}
\label{tab:simple_effects} \\
\toprule
 & Term & Estimate & SE & $df$ & $t$ & $p$ \\
\midrule
\endfirsthead
\multicolumn{7}{l}{\small\itshape Table \thetable{} (continued)} \\
\toprule
 & Term & Estimate & SE & $df$ & $t$ & $p$ \\
\midrule
\endhead
\midrule
\multicolumn{7}{r}{\small\itshape continued on next page} \\
\endfoot
\bottomrule
\endlastfoot

\multicolumn{7}{l}{\textbf{Tokenization within each language}} \\
\addlinespace

\multicolumn{7}{l}{\textit{Arabic}} \\
 & BPE      & $-0.094$ & 0.092 & 11.52 & $-1.02$ & .329 \\
 & Unigram  & $0.276$  & 0.143 & 6.80  & $1.93$  & .096 \\
 & SuperBPE & $-0.182$ & 0.160 & 9.77  & $-1.14$ & .284 \\
\addlinespace

\multicolumn{7}{l}{\textit{Chinese}} \\
 & BPE      & $-0.127$ & 0.092 & 11.52 & $-1.37$ & .196 \\
 & Unigram  & $0.094$  & 0.143 & 6.80  & $0.66$  & .531 \\
 & SuperBPE & $0.032$  & 0.160 & 9.77  & $0.20$  & .844 \\
\addlinespace

\multicolumn{7}{l}{\textit{English}} \\
 & BPE      & $0.061$  & 0.092 & 11.52 & $0.66$  & .524 \\
 & Unigram  & $0.250$  & 0.143 & 6.80  & $1.75$  & .125 \\
 & SuperBPE & $-0.311$ & 0.160 & 9.77  & $-1.94$ & .082 \\
\addlinespace

\multicolumn{7}{l}{\textit{Finnish}} \\
 & BPE      & $-0.038$ & 0.092 & 11.52 & $-0.42$ & .684 \\
 & Unigram  & $0.251$  & 0.143 & 6.80  & $1.76$  & .123 \\
 & SuperBPE & $-0.213$ & 0.160 & 9.77  & $-1.33$ & .215 \\
\addlinespace

\multicolumn{7}{l}{\textit{French}} \\
 & BPE      & $-0.001$ & 0.092 & 11.52 & $-0.02$ & .988 \\
 & Unigram  & $0.169$  & 0.143 & 6.80  & $1.18$  & .278 \\
 & SuperBPE & $-0.167$ & 0.160 & 9.77  & $-1.04$ & .322 \\
\addlinespace

\multicolumn{7}{l}{\textit{German}} \\
 & BPE      & $-0.002$ & 0.092 & 11.52 & $-0.02$ & .984 \\
 & Unigram  & $0.306$  & 0.143 & 6.80  & $2.14$  & .070 \\
 & SuperBPE & $-0.304$ & 0.160 & 9.77  & $-1.90$ & .087 \\
\addlinespace

\multicolumn{7}{l}{\textit{Korean}} \\
 & BPE      & $-0.138$ & 0.096 & 13.49 & $-1.44$ & .173 \\
 & Unigram  & $0.336$  & 0.145 & 7.28  & $2.31$  & .053 \\
 & SuperBPE & $-0.198$ & 0.162 & 10.32 & $-1.22$ & .251 \\
\addlinespace

\multicolumn{7}{l}{\textit{Polish}} \\
 & BPE      & $-0.175$ & 0.092 & 11.52 & $-1.90$ & .083 \\
 & Unigram  & $0.294$  & 0.143 & 6.80  & $2.06$  & .079 \\
 & SuperBPE & $-0.119$ & 0.160 & 9.77  & $-0.75$ & .474 \\
\addlinespace

\multicolumn{7}{l}{\textit{Russian}} \\
 & BPE      & $-0.019$ & 0.092 & 11.52 & $-0.20$ & .844 \\
 & Unigram  & $0.083$  & 0.143 & 6.80  & $0.58$  & .578 \\
 & SuperBPE & $-0.065$ & 0.160 & 9.77  & $-0.41$ & .695 \\
\addlinespace

\multicolumn{7}{l}{\textit{Turkish}} \\
 & BPE      & $-0.093$ & 0.092 & 11.52 & $-1.01$ & .335 \\
 & Unigram  & $0.275$  & 0.143 & 6.80  & $1.92$  & .097 \\
 & SuperBPE & $-0.182$ & 0.160 & 9.77  & $-1.14$ & .283 \\

\midrule
\multicolumn{7}{l}{\textbf{Vocabulary size within each language}} \\
\addlinespace
 & Arabic   & $0.022$         & 0.044 & 23.43 & $0.51$  & .618 \\
 & Chinese  & $-0.347^{***}$  & 0.044 & 23.43 & $-7.87$ & $<.001$ \\
 & English  & $0.008$         & 0.044 & 23.43 & $0.17$  & .863 \\
 & Finnish  & $-0.118^{*}$    & 0.044 & 23.43 & $-2.68$ & .013 \\
 & French   & $-0.034$        & 0.044 & 23.43 & $-0.77$ & .449 \\
 & German   & $-0.077$        & 0.044 & 23.43 & $-1.75$ & .094 \\
 & Korean   & $-0.108^{*}$    & 0.047 & 29.61 & $-2.30$ & .029 \\
 & Polish   & $-0.158^{**}$   & 0.044 & 23.43 & $-3.60$ & .002 \\
 & Russian  & $-0.144^{**}$   & 0.044 & 23.43 & $-3.28$ & .003 \\
 & Turkish  & $-0.140^{**}$   & 0.044 & 23.43 & $-3.18$ & .004 \\

\end{longtable}
\endgroup

\begingroup
\footnotesize
\begin{longtable}{llrrrrr}
\caption{Fixed effects of the linear mixed-effects model. Categorical predictors are sum-coded, and vocabulary size is $\log_2$-transformed and centred. Categorical main effects represent deviations from the grand mean at the centred vocabulary size. Interaction coefficients represent deviations from additivity or from the average vocabulary-size slope. Estimates for all factor levels, including those omitted under sum coding, are obtained using linear contrasts. Degrees of freedom are estimated using Satterthwaite's approximation. $^{*}p<.05$, $^{**}p<.01$, $^{***}p<.001$.}
\label{tab:mixed} \\
\toprule
 & Term & Estimate & SE & $df$ & $t$ & $p$ \\
\midrule
\endfirsthead
\multicolumn{7}{l}{\small\itshape Table \thetable{} (continued)} \\
\toprule
 & Term & Estimate & SE & $df$ & $t$ & $p$ \\
\midrule
\endhead
\midrule
\multicolumn{7}{r}{\small\itshape continued on next page} \\
\endfoot
\bottomrule
\endlastfoot
\multicolumn{7}{l}{\textbf{Main effects}} \\
 & Intercept & $-0.001$ & 0.014 & 779.6 & $-0.08$ & .938 \\
\addlinespace
\multicolumn{7}{l}{\textit{Tokenization}} \\
 & BPE & $-0.063$ & 0.075 & 5.0 & $-0.84$ & .441 \\
 & Unigram & $0.233$ & 0.132 & 5.0 & $1.76$ & .138 \\
 & SuperBPE & $-0.171$ & 0.151 & 7.7 & $-1.13$ & .292 \\
\addlinespace
\multicolumn{7}{l}{\textit{Language}} \\
 & Arabic & $-0.883^{*}$ & 0.316 & 5.0 & $-2.80$ & .038 \\
 & Chinese & $0.087$ & 0.801 & 38.3 & $0.11$ & .914 \\
 & English & $0.960^{**}$ & 0.230 & 5.0 & $4.17$ & .009 \\
 & Finnish & $-0.015$ & 0.268 & 5.0 & $-0.06$ & .956 \\
 & French & $0.673^{*}$ & 0.244 & 5.0 & $2.76$ & .040 \\
 & German & $0.184$ & 0.252 & 5.0 & $0.73$ & .498 \\
 & Korean & $-0.347$ & 0.316 & 5.2 & $-1.10$ & .321 \\
 & Polish & $-0.167$ & 0.223 & 5.0 & $-0.75$ & .487 \\
 & Russian & $-0.197$ & 0.194 & 5.0 & $-1.02$ & .355 \\
 & Turkish & $-0.295$ & 0.347 & 5.0 & $-0.85$ & .434 \\
\addlinespace
 & Vocabulary size ($\log_2$) & $-0.110^{*}$ & 0.030 & 5.0 & $-3.66$ & .014 \\
\midrule
\multicolumn{7}{l}{\textbf{Interactions}} \\
\multicolumn{7}{l}{\textit{Tokenization $\times$ language}} \\
 & BPE $\times$ Arabic & $-0.031$ & 0.054 & 785.2 & $-0.58$ & .561 \\
 & Unigram $\times$ Arabic & $0.042$ & 0.054 & 785.2 & $0.79$ & .432 \\
 & SuperBPE $\times$ Arabic & $-0.011$ & 0.054 & 785.2 & $-0.20$ & .838 \\
 & BPE $\times$ Chinese & $-0.064$ & 0.054 & 785.2 & $-1.19$ & .236 \\
 & Unigram $\times$ Chinese & $-0.139^{*}$ & 0.054 & 785.2 & $-2.58$ & .010 \\
 & SuperBPE $\times$ Chinese & $0.203^{***}$ & 0.054 & 785.2 & $3.77$ & $< .001$ \\
 & BPE $\times$ English & $0.123^{*}$ & 0.054 & 785.2 & $2.28$ & .023 \\
 & Unigram $\times$ English & $0.017$ & 0.054 & 785.2 & $0.31$ & .756 \\
 & SuperBPE $\times$ English & $-0.140^{**}$ & 0.054 & 785.2 & $-2.59$ & .010 \\
 & BPE $\times$ Finnish & $0.024$ & 0.054 & 785.2 & $0.45$ & .654 \\
 & Unigram $\times$ Finnish & $0.018$ & 0.054 & 785.2 & $0.33$ & .744 \\
 & SuperBPE $\times$ Finnish & $-0.042$ & 0.054 & 785.2 & $-0.78$ & .438 \\
 & BPE $\times$ French & $0.061$ & 0.054 & 785.2 & $1.13$ & .257 \\
 & Unigram $\times$ French & $-0.065$ & 0.054 & 785.2 & $-1.20$ & .230 \\
 & SuperBPE $\times$ French & $0.004$ & 0.054 & 785.2 & $0.07$ & .946 \\
 & BPE $\times$ German & $0.061$ & 0.054 & 785.2 & $1.13$ & .261 \\
 & Unigram $\times$ German & $0.073$ & 0.054 & 785.2 & $1.35$ & .178 \\
 & SuperBPE $\times$ German & $-0.134^{*}$ & 0.054 & 785.2 & $-2.48$ & .014 \\
 & BPE $\times$ Korean & $-0.075$ & 0.059 & 786.8 & $-1.28$ & .202 \\
 & Unigram $\times$ Korean & $0.102$ & 0.059 & 786.1 & $1.73$ & .084 \\
 & SuperBPE $\times$ Korean & $-0.027$ & 0.059 & 785.7 & $-0.45$ & .650 \\
 & BPE $\times$ Polish & $-0.112^{*}$ & 0.054 & 785.2 & $-2.08$ & .037 \\
 & Unigram $\times$ Polish & $0.061$ & 0.054 & 785.2 & $1.13$ & .258 \\
 & SuperBPE $\times$ Polish & $0.051$ & 0.054 & 785.2 & $0.95$ & .341 \\
 & BPE $\times$ Russian & $0.044$ & 0.054 & 785.2 & $0.82$ & .414 \\
 & Unigram $\times$ Russian & $-0.150^{**}$ & 0.054 & 785.2 & $-2.78$ & .006 \\
 & SuperBPE $\times$ Russian & $0.106^{*}$ & 0.054 & 785.2 & $1.96$ & .050 \\
 & BPE $\times$ Turkish & $-0.030$ & 0.054 & 785.2 & $-0.56$ & .576 \\
 & Unigram $\times$ Turkish & $0.041$ & 0.054 & 785.2 & $0.76$ & .445 \\
 & SuperBPE $\times$ Turkish & $-0.011$ & 0.054 & 785.2 & $-0.21$ & .837 \\
\addlinespace
\multicolumn{7}{l}{\textit{Vocabulary size $\times$ language}} \\
 & Arabic & $0.132^{***}$ & 0.032 & 785.2 & $4.07$ & $< .001$ \\
 & Chinese & $-0.237^{***}$ & 0.032 & 785.2 & $-7.31$ & $< .001$ \\
 & English & $0.117^{***}$ & 0.032 & 785.2 & $3.62$ & $< .001$ \\
 & Finnish & $-0.008$ & 0.032 & 785.2 & $-0.25$ & .799 \\
 & French & $0.076^{*}$ & 0.032 & 785.2 & $2.33$ & .020 \\
 & German & $0.033$ & 0.032 & 785.2 & $1.00$ & .315 \\
 & Korean & $0.002$ & 0.035 & 788.2 & $0.06$ & .956 \\
 & Polish & $-0.049$ & 0.032 & 785.2 & $-1.51$ & .133 \\
 & Russian & $-0.035$ & 0.032 & 785.2 & $-1.07$ & .283 \\
 & Turkish & $-0.030$ & 0.032 & 785.2 & $-0.94$ & .348 \\
\end{longtable}
\endgroup

\subsubsection{mixed-effects model for Goldfish models}
\begin{table*}
\centering
\caption{Fixed-effect estimates from the linear mixed-effects
models predicting Goldfish language model performance across
50 languages at four training data sizes.
Positive coefficients indicate better performance.
We report standardized regression coefficients ($\beta$),
$p$-values, and variance inflation factors (VIFs).
For each training data size, $p$-values are adjusted for
multiple comparisons across the ten typological predictors
using the BH procedure. 
$^{*}p<.05$, $^{**}p<.01$, $^{***}p<.001$.}
\label{tab:goldfish_mixed}
\setlength{\tabcolsep}{4pt}
\begin{adjustbox}{max width=\textwidth}
\begin{tabular}{l*{4}{rrr}}
\toprule
& \multicolumn{3}{c}{5MB}
& \multicolumn{3}{c}{10MB}
& \multicolumn{3}{c}{100MB}
& \multicolumn{3}{c}{1GB} \\
\cmidrule(lr){2-4}
\cmidrule(lr){5-7}
\cmidrule(lr){8-10}
\cmidrule(lr){11-13}
Predictor
& $\beta$ & $p$ & VIF
& $\beta$ & $p$ & VIF
& $\beta$ & $p$ & VIF
& $\beta$ & $p$ & VIF \\
\midrule
\multicolumn{13}{l}{\textbf{Distance to English}} \\
Word order
& $+0.01$ & .971 & 1.3
& $-0.01$ & .949 & 1.3
& $\mathbf{-0.35}^{*}$ & .015 & 1.3
& $\mathbf{-0.44}^{***}$ & $<.001$ & 1.3 \\
Locus of marking
& $+0.01$ & .971 & 2.3
& $+0.01$ & .949 & 2.2
& $+0.23$ & .156 & 2.2
& $\mathbf{+0.31}^{*}$ & .030 & 2.3 \\
Fusion
& $+0.14$ & .571 & 1.6
& $+0.12$ & .627 & 1.6
& $-0.12$ & .608 & 1.7
& $\mathbf{-0.29}^{*}$ & .050 & 1.9 \\
Flexivity
& $+0.11$ & .587 & 2.2
& $+0.15$ & .601 & 2.1
& $+0.03$ & .787 & 2.1
& $-0.08$ & .686 & 2.1 \\
Informativity
& $-0.19$ & .479 & 2.0
& $-0.26$ & .203 & 1.9
& $-0.05$ & .651 & 1.7
& $+0.03$ & .717 & 1.7 \\
\midrule
\multicolumn{13}{l}{\textbf{Raw value}} \\
Word order
& $+0.30$ & .305 & 1.6
& $+0.33$ & .203 & 1.6
& $\mathbf{+0.33}^{*}$ & .035 & 1.6
& $\mathbf{+0.24}^{*}$ & .050 & 1.6 \\
Locus of marking
& $+0.09$ & .571 & 1.5
& $+0.06$ & .779 & 1.5
& $+0.06$ & .651 & 1.6
& $+0.03$ & .717 & 1.5 \\
Fusion
& $-0.26$ & .479 & 2.1
& $-0.22$ & .578 & 2.1
& $-0.09$ & .651 & 2.1
& $-0.09$ & .650 & 2.2 \\
Flexivity
& $-0.25$ & .558 & 3.7
& $-0.25$ & .601 & 3.6
& $-0.20$ & .608 & 3.6
& $-0.07$ & .717 & 4.0 \\
Informativity
& $+0.15$ & .558 & 2.2
& $+0.23$ & .303 & 2.2
& $+0.23$ & .156 & 2.3
& $+0.20$ & .102 & 2.3 \\
\midrule
\multicolumn{13}{l}{\textbf{Covariates}} \\
Resource level
& $-0.05$ & .586 & 1.1
& $-0.08$ & .431 & 1.1
& $+0.15$ & .071 & 1.2
& $\mathbf{+0.25}^{**}$ & .001 & 1.2 \\
Bigram PPL
& $\mathbf{-0.88}^{***}$ & $<.001$ & 1.3
& $\mathbf{-0.85}^{***}$ & $<.001$ & 1.3
& $\mathbf{-0.64}^{***}$ & $<.001$ & 1.3
& $\mathbf{-0.51}^{***}$ & $<.001$ & 1.4 \\
\bottomrule
\end{tabular}
\end{adjustbox}
\end{table*}

\subsection{CTC \& Tokenizer}
\label{ctc_tokenizer}
See Figure~\ref{fig:ctccount}.

\subsection{Typological features used from Grambank}
\label{ling_feature}
\clearpage
\begingroup\fontsize{6}{9}\selectfont
\begin{longtable}[t]{rl>{\raggedright\arraybackslash}p{3cm}p{1cm}cccccccccc}
\caption{\label{tab:grambank_features}Grambank feature values for the ten languages included in ParalleLM. Only features with non-missing values across all ten languages are included. WO = word order (14 features), LM = locus of marking (25), FU = fusion (65), FL = flexivity (24), and IN = informativity (63 features grouped into 50 grammatical functions). Features may belong to multiple domains. A dash indicates features included only in the overall typological distance. All 161 features contribute to the overall distance. The table reports original feature values prior to any recoding or aggregation.}\\

\toprule
No. & ID & Feature & Domain
& AR & ZH & EN & FI & FR & DE & KO & PL & RU & TR \\
\midrule
\endfirsthead

\multicolumn{14}{l}{\small\itshape
Table \thetable{} (continued)} \\
\toprule
No. & ID & Feature & Domain
& AR & ZH & EN & FI & FR & DE & KO & PL & RU & TR \\
\midrule
\endhead
\midrule
\multicolumn{14}{r}{\small\itshape Continued on next page} \\
\endfoot

\bottomrule
\endlastfoot
1 & GB020 & Are there definite or specific articles? & IN & 1 & 0 & 1 & 0 & 1 & 1 & 0 & 0 & 0 & 0\\
2 & GB021 & Do indefinite nominals commonly have indefinite articles? & IN & 1 & 0 & 1 & 0 & 1 & 1 & 0 & 0 & 0 & 0\\
3 & GB022 & Are there prenominal articles? & WO & 1 & 0 & 1 & 0 & 1 & 1 & 0 & 0 & 0 & 1\\
4 & GB023 & Are there postnominal articles? & WO & 1 & 0 & 0 & 0 & 0 & 0 & 0 & 0 & 0 & 0\\
5 & GB024 & What is the order of numeral and noun in the NP? & WO & 3 & 1 & 1 & 1 & 1 & 1 & 2 & 1 & 1 & 1\\
\addlinespace
6 & GB025 & What is the order of adnominal demonstrative and noun? & WO & 1 & 1 & 1 & 1 & 3 & 1 & 1 & 1 & 1 & 1\\
7 & GB027 & Are nominal conjunction and comitative expressed by different elements? & IN & 1 & 1 & 1 & 1 & 0 & 1 & 1 & 1 & 1 & 0\\
8 & GB028 & Is there a distinction between inclusive and exclusive? & IN & 0 & 1 & 0 & 0 & 0 & 0 & 0 & 0 & 0 & 0\\
9 & GB030 & Is there a gender distinction in independent 3rd person pronouns? & FL, IN & 1 & 0 & 1 & 0 & 1 & 1 & 0 & 1 & 1 & 0\\
10 & GB031 & Is there a dual or unit augmented form (in addition to plural or augmented) for all person categories in the pronoun system? & IN & 1 & 0 & 0 & 0 & 0 & 0 & 0 & 0 & 0 & 0\\
\addlinespace
11 & GB035 & Are there three or more distance contrasts in demonstratives? & IN & 0 & 0 & 0 & 0 & 0 & 0 & 1 & 0 & 0 & 1\\
12 & GB036 & Do demonstratives show an elevation distinction? & IN & 0 & 0 & 0 & 0 & 0 & 0 & 0 & 0 & 0 & 0\\
13 & GB037 & Do demonstratives show a visible-nonvisible distinction? & IN & 0 & 0 & 0 & 0 & 0 & 0 & 0 & 0 & 0 & 0\\
14 & GB038 & Are there demonstrative classifiers? & FL, IN & 0 & 1 & 0 & 0 & 0 & 0 & 0 & 0 & 0 & 0\\
15 & GB041 & Are there several nouns (more than three) which are suppletive for number? & FL & 0 & 0 & 0 & 0 & 0 & 0 & 0 & 0 & 1 & 0\\
\addlinespace
16 & GB042 & Is there productive overt morphological singular marking on nouns? & LM, FU, IN & 0 & 0 & 0 & 0 & 0 & 0 & 0 & 1 & 1 & 0\\
17 & GB043 & Is there productive morphological dual marking on nouns? & LM, FU, IN & 1 & 0 & 0 & 0 & 0 & 0 & 0 & 0 & 0 & 0\\
18 & GB044 & Is there productive morphological plural marking on nouns? & LM, FU, IN & 1 & 0 & 1 & 1 & 1 & 1 & 1 & 1 & 1 & 1\\
19 & GB046 & Is there an associative plural marker for nouns? & IN & 0 & 0 & 0 & 0 & 0 & 1 & 1 & 0 & 0 & 1\\
20 & GB047 & Is there a productive morphological pattern for deriving an action/state noun from a verb? & FU & 1 & 0 & 1 & 1 & 1 & 1 & 1 & 1 & 1 & 1\\
\addlinespace
21 & GB048 & Is there a productive morphological pattern for deriving an agent noun from a verb? & FU & 1 & 0 & 1 & 1 & 1 & 1 & 1 & 1 & 1 & 1\\
22 & GB049 & Is there a productive morphological pattern for deriving an object noun from a verb? & FU & 1 & 0 & 1 & 1 & 1 & 1 & 1 & 1 & 1 & 1\\
23 & GB051 & Is there a gender/noun class system where sex is a factor in class assignment? & FL, IN & 1 & 0 & 0 & 0 & 1 & 1 & 0 & 1 & 1 & 0\\
24 & GB052 & Is there a gender/noun class system where shape is a factor in class assignment? & FL, IN & 0 & 0 & 0 & 0 & 0 & 0 & 0 & 0 & 0 & 0\\
25 & GB053 & Is there a gender/noun class system where animacy is a factor in class assignment? & FL, IN & 0 & 0 & 0 & 0 & 0 & 0 & 0 & 1 & 1 & 0\\
\addlinespace
26 & GB054 & Is there a gender/noun class system where plant status is a factor in class assignment? & FL, IN & 0 & 0 & 0 & 0 & 0 & 0 & 0 & 0 & 0 & 0\\
27 & GB057 & Are there numeral classifiers? & FL, IN & 0 & 1 & 0 & 0 & 0 & 0 & 1 & 1 & 0 & 0\\
28 & GB058 & Are there possessive classifiers? & FL, IN & 0 & 0 & 0 & 0 & 0 & 0 & 0 & 0 & 0 & 0\\
29 & GB059 & Is the adnominal possessive construction different for alienable and inalienable nouns? & IN & 0 & 0 & 0 & 0 & 0 & 0 & 0 & 1 & 0 & 0\\
30 & GB065 & What is the pragmatically unmarked order of adnominal possessor noun and possessed noun? & WO & 2 & 1 & 1 & 1 & 2 & 3 & 1 & 1 & 1 & 1\\
\addlinespace
31 & GB069 & Do core adjectives (defined semantically as property concepts; value, shape, age, dimension) used attributively require the same morphological treatment as verbs? & -- & 1 & 0 & 0 & 0 & 0 & 0 & 1 & 0 & 0 & 0\\
32 & GB070 & Are there morphological cases for non-pronominal core arguments (i.e. S/A/P)? & LM, FU & 1 & 0 & 0 & 1 & 0 & 1 & 1 & 1 & 1 & 1\\
33 & GB071 & Are there morphological cases for pronominal core arguments (i.e. S/A/P)? & LM, FU & 1 & 0 & 1 & 1 & 1 & 1 & 0 & 1 & 1 & 1\\
34 & GB072 & Are there morphological cases for oblique non-pronominal NPs (i.e. not S/A/P)? & LM, FU & 1 & 0 & 0 & 1 & 0 & 1 & 1 & 0 & 1 & 1\\
35 & GB074 & Are there prepositions? & WO, FU & 1 & 1 & 1 & 1 & 1 & 1 & 0 & 1 & 1 & 0\\
\addlinespace
36 & GB075 & Are there postpositions? & WO, FU & 0 & 0 & 0 & 1 & 0 & 1 & 1 & 0 & 0 & 1\\
37 & GB079 & Do verbs have prefixes/proclitics, other than those that only mark A, S or P (do include portmanteau: A \& S + TAM)? & FU & 1 & 0 & 0 & 0 & 0 & 1 & 0 & 1 & 1 & 0\\
38 & GB080 & Do verbs have suffixes/enclitics, other than those that only mark A, S or P (do include portmanteau: A \& S + TAM)? & FU & 1 & 0 & 1 & 1 & 1 & 1 & 1 & 1 & 1 & 1\\
39 & GB081 & Is there productive infixation in verbs? & FU & 0 & 0 & 0 & 0 & 0 & 0 & 0 & 1 & 0 & 0\\
40 & GB082 & Is there overt morphological marking of present tense on verbs? & FU, IN & 1 & 0 & 0 & 0 & 1 & 1 & 0 & 1 & 1 & 1\\
\addlinespace
41 & GB083 & Is there overt morphological marking on the verb dedicated to past tense? & FU, IN & 1 & 0 & 1 & 1 & 1 & 1 & 1 & 1 & 1 & 1\\
42 & GB084 & Is there overt morphological marking on the verb dedicated to future tense? & FU, IN & 1 & 0 & 0 & 0 & 1 & 0 & 1 & 1 & 1 & 1\\
43 & GB089 & Can the S argument be indexed by a suffix/enclitic on the verb in the simple main clause? & LM, FU & 1 & 0 & 1 & 1 & 1 & 1 & 0 & 1 & 1 & 1\\
44 & GB090 & Can the S argument be indexed by a prefix/proclitic on the verb in the simple main clause? & LM, FU & 1 & 0 & 0 & 0 & 0 & 0 & 0 & 0 & 0 & 0\\
45 & GB091 & Can the A argument be indexed by a suffix/enclitic on the verb in the simple main clause? & LM, FU & 1 & 0 & 1 & 1 & 1 & 1 & 0 & 1 & 1 & 1\\
\addlinespace
46 & GB092 & Can the A argument be indexed by a prefix/proclitic on the verb in the simple main clause? & LM, FU & 1 & 0 & 0 & 0 & 0 & 0 & 0 & 0 & 0 & 0\\
47 & GB093 & Can the P argument be indexed by a suffix/enclitic on the verb in the simple main clause? & LM, FU & 1 & 0 & 0 & 0 & 0 & 0 & 0 & 0 & 0 & 0\\
48 & GB094 & Can the P argument be indexed by a prefix/proclitic on the verb in the simple main clause? & LM, FU & 0 & 0 & 0 & 0 & 1 & 0 & 0 & 0 & 0 & 0\\
49 & GB095 & Are variations in marking strategies of core participants based on TAM distinctions? & FL & 1 & 0 & 1 & 0 & 0 & 0 & 0 & 1 & 0 & 0\\
50 & GB096 & Are variations in marking strategies of core participants based on verb classes? & FL & 0 & 0 & 0 & 0 & 0 & 1 & 0 & 1 & 0 & 0\\
\addlinespace
51 & GB098 & Are variations in marking strategies of core participants based on person distinctions? & FL & 0 & 0 & 1 & 0 & 0 & 0 & 0 & 1 & 1 & 0\\
52 & GB099 & Can verb stems alter according to the person of a core participant? & LM, FL & 1 & 0 & 0 & 0 & 1 & 1 & 0 & 0 & 1 & 0\\
53 & GB103 & Is there a benefactive applicative marker on the verb (including indexing)? & FU, IN & 0 & 0 & 0 & 0 & 0 & 0 & 0 & 0 & 0 & 0\\
54 & GB104 & Is there an instrumental applicative marker on the verb (including indexing)? & FU, IN & 0 & 0 & 0 & 0 & 0 & 0 & 0 & 0 & 0 & 0\\
55 & GB107 & Can standard negation be marked by an affix, clitic or modification of the verb? & FU & 0 & 0 & 1 & 0 & 1 & 0 & 1 & 0 & 0 & 1\\
\addlinespace
56 & GB108 & Is there directional or locative morphological marking on verbs? & FU, IN & 0 & 0 & 0 & 0 & 0 & 1 & 0 & 1 & 0 & 0\\
57 & GB111 & Are there conjugation classes? & FL & 1 & 0 & 1 & 1 & 1 & 1 & 1 & 1 & 1 & 0\\
58 & GB113 & Are there verbal affixes or clitics that turn intransitive verbs into transitive ones? & FU & 0 & 0 & 1 & 1 & 0 & 1 & 1 & 1 & 1 & 1\\
59 & GB114 & Is there a phonologically bound reflexive marker on the verb? & LM, FU, IN & 1 & 0 & 0 & 1 & 1 & 0 & 1 & 0 & 1 & 1\\
60 & GB115 & Is there a phonologically bound reciprocal marker on the verb? & LM, FU, IN & 1 & 0 & 0 & 0 & 1 & 0 & 1 & 0 & 0 & 1\\
\addlinespace
61 & GB116 & Do verbs classify the shape, size or consistency of absolutive arguments by means of incorporated nouns, verbal affixes or suppletive verb stems? & FL, IN & 0 & 0 & 0 & 0 & 0 & 0 & 0 & 0 & 0 & 0\\
62 & GB118 & Are there serial verb constructions? & -- & 1 & 1 & 1 & 0 & 0 & 0 & 0 & 1 & 0 & 1\\
63 & GB122 & Is verb compounding a regular process? & -- & 0 & 1 & 0 & 0 & 0 & 0 & 1 & 0 & 0 & 0\\
64 & GB123 & Are there verb-adjunct (aka light-verb) constructions? & -- & 0 & 1 & 0 & 0 & 0 & 0 & 1 & 1 & 0 & 1\\
65 & GB124 & Is incorporation of nouns into verbs a productive intransitivizing process? & -- & 0 & 0 & 0 & 0 & 0 & 0 & 1 & 1 & 0 & 0\\
\addlinespace
66 & GB126 & Is there an existential verb? & IN & 0 & 1 & 1 & 0 & 1 & 1 & 1 & 1 & 1 & 1\\
67 & GB129 & Is there a notably small number, i.e. about 100 or less, of verb roots in the language? & -- & 0 & 0 & 0 & 0 & 0 & 0 & 0 & 0 & 0 & 0\\
68 & GB130 & What is the pragmatically unmarked order of S and V in intransitive clauses? & -- & 2 & 1 & 1 & 1 & 1 & 1 & 1 & 1 & 1 & 1\\
69 & GB131 & Is a pragmatically unmarked constituent order verb-initial for transitive clauses? & WO & 1 & 0 & 0 & 0 & 0 & 0 & 0 & 0 & 0 & 0\\
70 & GB132 & Is a pragmatically unmarked constituent order verb-medial for transitive clauses? & -- & 0 & 1 & 1 & 1 & 1 & 1 & 0 & 1 & 1 & 0\\
\addlinespace
71 & GB133 & Is a pragmatically unmarked constituent order verb-final for transitive clauses? & WO & 0 & 0 & 0 & 0 & 0 & 1 & 1 & 0 & 1 & 1\\
72 & GB134 & Is the order of constituents the same in main and subordinate clauses? & -- & 0 & 1 & 1 & 1 & 0 & 0 & 1 & 1 & 1 & 1\\
73 & GB135 & Do clausal objects usually occur in the same position as nominal objects? & -- & 0 & 1 & 1 & 1 & 1 & 0 & 1 & 1 & 1 & 1\\
74 & GB136 & Is the order of core argument (i.e. S/A/P) constituents fixed? & -- & 1 & 0 & 1 & 1 & 1 & 0 & 0 & 0 & 0 & 1\\
75 & GB137 & Can standard negation be marked clause-finally? & -- & 0 & 0 & 0 & 0 & 1 & 1 & 0 & 0 & 1 & 1\\
\addlinespace
76 & GB138 & Can standard negation be marked clause-initially? & -- & 1 & 0 & 1 & 1 & 0 & 0 & 0 & 1 & 1 & 0\\
77 & GB139 & Is there a difference between imperative (prohibitive) and declarative negation constructions? & IN & 1 & 1 & 1 & 1 & 0 & 0 & 1 & 1 & 1 & 0\\
78 & GB140 & Is verbal predication marked by the same negator as all of the following types of predication: locational, existential and nominal? & IN & 0 & 1 & 1 & 0 & 1 & 1 & 0 & 0 & 1 & 0\\
79 & GB146 & Is there a morpho-syntactic distinction between predicates expressing controlled versus uncontrolled events or states? & FU, IN & 0 & 0 & 0 & 0 & 0 & 1 & 0 & 1 & 0 & 0\\
80 & GB147 & Is there a morphological passive marked on the lexical verb? & FU, IN & 1 & 0 & 0 & 1 & 1 & 0 & 1 & 1 & 1 & 1\\
\addlinespace
81 & GB148 & Is there a morphological antipassive marked on the lexical verb? & FU, IN & 0 & 0 & 0 & 0 & 0 & 0 & 0 & 0 & 0 & 0\\
82 & GB149 & Is there a morphologically marked inverse on verbs? & FU, IN & 0 & 0 & 0 & 0 & 0 & 0 & 0 & 1 & 0 & 0\\
83 & GB150 & Is there clause chaining? & -- & 0 & 1 & 0 & 0 & 0 & 0 & 1 & 0 & 0 & 1\\
84 & GB151 & Is there an overt verb marker dedicated to signalling coreference or noncoreference between the subject of one clause and an argument of an adjacent clause ("switch reference")? & FU, IN & 0 & 0 & 0 & 0 & 0 & 0 & 0 & 1 & 0 & 0\\
85 & GB152 & Is there a morphologically marked distinction between simultaneous and sequential clauses? & FU, IN & 0 & 0 & 0 & 0 & 0 & 0 & 1 & 1 & 0 & 1\\
\addlinespace
86 & GB155 & Are causatives formed by affixes or clitics on verbs? & FU & 0 & 0 & 0 & 1 & 0 & 0 & 1 & 1 & 0 & 1\\
87 & GB156 & Is there a causative construction involving an element that is unmistakably grammaticalized from a verb for 'to say'? & -- & 0 & 1 & 0 & 0 & 0 & 0 & 0 & 0 & 0 & 0\\
88 & GB158 & Are verbs reduplicated? & -- & 1 & 1 & 0 & 0 & 0 & 0 & 1 & 0 & 0 & 0\\
89 & GB159 & Are nouns reduplicated? & -- & 0 & 0 & 0 & 1 & 0 & 0 & 1 & 0 & 0 & 0\\
90 & GB160 & Are elements apart from verbs or nouns reduplicated? & -- & 0 & 1 & 0 & 0 & 0 & 0 & 1 & 1 & 0 & 1\\
\addlinespace
91 & GB165 & Is there productive morphological trial marking on nouns? & LM, FU, IN & 0 & 0 & 0 & 0 & 0 & 0 & 0 & 0 & 0 & 0\\
92 & GB166 & Is there productive morphological paucal marking on nouns? & LM, FU, IN & 1 & 0 & 0 & 0 & 0 & 0 & 0 & 0 & 0 & 0\\
93 & GB167 & Is there a logophoric pronoun? & IN & 0 & 0 & 0 & 1 & 0 & 0 & 0 & 1 & 0 & 0\\
94 & GB170 & Can an adnominal property word agree with the noun in gender/noun class? & LM, FU, FL & 1 & 0 & 0 & 0 & 1 & 1 & 0 & 1 & 1 & 0\\
95 & GB171 & Can an adnominal demonstrative agree with the noun in gender/noun class? & LM, FU, FL & 1 & 0 & 0 & 0 & 1 & 1 & 0 & 1 & 1 & 0\\
\addlinespace
96 & GB172 & Can an article agree with the noun in gender/noun class? & LM, FU, FL & 0 & 0 & 0 & 0 & 1 & 1 & 0 & 0 & 0 & 0\\
97 & GB177 & Can the verb carry a marker of animacy of argument, unrelated to any gender/noun class of the argument visible in the NP domain? & LM, FU, FL, IN & 0 & 0 & 0 & 0 & 0 & 0 & 0 & 0 & 0 & 0\\
98 & GB184 & Can an adnominal property word agree with the noun in number? & LM, FU & 1 & 0 & 1 & 1 & 1 & 1 & 0 & 1 & 1 & 0\\
99 & GB185 & Can an adnominal demonstrative agree with the noun in number? & LM, FU & 1 & 0 & 1 & 1 & 1 & 1 & 0 & 1 & 1 & 0\\
100 & GB186 & Can an article agree with the noun in number? & LM, FU & 0 & 0 & 0 & 0 & 1 & 1 & 0 & 0 & 0 & 0\\
\addlinespace
101 & GB187 & Is there any productive diminutive marking on the noun (exclude marking by system of nominal classification only)? & FU, FL, IN & 1 & 1 & 1 & 1 & 1 & 1 & 1 & 1 & 1 & 1\\
102 & GB188 & Is there any productive augmentative marking on the noun (exclude marking by system of nominal classification only)? & FU, FL, IN & 0 & 1 & 1 & 0 & 0 & 1 & 0 & 1 & 1 & 0\\
103 & GB192 & Is there a gender system where a noun's phonological properties are a factor in class assignment? & FL & 1 & 0 & 0 & 0 & 1 & 1 & 0 & 1 & 0 & 0\\
104 & GB193 & What is the order of adnominal property word and noun? & WO & 2 & 1 & 1 & 1 & 3 & 1 & 1 & 2 & 1 & 1\\
105 & GB196 & Is there a male/female distinction in 2nd person independent pronouns? & IN & 1 & 0 & 0 & 0 & 0 & 0 & 0 & 0 & 0 & 0\\
\addlinespace
106 & GB197 & Is there a male/female distinction in 1st person independent pronouns? & IN & 0 & 0 & 0 & 0 & 0 & 0 & 0 & 0 & 0 & 0\\
107 & GB198 & Can an adnominal numeral agree with the noun in gender/noun class? & LM, FU, FL & 1 & 0 & 0 & 0 & 1 & 1 & 0 & 1 & 1 & 0\\
108 & GB203 & What is the order of the adnominal collective universal quantifier ('all') and the noun? & WO & 1 & 2 & 3 & 1 & 1 & 1 & 2 & 1 & 3 & 1\\
109 & GB204 & Do collective ('all') and distributive ('every') universal quantifiers differ in their forms or their syntactic positions? & -- & 0 & 1 & 1 & 1 & 0 & 1 & 1 & 1 & 0 & 1\\
110 & GB250 & Can predicative possession be expressed with a transitive 'habeo' verb? & -- & 0 & 1 & 1 & 0 & 1 & 1 & 1 & 1 & 0 & 0\\
\addlinespace
111 & GB252 & Can predicative possession be expressed with an S-like possessum and a locative-coded possessor? & -- & 1 & 0 & 0 & 1 & 0 & 0 & 1 & 0 & 1 & 0\\
112 & GB253 & Can predicative possession be expressed with an S-like possessum and a dative-coded possessor? & -- & 0 & 0 & 0 & 0 & 0 & 0 & 0 & 1 & 1 & 0\\
113 & GB254 & Can predicative possession be expressed with an S-like possessum and a possessor that is coded like an adnominal possessor? & -- & 0 & 0 & 0 & 0 & 0 & 0 & 1 & 1 & 1 & 1\\
114 & GB256 & Can predicative possession be expressed with an S-like possessor and a possessum that is coded like a comitative argument? & -- & 0 & 0 & 0 & 0 & 0 & 0 & 0 & 0 & 0 & 0\\
115 & GB257 & Can polar interrogation be marked by intonation only? & -- & 0 & 1 & 1 & 0 & 1 & 1 & 0 & 0 & 1 & 0\\
\addlinespace
116 & GB260 & Can polar interrogation be indicated by a special word order? & -- & 0 & 0 & 1 & 0 & 1 & 1 & 0 & 1 & 0 & 0\\
117 & GB262 & Is there a clause-initial polar interrogative particle? & WO, FU & 1 & 0 & 0 & 0 & 0 & 0 & 0 & 1 & 1 & 0\\
118 & GB263 & Is there a clause-final polar interrogative particle? & FU & 0 & 1 & 0 & 0 & 0 & 0 & 1 & 0 & 0 & 1\\
119 & GB264 & Is there a polar interrogative particle that most commonly occurs neither clause-initially nor clause-finally? & FU & 0 & 0 & 0 & 1 & 0 & 0 & 0 & 0 & 0 & 0\\
120 & GB265 & Is there a comparative construction that includes a form that elsewhere means 'surpass, exceed'? & -- & 0 & 1 & 1 & 0 & 0 & 0 & 0 & 1 & 0 & 0\\
\addlinespace
121 & GB266 & Is there a comparative construction that employs a marker of the standard which elsewhere has a locational meaning? & -- & 1 & 0 & 0 & 0 & 0 & 0 & 0 & 1 & 0 & 1\\
122 & GB270 & Can comparatives be expressed using two conjoined clauses? & -- & 0 & 0 & 0 & 0 & 0 & 0 & 0 & 0 & 1 & 0\\
123 & GB273 & Is there a comparative construction with a standard marker that elsewhere has neither a locational meaning nor a 'surpass/exceed' meaning? & -- & 1 & 1 & 1 & 1 & 0 & 1 & 1 & 0 & 1 & 0\\
124 & GB275 & Is there a bound comparative degree marker on the property word in a comparative construction? & FU & 0 & 0 & 1 & 1 & 0 & 1 & 0 & 1 & 1 & 0\\
125 & GB276 & Is there a non-bound comparative degree marker modifying the property word in a comparative construction? & -- & 1 & 1 & 0 & 0 & 1 & 0 & 1 & 1 & 0 & 1\\
\addlinespace
126 & GB285 & Can polar interrogation be marked by a question particle and verbal morphology? & FU & 0 & 0 & 0 & 0 & 0 & 0 & 0 & 0 & 0 & 0\\
127 & GB286 & Can polar interrogation be indicated by overt verbal morphology only? & FU & 0 & 0 & 0 & 0 & 1 & 0 & 1 & 0 & 1 & 0\\
128 & GB291 & Can polar interrogation be marked by tone? & -- & 0 & 0 & 0 & 0 & 0 & 0 & 0 & 0 & 0 & 0\\
129 & GB297 & Can polar interrogation be indicated by a V-not-V construction? & -- & 0 & 1 & 0 & 0 & 0 & 0 & 0 & 1 & 0 & 0\\
130 & GB298 & Can standard negation be marked by an inflecting word ("auxiliary verb")? & FU & 0 & 0 & 0 & 1 & 0 & 0 & 0 & 0 & 0 & 0\\
\addlinespace
131 & GB299 & Can standard negation be marked by a non-inflecting word ("auxiliary particle")? & FU & 1 & 1 & 1 & 0 & 1 & 1 & 1 & 1 & 1 & 0\\
132 & GB302 & Is there a phonologically free passive marker ("particle" or "auxiliary")? & FU, IN & 0 & 1 & 1 & 0 & 0 & 1 & 0 & 1 & 0 & 0\\
133 & GB303 & Is there a phonologically free antipassive marker ("particle" or "auxiliary")? & FU, IN & 0 & 0 & 0 & 0 & 0 & 0 & 0 & 0 & 0 & 0\\
134 & GB304 & Can the agent be expressed overtly in a passive clause? & -- & 0 & 1 & 1 & 0 & 1 & 1 & 1 & 1 & 1 & 1\\
135 & GB305 & Is there a phonologically independent reflexive pronoun? & IN & 0 & 1 & 1 & 1 & 0 & 1 & 1 & 1 & 1 & 1\\
\addlinespace
136 & GB306 & Is there a phonologically independent non-bipartite reciprocal pronoun? & IN & 0 & 1 & 0 & 1 & 0 & 1 & 1 & 1 & 1 & 0\\
137 & GB309 & Are there multiple past or multiple future tenses, distinguishing distance from Time of Reference? & IN & 1 & 0 & 0 & 0 & 1 & 0 & 1 & 1 & 0 & 0\\
138 & GB312 & Is there overt morphological marking on the verb dedicated to mood? & FU, IN & 1 & 0 & 0 & 1 & 1 & 1 & 1 & 1 & 1 & 1\\
139 & GB313 & Are there special adnominal possessive pronouns that are not formed by an otherwise regular process? & -- & 1 & 0 & 1 & 0 & 1 & 1 & 0 & 1 & 0 & 0\\
140 & GB314 & Can augmentative meaning be expressed productively by a shift of gender/noun class? & IN & 0 & 0 & 0 & 0 & 0 & 0 & 0 & 1 & 1 & 0\\
\addlinespace
141 & GB315 & Can diminutive meaning be expressed productively by a shift of gender/noun class? & IN & 0 & 0 & 0 & 0 & 0 & 1 & 0 & 1 & 1 & 0\\
142 & GB316 & Is singular number regularly marked in the noun phrase by a dedicated phonologically free element? & FU, IN & 0 & 0 & 0 & 0 & 0 & 0 & 0 & 0 & 0 & 0\\
143 & GB317 & Is dual number regularly marked in the noun phrase by a dedicated phonologically free element? & FU, IN & 0 & 0 & 0 & 0 & 0 & 0 & 0 & 0 & 0 & 0\\
144 & GB318 & Is plural number regularly marked in the noun phrase by a dedicated phonologically free element? & FU, IN & 0 & 0 & 0 & 0 & 0 & 0 & 0 & 0 & 1 & 0\\
145 & GB319 & Is trial number regularly marked in the noun phrase by a dedicated phonologically free element? & FU, IN & 0 & 0 & 0 & 0 & 0 & 0 & 0 & 0 & 0 & 0\\
\addlinespace
146 & GB320 & Is paucal number regularly marked in the noun phrase by a dedicated phonologically free element? & FU, IN & 0 & 0 & 0 & 0 & 0 & 0 & 0 & 0 & 0 & 0\\
147 & GB321 & Is there a large class of nouns whose gender/noun class is not phonologically or semantically predictable? & FL & 0 & 0 & 0 & 0 & 0 & 1 & 0 & 0 & 1 & 0\\
148 & GB322 & Is there grammatical marking of direct evidence (perceived with the senses)? & IN & 0 & 0 & 0 & 0 & 0 & 0 & 1 & 1 & 0 & 0\\
149 & GB323 & Is there grammatical marking of indirect evidence (hearsay, inference, etc.)? & IN & 0 & 0 & 0 & 0 & 0 & 1 & 0 & 1 & 0 & 0\\
150 & GB324 & Is there an interrogative verb for content interrogatives (who?, what?, etc.)? & -- & 0 & 0 & 0 & 0 & 0 & 0 & 0 & 0 & 0 & 0\\
\addlinespace
151 & GB325 & Is there a count/mass distinction in interrogative quantifiers? & IN & 0 & 1 & 1 & 1 & 0 & 0 & 1 & 1 & 0 & 1\\
152 & GB326 & Do (nominal) content interrogatives normally or frequently occur in situ? & -- & 0 & 1 & 0 & 0 & 0 & 0 & 1 & 1 & 0 & 1\\
153 & GB327 & Can the relative clause follow the noun? & WO & 1 & 0 & 1 & 1 & 1 & 1 & 0 & 1 & 1 & 0\\
154 & GB328 & Can the relative clause precede the noun? & WO & 0 & 1 & 0 & 0 & 0 & 0 & 1 & 0 & 0 & 1\\
155 & GB329 & Are there internally-headed relative clauses? & -- & 0 & 0 & 0 & 0 & 0 & 0 & 1 & 0 & 0 & 0\\
\addlinespace
156 & GB330 & Are there correlative relative clauses? & -- & 0 & 0 & 0 & 0 & 0 & 0 & 0 & 1 & 0 & 0\\
157 & GB331 & Are there non-adjacent relative clauses? & -- & 0 & 0 & 1 & 0 & 0 & 1 & 0 & 0 & 0 & 0\\
158 & GB333 & Is there a decimal numeral system? & -- & 1 & 1 & 1 & 1 & 1 & 1 & 1 & 1 & 1 & 1\\
159 & GB334 & Is there synchronic evidence for any element of a quinary numeral system? & -- & 0 & 0 & 0 & 0 & 0 & 0 & 0 & 0 & 0 & 0\\
160 & GB335 & Is there synchronic evidence for any element of a vigesimal numeral system? & -- & 0 & 0 & 0 & 0 & 1 & 0 & 0 & 0 & 0 & 0\\
\addlinespace
161 & GB336 & Is there a body-part tallying system? & -- & 0 & 0 & 0 & 0 & 0 & 0 & 0 & 0 & 0 & 0\\*
\end{longtable}
\endgroup{}

\starttwocolumn
\begin{acknowledgments}
We thank EleutherAI for providing the GPU resources used to train our models. We are also grateful to members of Kosho, TinLab at Boston University, PiCoL at Georgetown University, and the CompLing Lab at the University of Florida for their valuable feedback. Special thanks go to Arianna Bisazza and Jaap Jumelet for their detailed comments and suggestions. We also thank the annotators who helped us with the sentence judgements. The views expressed in this paper are our own and do not necessarily reflect those of the individuals or organizations acknowledged above. All errors are our own.

AI disclosure: in this study, we use Claude Opus 5.5 to complete the Grambank feature annotations for German (later checked by German native speakers). We also used Claude Opus 5.5 and ChatGPT to assist with code development and refinement especially for the evaluation tasks, statistical analysis, visualization, and language editing. All AI-assisted work was reviewed and verified by the authors.
\end{acknowledgments}
\bibliographystyle{compling}
\bibliography{COLI_template}
\end{document}